\documentclass[letterpaper]{article} 
\usepackage{aaai2027}  
\usepackage[hyphens]{url}  
\usepackage{graphicx} 
\usepackage{natbib}  
\usepackage{caption} 
\usepackage{amsmath, amssymb, amsthm}
\usepackage{mathtools}
\usepackage{booktabs}
\usepackage{array}
\usepackage{tikz}
\usepackage{algorithm}
\usepackage{algorithmic}
\usetikzlibrary{arrows.meta, positioning}

\newcommand{\R}{\mathbb{R}}
\newcommand{\E}{\mathbb{E}}
\newcommand{\Var}{\mathrm{Var}}
\newcommand{\Cov}{\mathrm{Cov}}
\newcommand{\norm}[1]{\left\lVert#1\right\rVert}
\newcommand{\inner}[2]{\langle #1,\, #2\rangle}
\newcommand{\T}{^{\top}}
\newcommand{\Aaut}{A_{0}}
\newcommand{\Aof}[1]{A\!\left(#1\right)}
\newcommand{\supp}{\mathrm{supp}}
\newcommand{\diff}{\mathrm{d}}
\newcommand{\sign}{\mathrm{sign}}

\newtheorem{theorem}{Theorem}
\newtheorem{proposition}[theorem]{Proposition}
\newtheorem{lemma}[theorem]{Lemma}
\newtheorem{corollary}[theorem]{Corollary}
\theoremstyle{definition}
\newtheorem{remark}{Remark}
\newtheorem{assumption}{Assumption}
\newtheorem{definition}{Definition}
\newtheorem*{proposition*}{Proposition}
\newtheorem*{theorem*}{Theorem}
\newtheorem*{corollary*}{Corollary}

\nocopyright

\title{Recovering Variable-Level Sensitivities in Controlled Koopman Models}

\author{
    Amirhossein Ravari\textsuperscript{\rm 1},
    Yuchen Hou\textsuperscript{\rm 1},
    Mohsen Imani\textsuperscript{\rm 2},
    Seyede Fatemeh Ghoreishi\textsuperscript{\rm 1},\\
    Nathaniel D. Bastian\textsuperscript{\rm 3},
    Tian Lan\textsuperscript{\rm 4},
    Mahdi Imani\textsuperscript{\rm 1}
}
\affiliations{
    \textsuperscript{\rm 1}Northeastern University\quad
    \textsuperscript{\rm 2}University of California, Irvine\quad
    \textsuperscript{\rm 3}Syracuse University\quad
    \textsuperscript{\rm 4}The George Washington University\\
    \textsuperscript{\rm 1}\{ravari.a, hou.yuchen, f.ghoreishi, m.imani\}@northeastern.edu\\
    \textsuperscript{\rm 2}m.imani@uci.edu\quad
    \textsuperscript{\rm 3}ndbastia@syr.edu\quad
    \textsuperscript{\rm 4}tlan@gwu.edu
}

\begin{document}

\maketitle

\begin{abstract}
Data-driven Koopman models of controlled dynamical systems are usually evaluated by forecasting accuracy. Process monitoring raises a structural question as well: which measured variables and which actuators influence a given output, with what signs, and with what delays. We construct a bilinear Koopman predictor that provides a closed-form answer to this question. Each measured variable, at each time lag, is lifted through its own block of random features, and every later stage is linear, so the sensitivity of an output to any past variable, its direct sensitivity to any actuator, and the mixed term through which an actuator reshapes the state sensitivity are explicit functions of the trained weights. These readouts need no backpropagation or finite differencing, do not depend on the latent coordinates, and are stable across redraws of the features. Treated as estimation targets, they are not equally recoverable: we prove that a variable's deletion cost is estimable at the prediction rate, that the structured-ridge sup-norm bound for its signed sensitivity has a strictly smaller rate exponent than the $L^2$ prediction bound, and that on block-additive H\"older classes no estimator recovers the derivative at the prediction rate. Empirically, in ten repeated runs of the structured-ridge estimator on a designed system, deletion-cost error decays faster than sensitivity error in every run, and on a reactor with analytic Jacobians and on the Tennessee Eastman process, the trained model's closed-form actuator sensitivities have lower error than those of an EDMDc baseline in every repeated run.
\end{abstract}

\begin{links}
    \link{Code}{https://github.com/ravari-a/koopman-sensitivities}
\end{links}

\section{Introduction}

Data-driven Koopman models are a standard tool for prediction and control of nonlinear dynamical systems \citep{korda2018linear,brunton2021modern}. In their bilinear control-affine form, an operator on a lifted space of observables is modulated by each control channel, and recent finite-data error bounds control the prediction error of this construction \citep{nuske2023finite,schaller2023towards,philipp2024error,kohne2025error}. Prediction error is not the only quantity of interest: a plant engineer monitoring a process needs to know which measured variables and which actuators influence a given output, with what sign and after what delay. This is a question about variable-level sensitivity, and a meaningful answer must not depend on the arbitrary coordinates chosen when the state is lifted into feature space.

We answer this question by changing one component of an otherwise standard bilinear Koopman predictor: the lift. Each measured variable at each time lag is lifted through its own private block of random features, and every subsequent stage is linear. Contracting the trained weights of a block with its known slope then gives closed-form expressions for three sensitivity fields: of an output to a past state value, of an output directly to an actuator, and a mixed term describing how an actuator reshapes the state-to-output sensitivity. A conventional differentiable lift admits a variable-level output Jacobian too. Still, it entangles every variable with each coordinate, so it names neither an additive component nor a per-variable deletion cost, and two feature draws can yield the same prediction error with unrelated coordinate-level importances. The block design names one additive component per variable, fixing a deletion target that every draw estimates, and the bilinear rollout supplies sensitivities at every horizon, together with the separation of an actuator's direct effect from its modulation of the state.


We then ask how accurately each sensitivity can be recovered from finite, noisy data. The analysis yields an ordering: a variable's deletion cost is estimable at the prediction rate, whereas its signed sensitivity is harder to estimate. Our guarantee for a convex surrogate of the training problem is strictly slower, and on block-additive H\"older classes, no estimator attains the prediction rate for the derivative. Forecasting accuracy is the easiest of the three quantities to obtain and the least informative about structure. We validate the closed forms against analytic Jacobians for a nonlinear reactor, against open-loop actuator responses and sensor screening for the Tennessee Eastman process, and against designed systems built to isolate each prediction of the theory. Taken together, the construction turns variable-level attribution from a post-hoc computation into a property of the model, and the analysis states the rate at which each part of the answer can be recovered.

\textbf{Contributions.} (i) A controlled bilinear Koopman lift with one feature block per variable and lag, which makes the predictor additive over blocks and fixes a block-defined attribution target. (ii) Closed-form, reparameterization-invariant expressions, at every lag and horizon, for the state, actuator, and mixed sensitivities. (iii) A recovery analysis separating prediction from attribution: a closed-form deletion cost estimable at the prediction rate, a signed-sensitivity guarantee that is strictly slower, and a minimax lower bound on block-additive H\"older classes showing the gap is unavoidable. (iv) An evaluation against analytic Jacobians on a nonlinear reactor and against simulator actuator responses and deletion-cost screening on the Tennessee Eastman process, with ten repeated runs for the structured-ridge rate ordering and the actuator comparisons.

\section{Related Work}
\label{sec:related}

\paragraph{Koopman models of controlled systems.}
Extended DMD and its controlled variants DMDc and EDMDc fit a linear operator on lifted coordinates \citep{williams2015data,proctor2016dynamic,korda2018linear}, and the bilinear control-affine form avoids state augmentation by the control \citep{surana2016koopman,bruder2021advantages,otto2021koopman,brunton2021modern}. Finite-data analyses bound prediction error and support control synthesis \citep{nuske2023finite,schaller2023towards,philipp2024error,kohne2025error}, and RKHS operator regression attains learning rates \citep{kostic2022learning,kostic2023koopman}, including a dictionary-free control-affine extension \citep{bevanda2024nonparametric}. Jacobian-regularized DMD (JDMD) incorporates Jacobian information from an approximate prior model to improve the data efficiency of learning bilinear dynamics \citep{jackson2023data}. These methods target prediction and control rather than a sensitivity field; our work complements them by providing closed-form variable-level sensitivities and analyzing their statistical recovery.

\paragraph{Interpretable structure in learned dynamics.}
Sparse library regression names terms, fixes the library in advance, and returns a single global parametric form, not a state-dependent Jacobian \citep{brunton2016discovering,kaiser2018sparse}. Learned dictionaries restore expressivity but entangle each variable across the coordinates \citep{lusch2018deep}; this entanglement is the attribution ambiguity we remove. Kolmogorov-Arnold dictionaries expose univariate edges but define no attribution target or recovery rate \citep{liu2025kan}.

\paragraph{Additive models and derivative estimation.}
The block lift follows the functional-ANOVA tradition of additive models and kernels \citep{duvenaud2011additive,durrande2013anova,agarwal2021neural}, whose per-component one-dimensional rates \citep{stone1985additive,raskutti2012minimax} and random-feature ridge guarantees \citep{rahimi2007random,rudi2017generalization} escape the ambient dimension. Estimating a derivative is provably harder than estimating a value \citep{stone1982optimal,zhou2008derivative,fischer2020sobolev,liu2023estimation}; our recovery theorem carries this one-order gap to the controlled composite.

\paragraph{Attribution and causal discovery for time series.}
Post-hoc attribution is fragile under reparameterization and reseeding \citep{adebayo2018sanity,ghorbani2019interpretation,kindermans2019reliability}, and perturbation-based sequence explainers inherit this while treating actuators as ordinary inputs \citep{tonekaboni2020went,crabbe2021dynamask,leung2021temporal,liu2024explaining}. Neural Granger discovery learns signed or Jacobian edges among autonomous series \citep{tank2021neural,marcinkevivcs2021interpretable,bussmann2021neural,chew2023granger,zhou2024jacobian}, with high-dimensional and irregularly sampled extensions \citep{cheng2023cuts,cheng2024cuts+}; NAVAR's variance-of-contributions score reappears here as an exact deletion cost. Koopman causal discovery shares the operator view but stays autonomous, edge-level, and guarantee-free \citep{rupe2024causal,nathaniel2025kausal,adesunkanmi2024neurokoopman}, and VAR/ARX admits controls only through constant coefficients.

\paragraph{Positioning.}
These families control a learned map or an edge score; we control the map's derivative with respect to named physical variables under control. The bilinear operator yields separate closed-form state, actuator, and mixed sensitivities, invariant to the latent coordinates and stable, where post-hoc scores are not. It departs from these families by treating actuators as exogenous, allowing sensitivities to vary with the operating point, separating an actuator's direct effect from its modulation of the state, and supplying finite-data guarantees and a closed-form deletion cost estimable at the prediction rate.

\section{Model}
\label{sec:model}
Let $y_t\in\R^{n_y}$ denote the observation at time $t$ and $u_t\in\R^{n_u}$ the control input, and let $y_{\ell,t}$ be the $\ell$-th scalar component of $y_t$. The model reads a window of the $L$ most recent observations, $y^{\text{ctx}}_t\coloneqq y_{t-L+1:t}$, lifts it, drives a $d_z$-dimensional latent state with the control, and decodes the next observation; we write $D$ for the number of random features allotted to each variable. The construction changes only the lift: rather than a single feature map that mixes all variables, the lifted vector is a concatenation of blocks, one per named variable and lag, followed by a constant coordinate. Every stage after the lift is linear; this linearity is what makes the sensitivities of Section~\ref{sec:influence} closed-form.

\paragraph{Per-variable lift.}
Variable $\ell$ is mapped to its own private block of $D$ random Fourier features,
\begin{equation}
\phi^{\ell}(y_\ell)=\sqrt{\tfrac{2}{D}}\bigl[\cos(W_{\ell,k}y_\ell+b_{\ell,k})\bigr]_{k=1}^{D}\in\R^{D},
\label{eq:phi-block}
\end{equation}
with frequencies $W_{\ell,k}\sim\mathcal N(0,\sigma^{-2})$ and phases $b_{\ell,k}\sim\mathcal U(0,2\pi)$ drawn once at initialization and frozen thereafter; the bandwidth $\sigma$, shared by all blocks, and the feature count $D$ are the only hyperparameters of the lift. Stacking the $n_y$ blocks and appending a constant coordinate $\phi^{\varnothing}\equiv1$ gives the full lift. The constant coordinate carries state-independent one-step offsets and, through the bilinear term below, state-independent actuator effects; since $\partial\phi^{\varnothing}/\partial y=0$, it leaves every state sensitivity unchanged. The per-variable lift is the minimal change that preserves variable identity and adds no trainable parameters. To resolve lag structure we use the lag-typed lift $\phi_{\mathrm{lag}}$, which assigns a separate weight block to each variable--lag pair while evaluating the same feature draw $(W_{\ell,\cdot},b_{\ell,\cdot})$ at every lag so that every edge may carry its own learned lag profile; a recency-weighted average of the per-lag blocks is a constrained special case.

\paragraph{Bilinear latent dynamics.}
A single trained linear encoder $E\in\R^{d_z\times(Ln_yD+1)}$ maps the lift to the latent state, which evolves linearly in the state and affinely in the control before a linear decoder $C\in\R^{n_y\times d_z}$ returns the prediction:
\begin{equation}
z_t=E\phi_{\mathrm{lag}}(y^{\text{ctx}}_t),\;\; z_{t+1}=\Aof{u_t}z_t,\;\; \hat y_{t+1}=Cz_{t+1}.
\label{eq:dyn}
\end{equation}
Multi-step predictions roll the latent state forward through \eqref{eq:dyn} without re-encoding intermediate outputs.
Here $\Aof{u}=\Aaut+\sum_i u_i A_i$, so at $u=0$ the latent dynamics reduce to the autonomous operator $\Aaut$ and each $A_i$ specifies how control channel $i$ modulates the coupling. A projection $\norm{\Aaut}_2\le0.99$ after each optimizer step gives autonomous stability with margin $0.01$; the control operators $A_i$ carry no stability constraint (details in the supplement).

\paragraph{Composite operator and block-additive structure.}
Composing the encoder, the latent step, and the decoder collapses the one-step prediction into a single linear map of the lift, $\hat y_{t+1}=\beta(u_t)\,\phi_{\mathrm{lag}}(y^{\text{ctx}}_t)$, with composite operator $\beta(u)\coloneqq C\Aof{u}E$. Because $\Aof{u}$ is affine in $u$, so is $\beta(u)=\beta_0+\sum_i u_i\beta_i$ with $\beta_i=CA_iE$. The block structure of the lift partitions the columns of every $\beta_i$ into groups of $D$, one group per variable--lag pair, plus the single constant column; write $\beta_{j,(\ell,s)}(u)$ for the group carrying output $j$, variable $\ell$, and lag $s$, and $\beta_{j,\varnothing}(u)$ for the constant column. Substituting the partition into the prediction gives the block-additive identity
\begin{equation}
\begin{aligned}
\hat y_{j,t+1}&=\beta_{j,\varnothing}(u_t)+\sum_{\ell=1}^{n_y}\sum_{s=0}^{L-1}\inner{\beta_{j,(\ell,s)}(u_t)}{\phi^{\ell}(y_{\ell,t-s})}\\
&=\beta_{j,\varnothing}(u_t)+\sum_{\ell=1}^{n_y}f_{j\leftarrow\ell}(y_{\ell,t-L+1:t};u_t),
\label{eq:additive}
\end{aligned}
\end{equation}
where $f_{j\leftarrow\ell}(y_{\ell,t-L+1:t};u_t)\coloneqq\sum_{s=0}^{L-1}\inner{\beta_{j,(\ell,s)}(u_t)}{\phi^{\ell}(y_{\ell,t-s})}$ is the aggregate contribution of variable $\ell$ to output $j$. Because each block depends on a single named variable, attribution to that variable is well defined.

\paragraph{ANOVA generalization.}
For any cover $\mathcal G\subseteq 2^{\{1,\dots,n_y\}}$, assigning each $B\in\mathcal G$ a block $\phi^{B}(y_B)$ approximating a $\lvert B\rvert$-dimensional Gaussian kernel gives a functional-ANOVA lift; singletons recover the per-variable lift, the full set recovers the global mixed lift, and every sensitivity of Section~\ref{sec:influence} carries through with the block of $\ell$ replaced by the sum over blocks containing $\ell$. The data-selected pairwise model promotes a few pairs; identifiability and the price of enlarging $\mathcal G$ are in the supplement.

\paragraph{Training.}
Training minimizes a multi-step prediction loss, a latent-linearity term that penalizes the mismatch between the one-step latent rollout and the re-encoded future window, and a reconstruction term; the prediction term carries unit weight while the two auxiliary weights and the training horizon are set per system.

\section{Variable-Level Sensitivity Theory}
\label{sec:influence}
The model is fixed after training, and the focus is on its derivative structure. Because the encoder reads a window, the attribution question has a lag structure: we define the lag-$s$ state sensitivity $\Gamma^{(H)}_{t,s}[j,\ell]\coloneqq\partial\hat y_{j,t+H}/\partial y_{\ell,t-s}$ at fixed controls, and its coherent steady-state summary $\Gamma^{(H)}_t$ at a constant window $y^\star$, obtained by perturbing every lag of variable $\ell$ together. This is the variable-level Jacobian used throughout.

\begin{proposition}[Closed-form sensitivities]
\label{thm:influence}
Fix the model of Section~\ref{sec:model} and write the horizon-$H$ readout as $M_t^{(H)}\coloneqq C\,\Aof{u_{t+H-1}}\cdots\Aof{u_t}\,E$, partitioned into per-variable, per-lag column-blocks $M_{t,j,(\ell,s)}^{(H)}\in\R^{1\times D}$. Let $g^{\ell}(y_\ell)_k\coloneqq-\sqrt{2/D}\,W_{\ell,k}\sin(W_{\ell,k}y_\ell+b_{\ell,k})$ collect the random-feature derivatives for variable $\ell$. The three sensitivities then admit the closed forms below.

\emph{State sensitivity} of output $j$ to variable $\ell$ at lag $s$ (the summary $\Gamma^{(H)}_t$ sums \eqref{eq:gamma} over $s$ at a steady window):
\begin{equation}
\Gamma_{t,s}^{(H)}[j,\ell]=M_{t,j,(\ell,s)}^{(H)}\,g^{\ell}(y_{\ell,t-s}).
\label{eq:gamma}
\end{equation}

\emph{Direct actuator sensitivity} to $u_{i,t+s}$, for $s\in\{0,\dots,H{-}1\}$, with the empty operator product at $s{=}H{-}1$ read as the identity:
\begin{equation}
\Lambda_{t,s}^{(H)}[:,i]=C\,\Aof{u_{t+H-1}}\cdots\Aof{u_{t+s+1}}\,A_i\,z_{t+s}.
\label{eq:lambda}
\end{equation}

\emph{Mixed} (state-dependent actuator) \emph{sensitivity}, lag-resolved and then aggregated over the window:
\begin{align}
\Xi_{i,s}[j,\ell]&=\bigl(C_{j,:}\,A_i\,E_{:,(\ell,s)}\bigr)\,g^{\ell}(y_{\ell,t-s}),
\label{eq:xi-lag}\\
\Xi_{i}[j,\ell]&=\Bigl(C_{j,:}\,A_i\!\sum_{s=0}^{L-1}\!E_{:,(\ell,s)}\Bigr)\,g^{\ell}(y^\star_\ell)=\frac{\partial\,\Gamma^{(1)}_{t}[j,\ell]}{\partial u_{i,t}},
\label{eq:xi}
\end{align}
with $E_{:,(\ell,s)}\in\R^{d_z\times D}$ the column-block of $E$ for variable $\ell$ at lag $s$, and the aggregation taken under coherent perturbation of all lags at a steady window. The constant coordinate contributes nothing to any $\Gamma$.
\end{proposition}

\noindent The state sensitivity factorizes into a model-internal piece propagating the bilinear operator over the horizon and a pointwise slope $g^\ell$; both are read off the trained weights, with no finite differencing or backpropagation (proof in the supplement). Three consequences follow. First, the map is invariant to reparameterization of the latent space: replacing $(E,A_i,C)$ by $(TE,TA_iT^{-1},CT^{-1})$ for invertible $T$ leaves $\beta$, $M_t^{(H)}$, and every sensitivity unchanged. Coordinate-level scores, such as encoder row energies, change under such $T$ across models with identical predictions, so they are unidentifiable, while $\Gamma$, $\Lambda$, and $\Xi$ depend only on the invariant products. Input-output Jacobians of a mixed lift are invariant as well; what the blocks add is a named additive component and deletion target for each variable. Second, the matrices $\beta_i=CA_iE$ are feature-space coefficient operators: they induce the mixed slices $\Xi_i$ of \eqref{eq:xi} after contraction with $g^\ell$, and reading them directly as actuator-to-output effects, common in bilinear practice, skips the contraction with the state slopes $g^\ell$ that $\Xi_i$ requires, so we report $\Gamma$, $\Lambda$, $\Xi$ as three distinct objects. Third, singleton blocks carry cross-variable influence (any edge $j\leftarrow\ell$ can be nonzero) but each edge varies only with the history of $\ell$; modulation by another state variable requires the interaction blocks treated in the supplement.

The mixed term extends to every horizon and actuation time in the same closed form: with $v_\ell\coloneqq\sum_{s=0}^{L-1}E_{:,(\ell,s)}g^{\ell}(y^\star_\ell)$ and empty operator products read as the identity,
\begin{equation}
\begin{aligned}
    \Xi^{(H)}_{i,m}[j,\ell]&=\frac{\partial\,\Gamma^{(H)}_t[j,\ell]}{\partial u_{i,t+m}}\\ &=C_{j,:}\Bigl(\!\!\prod_{p=H-1}^{m+1}\!\!\Aof{u_{t+p}}\Bigr)A_i\Bigl(\prod_{p=m-1}^{0}\Aof{u_{t+p}}\Bigr)v_\ell
\end{aligned}
\label{eq:xi-horizon}
\end{equation}
for actuation offset $m\in\{0,\dots,H{-}1\}$, products ordered in decreasing $p$; at $H{=}1$ this recovers $\Xi_i$ of \eqref{eq:xi} (derivation in the supplement). The three readouts share one backward sweep over the horizon, reusing a suffix product of the operators for both $\Lambda$ and $M^{(H)}$, so all $Hn_u$ mixed slices are read from cached products at an added $O(Hn_un_yd_z^2)$; the full algorithm and its $O\bigl(H(n_u{+}n_y)d_z^{2}+n_un_yd_z(d_z{+}n_y)+Ln_yd_zD\bigr)$ cost are in the supplement.

\paragraph{Finite-data recovery.}
The weights are estimated from finite data, so the recovered sensitivity differs from its population counterpart. The statements below analyze the convex structured-ridge surrogate: because $\beta(u)$ is affine in $u$, the hypothesis class is the RKHS of $k_{\mathrm{ctrl}}\bigl((y,u),(y',u')\bigr)=(1+u^\top u')\,k_{\mathrm{add}}(y,y')$ for bounded controls, a direct sum of $n_u{+}1$ copies of $\mathcal H(k_{\mathrm{add}})$, whose channels are separately identifiable under an excitation condition on the controls. The per-channel kernel is additive over the window coordinates: $k_{\mathrm{add}}(y,y')=\sum_{\ell=1}^{n_y}k_\ell(y_\ell,y'_\ell)$ for $L=1$, and its lag-typed analogue over the $Ln_y$ coordinates for $L>1$ (supplement). Writing $\Sigma$ for the integral operator of $k_{\mathrm{add}}$ on $L^2(\rho_Y)$ under the stationary window law $\rho_Y$, its effective dimension decomposes as $\mathcal N(\lambda)\le Ln_y\max_{\ell,s}\mathcal N_{\ell,s}(\lambda)$, so the capacity exponent $\gamma$ and spectral moment $\sigma_p^2=\sigma^{-2}$ are one-dimensional and $Ln_y$ enters only as a multiplicative constant, avoiding the curse of dimensionality \citep{stone1985additive,durrande2013anova}. Throughout, $\partial_\ell$ is the lag-specific derivative $\partial/\partial y_{\ell,t-s}$; the coherent summary sums $L$ lag terms and inherits every rate up to the constant $L$. The predictor then converges at the rate $n^{-r/(2r+\gamma)}$ in $L^2(\rho_Y)$ (supplement); our derivative guarantee is strictly slower.

\paragraph{Population target under dependence.}
The matrix $\Gamma$ is exact for the learned predictor; its population target is the derivative of the joint additive projection, and what that estimates about the true system depends on the input law.
\begin{proposition}[Marginal--conditional decomposition]
\label{prop:leakage}
Let $m_j$ be the true regression function for output $j$, abbreviate conditioning on $Y_\ell{=}v$ by $\,\cdot\mid v\,$, and write $s_\ell(v)\coloneqq\partial_v\log p(Y_{-\ell}\mid Y_\ell{=}v)$ for the conditional score of the remaining coordinates. Under an integrable-envelope condition, made precise in the supplement, for $v$ interior to the support of $Y_\ell$,
\begin{equation}
\frac{d}{dv}\,\E\bigl[m_j\mid v\bigr]=\E\bigl[\partial_\ell m_j\mid v\bigr]+\Cov\!\bigl(m_j,\,s_\ell(v)\,\big|\,v\bigr).
\label{eq:leakage}
\end{equation}
\end{proposition}
The first term is the conditional-average derivative one wants, the functional targeted by debiased machine learning \citep{chernozhukov2022automatic}; the second is a leakage term present only under dependence. Under independent coordinates $s_\ell\equiv0$, so the population sensitivity reduces to the classical average-derivative quantity \citep{hardle1989investigating}; under dependence, Eq.~\eqref{eq:leakage} is the marginal slope a correlated proxy inherits. When a causal driver is correlated with a non-causal proxy and the nondegenerate Gaussian additive representation is unique, the joint additive target assigns the proxy zero slope, and the marginal slope of Eq.~\eqref{eq:leakage} sets the scale against which finite-sample leakage is measured. Promoting the dependent pair into the block collection removes this leakage at the population level when the pair is jointly independent of the remaining coordinates. Throughout, $\Gamma$, $\Lambda$, and $\Xi$ are sensitivities of a predictive model under a fixed input law, not causal effects; Eq.~\eqref{eq:leakage} quantifies the distance between the two under dependence.

\begin{theorem}[Sensitivity-recovery rate for the structured-ridge surrogate]
\label{thm:deriv}
Consider the structured-ridge estimator over $\mathcal H(k_{\mathrm{ctrl}})$, whose channel components $\widehat h_{j,i}$ ($i=0,\ldots,n_u$) each lie in $\mathcal H(k_{\mathrm{add}})$. Assume the $n$ training windows are i.i.d., for instance one window per independent trajectory, bounded features and outputs, the excitation condition $\mu_u I\preceq\E[q(U)q(U)^\top\mid Y]$ with $q(u)=(1,u^\top)^\top$, a capacity exponent $\gamma\in[0,1]$ with $\mathcal N(\lambda)\le Q^2\lambda^{-\gamma}$, and a source exponent $r\in(\tfrac12,1]$ under which the in-class target satisfies the joint source condition $m_{\mathcal H,j}=\Sigma_{\mathrm{ctrl}}^{r}G_j$ with $\lVert G_j\rVert_{L^2}\le R$ (implied by a per-channel condition $h_{j,i}=\Sigma^{r}g_{j,i}$ when the control law is independent of the state; see the supplement); outputs, variables, lags, and channels enter through constants. With $\lambda_n=n^{-1/(2r+\gamma)}$, with probability at least $1-\delta$, for every output $j$, channel $i$, and variable $\ell$,
\begin{equation}
\sup_{y\in\supp\rho_Y}\bigl|\partial_\ell\widehat h_{j,i}(y)-\partial_\ell h_{j,i}(y)\bigr|\le c\,\sigma_p\log\tfrac6\delta\;n^{-\frac{2r-1}{2(2r+\gamma)}}.
\label{eq:deriv-rate}
\end{equation}
The state sensitivity of the in-class target $m_{\mathcal H,j}(y,u)=\sum_{i}q_i(u)h_{j,i}(y)$, the matrix with $(j,\ell)$ entry $\partial_\ell m_{\mathcal H,j}(y,u)$, inherits this rate uniformly over the control box $\mathcal U$,
\begin{equation}
\begin{aligned}
    &\sup_{u\in\mathcal U}\bigl|\partial_\ell\widehat m_j(y,u)-\partial_\ell m_{\mathcal H,j}(y,u)\bigr|\le \\ &\Bigl(\sup_{u\in\mathcal U}\norm{q(u)}_1\Bigr)\,\max_i\,\bigl|\partial_\ell\widehat h_{j,i}(y)-\partial_\ell h_{j,i}(y)\bigr|.
\label{eq:deriv-controlled}
\end{aligned}
\end{equation}
\end{theorem}

\noindent The sensitivity exponent $(2r-1)/(2(2r+\gamma))$ falls short of the prediction exponent $r/(2r+\gamma)$ by exactly $1/(2(2r+\gamma))$ and tends to zero as $r\to\tfrac12$. This is the central separation, a derivative penalty consistent with the classical function-versus-derivative gap \citep{stone1982optimal}. The two exponents are stated in different norms, excess risk in $L^2(\rho_Y)$ for prediction and sup norm for the derivative; indeed, the reproducing property bounds the sup-norm function error at the same order as \eqref{eq:deriv-rate}, so the upper bounds alone do not separate the two objects in a common norm. Proposition~\ref{prop:lb} supplies that separation: it places both objects in the sup norm and shows the one-order gap is a property of the estimation problem. Optimality of \eqref{eq:deriv-rate} in the $(r,\gamma)$ scale is open; sharper sup-norm rates hold in specific H\"older and Sobolev scales \citep{liu2023estimation}. Three remarks delimit the scope. First, the bound controls distance to the derivative of the in-class target $m_{\mathcal H,j}$, not to the true Jacobian $\partial_\ell m_j$; the remaining gap is the block-class approximation gap plus the dependence leakage of Proposition~\ref{prop:leakage}, both measured separately in the experiments. Second, the controlled statement \eqref{eq:deriv-controlled} follows from the channelwise bound because excitation renders the channels separately identifiable (supplement). Third, the theorem governs the convex structured-ridge surrogate, not the trained low-rank factorization reported in the experiments; it bounds the statistical and random-feature error terms, leaving the rank and optimization terms to the error decomposition and ablations in the supplement, so recovery by the trained low-rank model is an empirical finding. The proof converts RKHS-norm control into uniform derivative control via the derivative-reproducing property of smooth one-dimensional RKHSs \citep{zhou2008derivative}, which block-diagonalizes across variables under the additive kernel.


\begin{proposition}[Lower bound for sensitivity recovery]
\label{prop:lb}
Fix $j$, $\ell$, and an integer $m\ge2$, and let $\mathcal F_m$ be the class of block-additive predictors $y\mapsto c+\sum_{m'}f_{j\leftarrow m'}(y_{m'})$ sharing the structure of \eqref{eq:additive}, in which the component $f_{j\leftarrow\ell}$ ranges over a unit H\"older ball $\mathcal C^{m}$ on a compact interval and all other components are fixed; the data are $n$ i.i.d.\ window-response pairs with sub-Gaussian additive noise whose conditional variance is bounded below by a positive constant and whose $\ell$-marginal design density is bounded away from zero. Then
$\inf_{\widehat\Gamma}\sup_{f\in\mathcal F_m}\E\,\lVert\widehat\Gamma[j,\ell]-\partial_\ell f\rVert_{\infty}\gtrsim(n/\log n)^{-\frac{m-1}{2m+1}}$,
while $\partial_\ell f$ is estimable over $\mathcal F_m$ in sup norm at the rate $(n/\log n)^{-\frac{m-1}{2m+1}}$ and $f$ itself at the strictly faster rate $(n/\log n)^{-\frac{m}{2m+1}}$, so both exponents are sharp on $\mathcal F_m$.
\end{proposition}

All three statements reduce to univariate H\"older regression, where the rates are classical \citep{stone1982optimal,kolassa2020introduction}; the reduction is given in the supplement. No estimator can therefore recover the signed sensitivity at the rate at which the predictor is estimable. The deletion-over-sensitivity ordering is thus a comparison of an upper bound to a lower bound: within $\mathcal F_m$ the deletion cost is estimable at the function rate (Proposition~\ref{prop:deletion}), strictly faster than the unbeatable sensitivity rate $(n/\log n)^{-(m-1)/(2m+1)}$, so the ordering is not an artifact of loose constants.

\paragraph{Screening by deletion cost.}
Whether a variable can be dropped has a closed-form answer here: because the predictor is the sum \eqref{eq:additive}, deleting block $\ell$ and refitting the intercept raises the population risk by exactly $V[j,\ell]=\Var(f_{j\leftarrow\ell})$ (Proposition~\ref{prop:deletion}). Unlike the sensitivities, deletion costs are estimable at the prediction rate, with no derivative penalty, and derivative energy only upper-bounds them, so the mean of $\Gamma$ can vanish on a variable whose deletion cost is high. 

\begin{proposition}[Exact deletion cost]
\label{prop:deletion}
Let $f^\star=\sum_m f^\star_{j\leftarrow m}$ be the population additive least-squares predictor of output $j$ with centered components, and $K_{mm'}=\Cov(f^\star_{j\leftarrow m},f^\star_{j\leftarrow m'})$. (i) Removing block $\ell$ and refitting the intercept increases the population risk by exactly $\Var(f^\star_{j\leftarrow\ell})$. (ii) Allowing scalar reweighting of the remaining components, the increase is the Schur complement $K_{\ell\ell}-K_{\ell,-\ell}K_{-\ell,-\ell}^{+}K_{-\ell,\ell}$. (iii) Under a compatibility condition on the component spaces and bounded components, these deletion scores are estimable at the prediction rate $n^{-r/(2r+\gamma)}$ for every $r\ge\tfrac12$, with no derivative penalty and no threshold. (iv) If variable $\ell$'s window law satisfies a Poincar\'e inequality with constant $c_\ell$, then $\Var(f^\star_{j\leftarrow\ell})\le c_\ell\,\E\lVert\nabla f^\star_{j\leftarrow\ell}\rVert^2$, so derivative energy upper-bounds the deletion cost and does not lower-bound it in general.
\end{proposition}
The population residual is $L^2$-orthogonal to every component space, which gives (i) directly and (ii) as the least-squares projection of $f^\star_{j\leftarrow\ell}$ onto the remaining components; (iii) transfers the prediction-rate bound through the compatibility condition, and (iv) is the Poincar\'e inequality applied to the centered component. Score (i) is the population risk increase from removing one centered component while the remaining components stay fixed and only the intercept is refit; it equals NAVAR's variance-of-contributions score. Refitting the remaining components can only lower this cost, so (i) upper-bounds the leave-one-covariate-out importance of \citet{lei2018distribution} with an additive refit, with equality under independent coordinates, where (i) is also the unnormalized first-order Sobol' index of the fitted predictor \citep{sobol1993sensitivity}. The supplement gives the full proof, the reweighted and fully refitted costs, and a correlated example in which the refitted cost is smaller.

\begin{remark}[Feature budget]
\label{rem:budget}
The finite-feature ridge estimator attains the rate of Theorem~\ref{thm:deriv} once $D\gtrsim n^{(2r+3)/(2r+\gamma)}$, a sufficient budget, not a lower bound (shown in the supplement); at the illustrative exponents $r=\tfrac34$, $\gamma=\tfrac14$ of Figure~\ref{fig:rates} this is $D\gtrsim n^{2.57}$, far above the feature counts used. The closed forms of Proposition~\ref{thm:influence} are exact at every $D$, so the budget separates exactness of the readout from recovery of the population target; the cross-draw stability observed in practice is empirical, beyond what the budget guarantees.
\end{remark}

Under the latent-operator transfer conditions of the supplement, the single-step bounds extend to multi-step horizons with a worst-case factor $H_\rho$ and a dictionary-dependent latent-closure floor $\varepsilon_{\mathrm{proj}}$, so for a fixed dictionary, a multi-step error that fails to shrink with $n$ is consistent with a latent-closure floor rather than insufficient data; the re-encoded $H$-step sensitivity obeys a companion envelope (details in the supplement).

\section{Numerical Experiments}
\label{sec:experiments}

Because the paper claims an ordering of recovery rates, every sensitivity comparison is reported alongside prediction accuracy. We use three benchmarks: a designed additive system (Benchmark~1), a reactor with analytic Jacobians (Benchmark~2), and the Tennessee Eastman process (Benchmark~3); a correlated-variable stress test isolating the leakage of Proposition~\ref{prop:leakage} is deferred to the supplement. Each is detailed in its subsection.

\paragraph{Protocol and reproducibility.}
Every dataset is a set of independent trajectories split by trajectory identity; standardization uses only the training split, and every ground-truth Jacobian is converted to standardized coordinates before scoring. The proposed model uses the lag-typed per-variable lift, with $L{=}1$ on the Markov systems and two data-selected pair blocks on the CSTR; Table~\ref{tab:settings} lists its settings, and the supplement gives the full protocol and every baseline's hyperparameters and selection rule, since the methods do not share a single configuration. Deep-learning models train on one NVIDIA A100 80GB GPU (not fully used); linear and dictionary baselines are closed-form CPU solves. Hyperparameters are selected on validation. Figures~\ref{fig:rates}--\ref{fig:threshold_del} and Table~\ref{tab:cstr_main} show single reference runs, and ten-run repetitions on Benchmarks~1--3 are summarized next to them; code, seeds, and versions accompany the release.

\begin{table}[t]
\centering
\caption{Proposed-model settings: features $D$ per block, latent dimension $d_z$, bandwidth $\sigma$, and window $L$. The CSTR model adds two 128-feature pair blocks; Benchmark~4 is the correlated-input test of the supplement, which gives the full settings.}
\label{tab:settings}
\begin{tabular}{@{}lcccc@{}}
\toprule
Benchmark & $D$ & $d_z$ & $\sigma$ & $L$ \\
\midrule
B1 (designed additive) & 64  & 40  & 1.0 & 1 \\
B2 (CSTR)              & 128 & 64  & 3.0 & 1 \\
B3 (TEP, recovery)     & 300 & 128 & 3.0 & 6 \\
B3 (TEP, screening)    & 300 & 128 & 2.0 & 3 \\
B4 (correlated inputs) & 300 & 40  & 1.0 & 1 \\
\bottomrule
\end{tabular}
\end{table}

\paragraph{Baselines.}
We compare against representative methods from every family that yield variable-level attributions: linear system identification (VAR/ARX, sparse VAR), Koopman methods (DMDc, EDMDc, a global random-feature Koopman model, a learned-dictionary autoencoder), neural Granger methods (GVAR, NAVAR, JRNGC) with controls as exogenous channels, and black-box predictors (MLP, TCN) attributed by autograd or integrated gradients. Accuracies count as matched when one-step nRMSE lies within a factor $\tau{=}1.5$ of the best model on that system; models outside the band are reported for reference but excluded from sensitivity rankings.

\paragraph{Metrics.}
Prediction is the normalized RMSE (nRMSE). State recovery uses the relative Frobenius error ${\rm RelFrob}_\Gamma$ and ${\rm PDev}_\Gamma$, the Pearson correlation of the mean-centered recovered and true tensors, which isolates the state-varying part that a constant Jacobian cannot represent (scoring $0$ for such a predictor). Actuator recovery uses ${\rm RelFrob}_\Lambda$ and the signed-support F1 ${\rm S\text{-}F1}_\Lambda$, which penalizes a correct magnitude with the wrong sign. The mixed term is summarized by a ratio of mixed-sensitivity norms with near-zero ground truth, instantiated per benchmark (on the reactor, $\lVert\tilde\Xi^{(\dot Q)}\rVert/\lVert\tilde\Xi^{(F)}\rVert$), and screening by the closed-form deletion cost of Proposition~\ref{prop:deletion}. Formal definitions are in the supplement.

\subsection{Benchmark 1: in-class recovery and finite-data rates}
\label{subsec:bench1}
Benchmark~1 is a designed additive nonlinear system, built in observation space, so the data are not produced by the lifting that is later trained:
\begin{equation}
\begin{aligned}
y_{j,t+1}={}&a_j y_{j,t}+\sum_{\ell\in S_j}\alpha_{j\ell}\tanh(c_{j\ell}y_{\ell,t})\\
&+\sum_{i=1}^{n_u}u_{i,t}\Bigl[\sum_{\ell\in S_{ij}}\beta_{ij\ell}\sin(d_{ij\ell}y_{\ell,t})+b_{ij}\Bigr]+\eta_{j,t},
\end{aligned}
\label{eq:bench1}
\end{equation}
with sparse supports $S_j,S_{ij}$, Gaussian controls, observation noise $\eta_{j,t}$, and coefficients and exact Jacobians given in the supplement. The state-independent gain $b_{ij}$ is linear in $u$ and independent of $y$, so the trained model carries it in the constant coordinate and its mixed sensitivity is identically zero, the designed analogue of the additive $\dot Q$ effect in Benchmark~2. The system is Markov-1, so its reference window is $L{=}1$. Its population regression function lies in the additive controlled class, so this benchmark isolates finite-feature, finite-rank, estimation, and optimization error rather than block-class approximation error; across four independent feature draws, the block $\hat\Gamma$ has mean pairwise correlation $0.996$, against $0.07$ for the coordinate-level feature-energy score, the reparameterization stability predicted in Section~\ref{sec:influence}. Against the generator's exact Jacobians, the trained low-rank model recovers $\Gamma$ and $\Xi$ at Pearson correlations $0.969$ and $0.851$ (supplement).

\begin{figure}[t]
\centering
\includegraphics[width=\columnwidth]{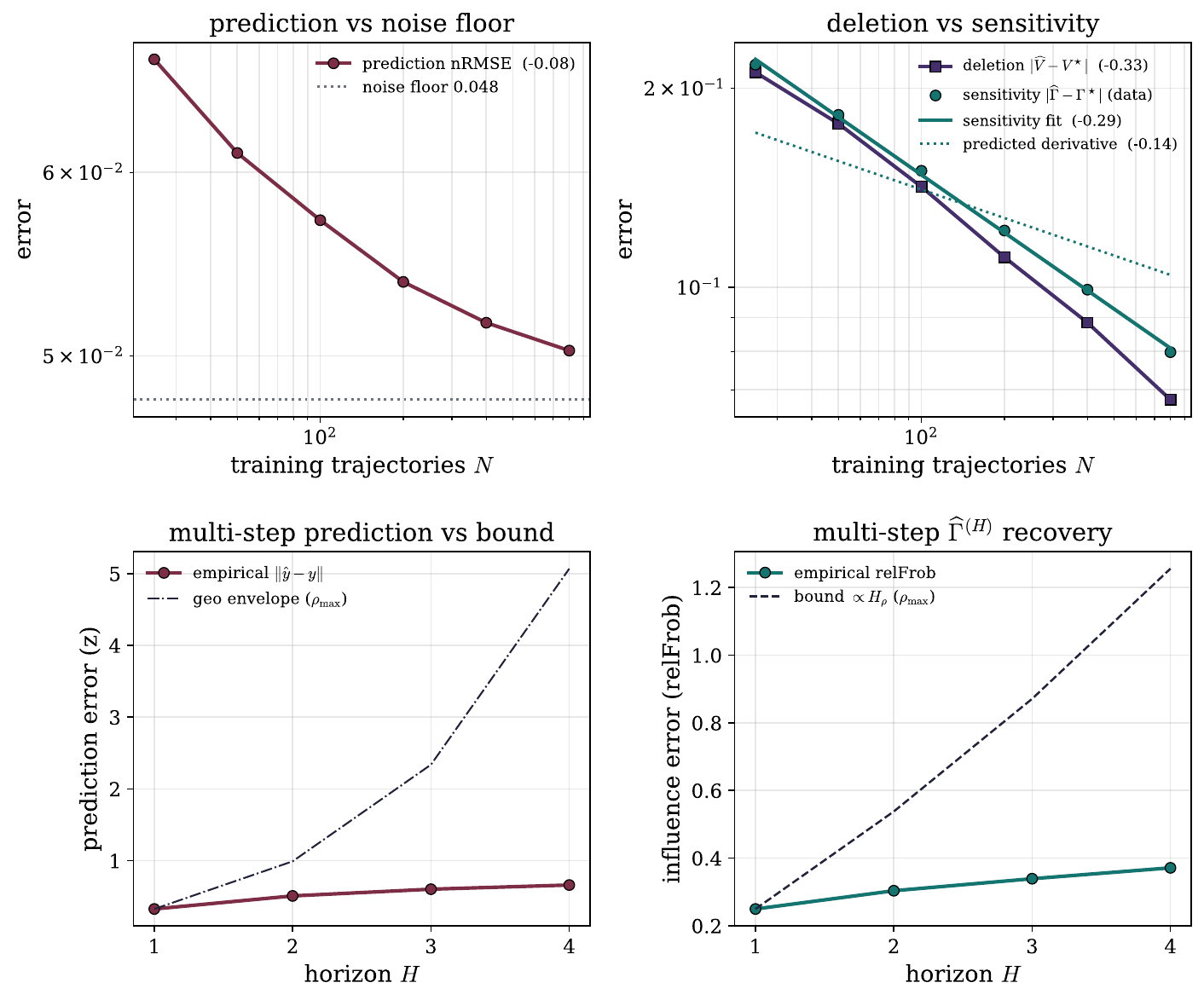}
\caption{Finite-data behavior on Benchmark~1 (reference run; the ten-run summary is in the text). Top, the recoverability ordering: prediction nRMSE approaches the noise floor (left) while the deletion error decays faster than the signed-sensitivity error (log-log, right; dotted line an illustrative reference slope from Theorem~\ref{thm:deriv}). Bottom: prediction and state-sensitivity error stay inside their $H_\rho$ envelopes at every horizon, consistent with the Section~\ref{sec:influence} companion bound.}
\label{fig:rates}
\end{figure}

Figure~\ref{fig:rates} (top) shows the finite-data ordering for the structured-ridge surrogate in the reference run. Prediction nRMSE approaches the analytic noise floor $0.048$, which makes its slope difficult to resolve, while the deletion-cost error decays at fitted slope $-0.33$ and the signed state-sensitivity error at the shallower $-0.29$, staying above deletion at every $N$ with a widening gap. Across ten structured-ridge repetitions that redraw the training trajectories and random features, with the system and evaluation set fixed, deletion-cost error decays faster than signed state-sensitivity error in every run over $N\in[25,800]$, with fitted slopes $-0.317\pm0.008$ and $-0.288\pm0.007$ (mean $\pm$ SD) and a paired 95\% bootstrap CI of $[0.025,0.033]$ for the sensitivity-minus-deletion slope difference. The dotted line shows the illustrative slope $-1/7$ obtained from
Theorem~\ref{thm:deriv} at $r=\tfrac34$ and $\gamma=\tfrac14$. Rolling the latent state forward (bottom), both the prediction and the multi-step state-sensitivity error stay well inside their $H_\rho$ envelopes at every horizon; a latent-closure floor $\varepsilon_{\rm proj}\approx0.19$ persists and does not shrink with $n$, so a multi-step error that fails to shrink is consistent with a latent-closure floor rather than insufficient data (companion bound of Section~\ref{sec:influence}, full statement in the supplement). Fitting $L{=}2$ to this Markov-1 system keeps the true lag dominant: over ten paired runs the current-lag $\hat\Gamma$ correlates with the exact Jacobian at $0.9401\pm0.0045$ ($0.967$ at $L{=}1$), while residual attribution persists on the unnecessary lag, which carries $0.230\pm0.024$ of the current lag's RMS derivative magnitude, and one-step nRMSE rises from $0.112$ to $0.133$ (this test draws independent features for each lag block; supplement). Because the closed forms read the fitted model exactly and impose no lag sparsity, the window length remains a modeling choice rather than an output of the readout.

\subsection{Benchmark 2: ground-truth recovery on a nonlinear reactor}
\label{subsec:cstr}
\begin{figure}[t]
\centering
\includegraphics[width=\columnwidth]{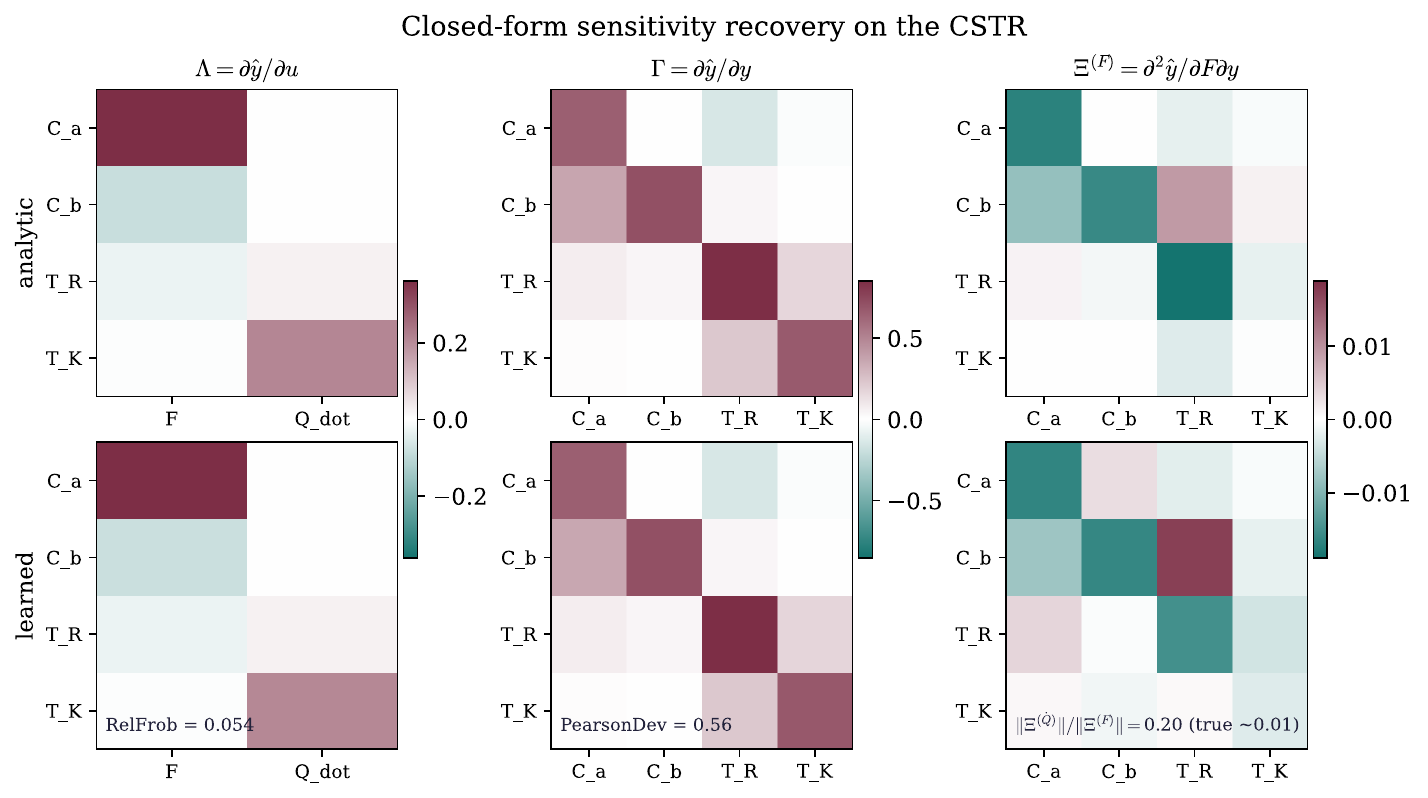}
\caption{Closed-form recovery on the CSTR (Benchmark~2): analytic (top) versus recovered (bottom) $\Lambda$, $\Gamma$, $\Xi^{(F)}$ at held-out operating points.}
\label{fig:cstr_recovery}
\end{figure}

Benchmark~2 is the CSTR reactor from the \texttt{do-mpc} gallery \citep{fiedler2023mpc}, with state $(C_A,C_B,T_R,T_K)$ and controls $(F,\dot Q)$, whose exact Jacobians (dynamics and derivations in the supplement) supply ground truth for $\Gamma$, $\Lambda$, $\Xi$. It validates Proposition~\ref{thm:influence} on a physical system rather than ranking methods, and its near-polynomial dynamics favor a correctly specified dictionary. Figure~\ref{fig:cstr_recovery} overlays analytic against recovered sensitivities: $\Lambda$ is recovered at ${\rm RelFrob}_\Lambda\,0.054$ with signed support ($F\!\to\!\{C_A,C_B,T_R\}$, $\dot Q\!\to\!\{T_K\}$) correct up to the sign-ambiguous $F\!\to\!T_R$ edge that vanishes near $T_R{=}130^\circ$C; the state-varying part of $\Gamma$ at ${\rm PDev}_\Gamma\,0.56$; and the mixed ratio $0.20$ indicates that the additive $\dot Q$ effect on $T_K$ is carried by the constant coordinate rather than synthesized from state features. Each panel is a direct picture of the closed forms of Proposition~\ref{thm:influence}.

Over ten paired runs that redraw the data, evaluation points, features, and initialization, the proposed model improves on EDMDc in actuator recovery in every pair: ${\rm RelFrob}_\Lambda$ $0.051\pm0.007$ versus $0.092\pm0.004$, and signed-support F1 $0.882\pm0.003$ versus $0.869\pm0.008$ (paired 95\% bootstrap CI of the F1 gain $[0.0081,0.0183]$). Mean one-step nRMSE is $0.0120\pm0.0030$ for the proposed model and $0.0108\pm0.0007$ for EDMDc; nine of the ten pairs satisfy the $\tau{=}1.5$ matching criterion, and all ten are retained in these statistics (per-pair results in the supplement). Table~\ref{tab:cstr_main} gives the reference-run comparison with the attributing baselines: within the $\tau$ band, EDMDc is the only baseline that forecasts comparably, and the proposed model attains the lowest one-step error ($0.009$) and the highest actuator signed-support F1 ($0.887$). EDMDc, a correctly specified dictionary, has the higher state-varying Jacobian correlation (${\rm PDev}_\Gamma$ $0.805$ versus $0.558$ in the reference run, $0.836$ versus $0.625$ over the ten runs), and a more flexible MLP, at roughly twice the best one-step error, reaches $0.641$ in the reference run, as anticipated for near-polynomial dynamics; the proposed $\Gamma$ recovers the state-varying pattern but not its magnitude (${\rm RelFrobDev}_\Gamma\,1.354$; supplement). The mixed-sensitivity ratio is a separate diagnostic that EDMDc does not report; the proposed model's $0.200$ is the lowest in Table~\ref{tab:cstr_main}, against a ground truth near $0.01$. The reported model promotes a few data-selected pair blocks; the pure-singleton ablation, which incurs a residual on the coupled $T_R$ block, and the pair-selection rule are in the supplement.

\begin{table}[t]
\centering
\caption{CSTR (Benchmark~2) recovery across attribution baselines in a single reference run ($\Gamma$ at held-out operating points). ${\rm PDev}_\Gamma$ (PearsonDev) scores the state-varying part of $\Gamma$; ${\rm S\text{-}F1}_\Lambda$ the signed support of $\Lambda$; the $\Xi$ ratio has ground truth near zero.}
\label{tab:cstr_main}
\begin{tabular}{@{}lcccc@{}}
\toprule
Method & nRMSE $\downarrow$ & PDev$_\Gamma$ $\uparrow$ & S-F1$_\Lambda$ $\uparrow$ & $\Xi$ ratio \\
\midrule
EDMDc          & 0.010 & 0.805 & 0.871 & n/a   \\
Global RFF     & 0.098 & 0.098 & 0.839 & 0.692 \\
Koopman AE     & 0.038 & 0.372 & 0.877 & 0.258 \\
MLP/TCN        & 0.019 & 0.641 & 0.860 & n/a   \\
Proposed       & 0.009 & 0.558 & 0.887 & 0.200 \\
\bottomrule
\end{tabular}
\end{table}

\subsection{Benchmark 3: scale and structure on the Tennessee Eastman Process}
\label{subsec:tep}
Benchmark~3 is the Tennessee Eastman Process \citep{downs1993plant, rieth2017issues}, a high-fidelity industrial simulation with $n_y{=}41$ measured and $n_u{=}11$ manipulated variables coupled through material and energy recycle, a standard testbed for process monitoring \citep{lindner2019comparative}. It tests whether recovery survives dimension and coupling that the reactor cannot exhibit. We use a PRBS-excited simulator record for recovery and the fault-free closed-loop record of \citet{rieth2017issues} for screening (supplement).

\begin{figure}[t]
\centering
\includegraphics[width=\columnwidth]{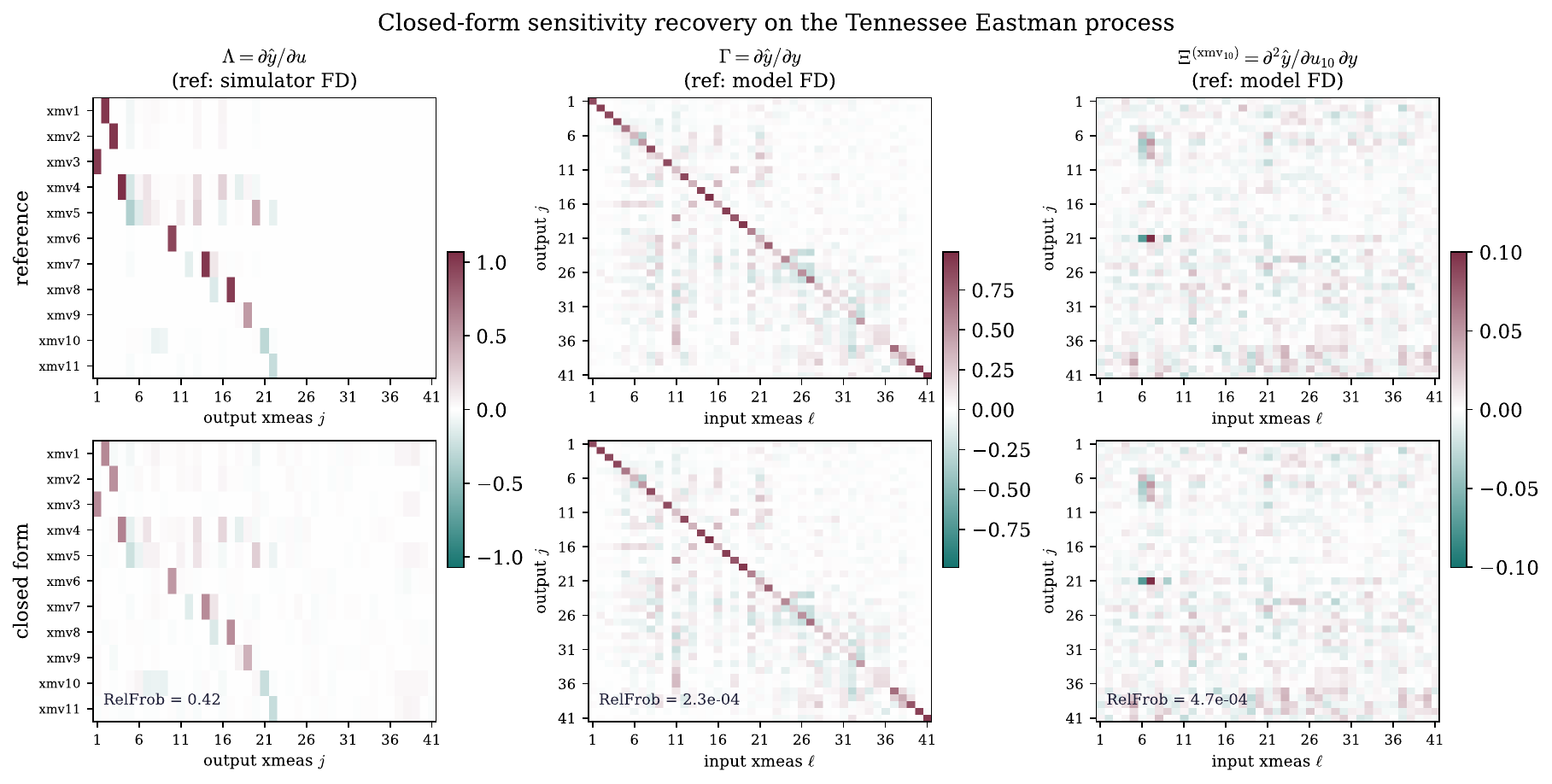}
\caption{Closed-form recovery on TEP (Benchmark~3, one training seed): reference (top) versus recovered (bottom) $\Lambda$, $\Gamma$, $\Xi$.}
\label{fig:tep_recovery}
\end{figure}

\paragraph{Actuator recovery.} On the fixed recovery dataset, ten training seeds give ${\rm RelFrob}_\Lambda\,0.404\pm0.007$ against the simulator's open-loop actuator response, versus $0.861$ for a deterministic EDMDc fit, lower in all ten runs. In the reference run of Figure~\ref{fig:tep_recovery}, compared against ten baselines (supplement), the proposed model attains the lowest actuator error within the $\tau$ band, $0.418$ versus $0.496$ for the closest competitor, Koopman AE. The recovery data are well excited: the residual-control covariance has minimum eigenvalue $0.883$. Excitation matters for $\Gamma$ as well as $\Lambda$, since weakly excited controls make state and control contributions hard to separate. The state and mixed readouts match model finite differences to ${\rm RelFrob}$ $2.3{\times}10^{-4}$ and $4.7{\times}10^{-4}$, establishing the accuracy of the derivative formulas of Proposition~\ref{thm:influence} on a $41$-dimensional model.

\begin{figure}[t]
\centering
\includegraphics[width=\columnwidth]{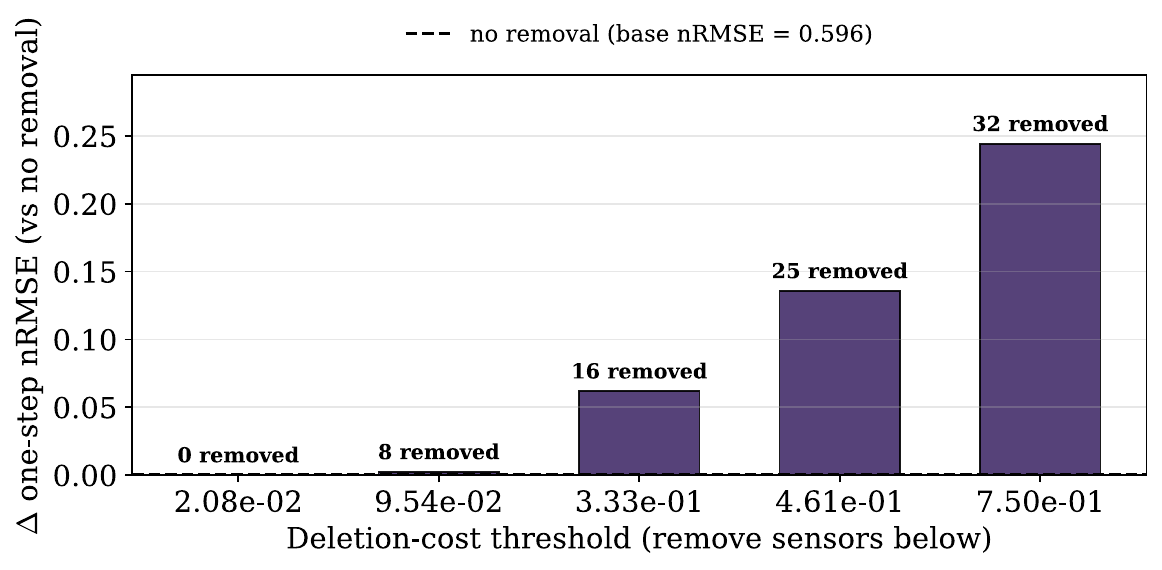}
\caption{Thresholded sensor removal on the closed-loop TEP record. With the trained predictor frozen, all sensors below each deletion-cost threshold are replaced by their means at every lag; bars show the increase in one-step nRMSE over the no-removal value $0.596$.}
\label{fig:threshold_del}
\end{figure}

\paragraph{Screening on the closed-loop record.} The screening is the concrete payoff from a closed-loop plant trained only on fault-free data. The deletion cost of Proposition~\ref{prop:deletion} is read from the trained weights and empirical component covariances. Figure~\ref{fig:threshold_del} freezes the trained predictor, replaces every sensor whose cost falls below a threshold by its mean at all lags, and reports the increase in one-step nRMSE over the no-removal value $0.596$: error stays near baseline while only low-cost sensors are removed and rises once high-cost sensors are cut. Under the same frozen predictor and single-sensor mean substitution, the score recovers $9$ of the $10$ highest-impact sensors in one pass (supplement), matching permutation importance in top-ten recovery ($9$ of $10$, with $41$ model evaluations) and exceeding sampled Shapley values ($8$ of $10$, with about $2.5{\times}10^{3}$).

\section{Conclusion}
This paper asks a question that forecasting accuracy leaves unanswered: in a controlled Koopman model, which variables and actuators influence a given output, with what signs and after what delays. A standard lift mixes every variable inside its latent coordinates, so coordinate-level attribution read from it is arbitrary and unstable across feature draws. We remove this ambiguity by lifting each variable through its own feature block, which makes the state, actuator, and mixed sensitivities exact functions of the trained weights, free of the internal coordinates and needing no backpropagation or finite differencing. These quantities are not equally easy to recover: whether a variable matters is recoverable at the prediction rate, while its signed effect is provably harder. Experiments verify the closed forms to numerical precision, show faster decay of deletion-cost error than sensitivity error in all ten structured-ridge repetitions on a designed system, and find that the trained model's actuator sensitivities have lower error than EDMDc's in every repeated run on a reactor with analytic Jacobians and on the Tennessee Eastman process. Extending the recovery guarantees to the trained low-rank model, to dependent data, and to richer variable interactions remains open.

\section*{Acknowledgments}
This work was supported in part by the National Science Foundation (NSF) under Award Nos.~2311969 and 2550567; the Air Force Office of Scientific Research (AFOSR) under Award No.~FA9550-26-1-B296; the U.S. Army Research Office (ARO) under Award No.~W911NF-24-2-0166; and the Office of Naval Research (ONR) under Award No.~N00014-23-1-2850.

\bibliography{aaai2027}

@article{stone1985additive,
  title={Additive regression and other nonparametric models},
  author={Stone, Charles J},
  journal={The annals of Statistics},
  pages={689--705},
  year={1985},
  publisher={JSTOR}
}

@article{raskutti2012minimax,
  title={Minimax-optimal rates for sparse additive models over kernel classes via convex programming.},
  author={Raskutti, Garvesh and J Wainwright, Martin and Yu, Bin},
  journal={Journal of machine learning research},
  volume={13},
  number={2},
  year={2012}
}

@article{durrande2013anova,
  title={ANOVA kernels and RKHS of zero mean functions for model-based sensitivity analysis},
  author={Durrande, Nicolas and Ginsbourger, David and Roustant, Olivier and Carraro, Laurent},
  journal={Journal of Multivariate Analysis},
  volume={115},
  pages={57--67},
  year={2013},
  publisher={Elsevier}
}

@article{nuske2023finite,
  title={Finite-data error bounds for Koopman-based prediction and control},
  author={N{\"u}ske, Feliks and Peitz, Sebastian and Philipp, Friedrich and Schaller, Manuel and Worthmann, Karl},
  journal={Journal of Nonlinear Science},
  volume={33},
  number={1},
  pages={14},
  year={2023},
  publisher={Springer}
}

@article{schaller2023towards,
  title={Towards reliable data-based optimal and predictive control using extended DMD},
  author={Schaller, Manuel and Worthmann, Karl and Philipp, Friedrich and Peitz, Sebastian and N{\"u}ske, Feliks},
  journal={IFAC-PapersOnLine},
  volume={56},
  number={1},
  pages={169--174},
  year={2023},
  publisher={Elsevier}
}

@article{philipp2024error,
  title={Error bounds for kernel-based approximations of the Koopman operator},
  author={Philipp, Friedrich M and Schaller, Manuel and Worthmann, Karl and Peitz, Sebastian and N{\"u}ske, Feliks},
  journal={Applied and Computational Harmonic Analysis},
  volume={71},
  pages={101657},
  year={2024},
  publisher={Elsevier}
}

@article{kohne2025error,
  title={{$L^\infty$}-error bounds for approximations of the {K}oopman operator by kernel extended dynamic mode decomposition},
  author={K{\"o}hne, Frederik and Philipp, Friedrich M and Schaller, Manuel and Schiela, Anton and Worthmann, Karl},
  journal={SIAM journal on applied dynamical systems},
  volume={24},
  number={1},
  pages={501--529},
  year={2025},
  publisher={SIAM}
}

@article{williams2015data,
  title={A data--driven approximation of the {K}oopman operator: Extending dynamic mode decomposition},
  author={Williams, Matthew O and Kevrekidis, Ioannis G and Rowley, Clarence W},
  journal={Journal of Nonlinear Science},
  volume={25},
  number={6},
  pages={1307--1346},
  year={2015},
  publisher={Springer}
}

@article{proctor2016dynamic,
  title={Dynamic mode decomposition with control},
  author={Proctor, Joshua L and Brunton, Steven L and Kutz, J Nathan},
  journal={SIAM Journal on Applied Dynamical Systems},
  volume={15},
  number={1},
  pages={142--161},
  year={2016},
  publisher={SIAM}
}

@article{korda2018linear,
  title={Linear predictors for nonlinear dynamical systems: Koopman operator meets model predictive control},
  author={Korda, Milan and Mezi{\'c}, Igor},
  journal={Automatica},
  volume={93},
  pages={149--160},
  year={2018},
  publisher={Elsevier}
}

@inproceedings{surana2016koopman,
  title={Koopman operator based observer synthesis for control-affine nonlinear systems},
  author={Surana, Amit},
  booktitle={2016 IEEE 55th Conference on Decision and Control (CDC)},
  pages={6492--6499},
  year={2016},
  organization={IEEE}
}

@article{bruder2021advantages,
  title={Advantages of bilinear Koopman realizations for the modeling and control of systems with unknown dynamics},
  author={Bruder, Daniel and Fu, Xun and Vasudevan, Ram},
  journal={IEEE Robotics and Automation Letters},
  volume={6},
  number={3},
  pages={4369--4376},
  year={2021},
  publisher={IEEE}
}

@article{otto2021koopman,
  title={Koopman operators for estimation and control of dynamical systems},
  author={Otto, Samuel E and Rowley, Clarence W},
  journal={Annual Review of Control, Robotics, and Autonomous Systems},
  volume={4},
  number={1},
  pages={59--87},
  year={2021},
  publisher={Annual Reviews}
}

@article{brunton2021modern,
  title={Modern Koopman theory for dynamical systems},
  author={Brunton, Steven L and Budi{\v{s}}i{\'c}, Marko and Kaiser, Eurika and Kutz, J Nathan},
  journal={arXiv preprint arXiv:2102.12086},
  year={2021}
}

@article{duvenaud2011additive,
  title={Additive {G}aussian processes},
  author={Duvenaud, David and Nickisch, Hannes and Rasmussen, Carl Edward},
  journal={arXiv preprint arXiv:1112.4394},
  year={2011}
}

@article{agarwal2021neural,
  title={Neural additive models: Interpretable machine learning with neural nets},
  author={Agarwal, Rishabh and Melnick, Levi and Frosst, Nicholas and Zhang, Xuezhou and Lengerich, Ben and Caruana, Rich and Hinton, Geoffrey E},
  journal={Advances in neural information processing systems},
  volume={34},
  pages={4699--4711},
  year={2021}
}

@article{rahimi2007random,
  title={Random features for large-scale kernel machines},
  author={Rahimi, Ali and Recht, Benjamin},
  journal={Advances in neural information processing systems},
  volume={20},
  year={2007}
}

@article{bevanda2024nonparametric,
  title={Nonparametric control Koopman operators},
  author={Bevanda, Petar and Driessen, Bas and Iacob, Lucian Cristian and Sosnowski, Stefan and T{\'o}th, Roland and Hirche, Sandra},
  journal={IEEE Transactions on Automatic Control},
  year={2026},
  publisher={IEEE}
}

@article{rudi2017generalization,
  title={Generalization properties of learning with random features},
  author={Rudi, Alessandro and Rosasco, Lorenzo},
  journal={Advances in neural information processing systems},
  volume={30},
  year={2017}
}

@article{chew2023granger,
  title={Granger causality using Jacobian in neural networks},
  author={Suryadi and Chew, Lock Yue and Ong, Yew-Soon},
  journal={Chaos: An Interdisciplinary Journal of Nonlinear Science},
  volume={33},
  number={2},
  pages={023126},
  year={2023},
  publisher={AIP Publishing LLC}
}

@article{zhou2024jacobian,
  title={Jacobian regularizer-based neural {G}ranger causality},
  author={Zhou, Wanqi and Bai, Shuanghao and Yu, Shujian and Zhao, Qibin and Chen, Badong},
  journal={arXiv preprint arXiv:2405.08779},
  year={2024}
}

@article{marcinkevivcs2021interpretable,
  title={Interpretable models for {G}ranger causality using self-explaining neural networks},
  author={Marcinkevi{\v{c}}s, Ri{\v{c}}ards and Vogt, Julia E},
  journal={arXiv preprint arXiv:2101.07600},
  year={2021}
}

@article{tank2021neural,
  title={Neural {G}ranger causality},
  author={Tank, Alex and Covert, Ian and Foti, Nicholas and Shojaie, Ali and Fox, Emily},
  journal={arXiv preprint arXiv:1802.05842},
  year={2018}
}

@article{liu2024explaining,
  title={Explaining time series via contrastive and locally sparse perturbations},
  author={Liu, Zichuan and Zhang, Yingying and Wang, Tianchun and Wang, Zefan and Luo, Dongsheng and Du, Mengnan and Wu, Min and Wang, Yi and Chen, Chunlin and Fan, Lunting and others},
  journal={arXiv preprint arXiv:2401.08552},
  year={2024}
}

@article{stone1982optimal,
  title={Optimal global rates of convergence for nonparametric regression},
  author={Stone, Charles J},
  journal={The annals of statistics},
  pages={1040--1053},
  year={1982},
  publisher={JSTOR}
}

@article{zhou2008derivative,
  title={Derivative reproducing properties for kernel methods in learning theory},
  author={Zhou, Ding-Xuan},
  journal={Journal of computational and Applied Mathematics},
  volume={220},
  number={1-2},
  pages={456--463},
  year={2008},
  publisher={Elsevier}
}

@article{fischer2020sobolev,
  title={Sobolev norm learning rates for regularized least-squares algorithms},
  author={Fischer, Simon and Steinwart, Ingo},
  journal={Journal of Machine Learning Research},
  volume={21},
  number={205},
  pages={1--38},
  year={2020}
}

@article{liu2023estimation,
  title={On the estimation of derivatives using plug-in kernel ridge regression estimators},
  author={Liu, Zejian and Li, Meng},
  journal={Journal of Machine Learning Research},
  volume={24},
  number={266},
  pages={1--37},
  year={2023}
}

@article{adebayo2018sanity,
  title={Sanity checks for saliency maps},
  author={Adebayo, Julius and Gilmer, Justin and Muelly, Michael and Goodfellow, Ian and Hardt, Moritz and Kim, Been},
  journal={Advances in neural information processing systems},
  volume={31},
  year={2018}
}

@inproceedings{ghorbani2019interpretation,
  title={Interpretation of neural networks is fragile},
  author={Ghorbani, Amirata and Abid, Abubakar and Zou, James},
  booktitle={Proceedings of the AAAI conference on artificial intelligence},
  volume={33},
  number={01},
  pages={3681--3688},
  year={2019}
}

@incollection{kindermans2019reliability,
  title={The (un) reliability of saliency methods},
  author={Kindermans, Pieter-Jan and Hooker, Sara and Adebayo, Julius and Alber, Maximilian and Sch{\"u}tt, Kristof T and D{\"a}hne, Sven and Erhan, Dumitru and Kim, Been},
  booktitle={Explainable AI: Interpreting, explaining and visualizing deep learning},
  pages={267--280},
  year={2019},
  publisher={Springer}
}

@inproceedings{bussmann2021neural,
  title={Neural additive vector autoregression models for causal discovery in time series},
  author={Bussmann, Bart and Nys, Jannes and Latr{\'e}, Steven},
  booktitle={International Conference on Discovery Science},
  pages={446--460},
  year={2021},
  organization={Springer}
}

@article{rupe2024causal,
  title={Causal discovery in nonlinear dynamical systems using Koopman operators},
  author={Rupe, Adam and DeSantis, Derek and Bakker, Craig and Kooloth, Parvathi and Lu, Jian},
  journal={arXiv preprint arXiv:2410.10103},
  year={2024}
}

@article{kaiser2018sparse,
  title={Sparse identification of nonlinear dynamics for model predictive control in the low-data limit},
  author={Kaiser, Eurika and Kutz, J Nathan and Brunton, Steven L},
  journal={Proceedings. Mathematical, physical, and engineering sciences},
  volume={474},
  number={2219},
  pages={20180335},
  year={2018}
}

@article{brunton2016discovering,
  title={Discovering governing equations from data by sparse identification of nonlinear dynamical systems},
  author={Brunton, Steven L and Proctor, Joshua L and Kutz, J Nathan},
  journal={Proceedings of the national academy of sciences},
  volume={113},
  number={15},
  pages={3932--3937},
  year={2016},
  publisher={National Academy of Sciences}
}

@article{lusch2018deep,
  title={Deep learning for universal linear embeddings of nonlinear dynamics},
  author={Lusch, Bethany and Kutz, J Nathan and Brunton, Steven L},
  journal={Nature communications},
  volume={9},
  number={1},
  pages={4950},
  year={2018},
  publisher={Nature Publishing Group UK London}
}

@inproceedings{liu2025kan,
  title={KAN: Kolmogorov--{A}rnold networks},
  author={Liu, Ziming and Wang, Yixuan and Vaidya, Sachin and Ruehle, Fabian and Halverson, James and Soljacic, Marin and Hou, Thomas and Tegmark, Max},
  booktitle={International conference on learning representations},
  volume={2025},
  pages={70367--70413},
  year={2025}
}

@article{hardle1989investigating,
  title={Investigating smooth multiple regression by the method of average derivatives},
  author={H{\"a}rdle, Wolfgang and Stoker, Thomas M},
  journal={Journal of the American statistical Association},
  volume={84},
  number={408},
  pages={986--995},
  year={1989},
  publisher={Taylor \& Francis}
}

@inproceedings{szabo2019kernel,
  title={On kernel derivative approximation with random Fourier features},
  author={Szab{\'o}, Zolt{\'a}n and Sriperumbudur, Bharath},
  booktitle={The 22nd International Conference on Artificial Intelligence and Statistics},
  pages={827--836},
  year={2019},
  organization={PMLR}
}

@article{fiedler2023mpc,
  title={do-mpc: Towards FAIR nonlinear and robust model predictive control},
  author={Fiedler, Felix and Karg, Benjamin and L{\"u}ken, Lukas and Brandner, Dean and Heinlein, Moritz and Brabender, Felix and Lucia, Sergio},
  journal={Control Engineering Practice},
  volume={140},
  pages={105676},
  year={2023},
  publisher={Elsevier}
}

@article{downs1993plant,
  title={A plant-wide industrial process control problem},
  author={Downs, James J and Vogel, Ernest F},
  journal={Computers \& chemical engineering},
  volume={17},
  number={3},
  pages={245--255},
  year={1993},
  publisher={Elsevier}
}

@inproceedings{rieth2017issues,
  title={Issues and advances in anomaly detection evaluation for joint human-automated systems},
  author={Rieth, Cory A and Amsel, Ben D and Tran, Randy and Cook, Maia B},
  booktitle={International Conference on Applied Human Factors and Ergonomics},
  pages={52--63},
  year={2017},
  organization={Springer}
}

@article{tonekaboni2020went,
  title={What went wrong and when? Instance-wise feature importance for time-series black-box models},
  author={Tonekaboni, Sana and Joshi, Shalmali and Campbell, Kieran and Duvenaud, David K and Goldenberg, Anna},
  journal={Advances in Neural Information Processing Systems},
  volume={33},
  pages={799--809},
  year={2020}
}

@inproceedings{crabbe2021dynamask,
  title={Explaining time series predictions with dynamic masks},
  author={Crabb{\'e}, Jonathan and Van Der Schaar, Mihaela},
  booktitle={International conference on machine learning},
  pages={2166--2177},
  year={2021},
  organization={PMLR}
}

@article{leung2021temporal,
  title={Temporal dependencies in feature importance for time series predictions},
  author={Leung, Kin Kwan and Rooke, Clayton and Smith, Jonathan and Zuberi, Saba and Volkovs, Maksims},
  journal={arXiv preprint arXiv:2107.14317},
  year={2021}
}

@article{chernozhukov2022automatic,
  title={Automatic debiased machine learning of causal and structural effects},
  author={Chernozhukov, Victor and Newey, Whitney K and Singh, Rahul},
  journal={Econometrica},
  volume={90},
  number={3},
  pages={967--1027},
  year={2022},
  publisher={Wiley Online Library}
}

@book{kolassa2020introduction,
  title={An introduction to nonparametric statistics},
  author={Kolassa, John E},
  year={2020},
  publisher={Chapman and Hall/CRC}
}

@article{lindner2019comparative,
  title={Comparative analysis of Granger causality and transfer entropy to present a decision flow for the application of oscillation diagnosis},
  author={Lindner, Brian and Auret, Lidia and Bauer, Margret and Groenewald, Jeanne WD},
  journal={Journal of Process Control},
  volume={79},
  pages={72--84},
  year={2019},
  publisher={Elsevier}
}

@article{nathaniel2025kausal,
  title={Deep Koopman operator framework for causal discovery in nonlinear dynamical systems},
  author={Nathaniel, Juan and Roesch, Carla and Buch, Jatan and DeSantis, Derek and Rupe, Adam and Lamb, Kara and Gentine, Pierre},
  journal={arXiv preprint arXiv:2505.14828},
  year={2025}
}

@article{adesunkanmi2024neurokoopman,
  title={NeuroKoopman Dynamic Causal Discovery},
  author={Adesunkanmi, Rahmat and Pokuri, Balaji Sesha Srikanth and Kumar, Ratnesh},
  journal={arXiv preprint arXiv:2404.16326},
  year={2024}
}

@article{cheng2023cuts,
  title={{CUTS}: Neural causal discovery from irregular time-series data},
  author={Cheng, Yuxiao and Yang, Runzhao and Xiao, Tingxiong and Li, Zongren and Suo, Jinli and He, Kunlun and Dai, Qionghai},
  journal={arXiv preprint arXiv:2302.07458},
  year={2023}
}

@inproceedings{cheng2024cuts+,
  title={{CUTS}+: High-dimensional causal discovery from irregular time-series},
  author={Cheng, Yuxiao and Li, Lianglong and Xiao, Tingxiong and Li, Zongren and Suo, Jinli and He, Kunlun and Dai, Qionghai},
  booktitle={Proceedings of the AAAI Conference on Artificial Intelligence},
  volume={38},
  number={10},
  pages={11525--11533},
  year={2024}
}

@article{kostic2022learning,
  title={Learning dynamical systems via Koopman operator regression in reproducing kernel Hilbert spaces},
  author={Kostic, Vladimir and Novelli, Pietro and Maurer, Andreas and Ciliberto, Carlo and Rosasco, Lorenzo and Pontil, Massimiliano},
  journal={Advances in Neural Information Processing Systems},
  volume={35},
  pages={4017--4031},
  year={2022}
}

@article{kostic2023koopman,
  title={Koopman operator learning: Sharp spectral rates and spurious eigenvalues},
  author={Kostic, Vladimir and Lounici, Karim and Novelli, Pietro and Pontil, Massimiliano},
  journal={arXiv preprint arXiv:2302.02004},
  year={2023}
}

@article{lei2018distribution,
  title={Distribution-free predictive inference for regression},
  author={Lei, Jing and G’Sell, Max and Rinaldo, Alessandro and Tibshirani, Ryan J and Wasserman, Larry},
  journal={Journal of the American Statistical Association},
  volume={113},
  number={523},
  pages={1094--1111},
  year={2018},
  publisher={Taylor \& Francis}
}

@article{sobol1993sensitivity,
  title={On sensitivity estimation for nonlinear mathematical models},
  author={Sobol', Il'ya Meerovich},
  journal={Matematicheskoe modelirovanie},
  volume={2},
  number={1},
  pages={112--118},
  year={1990},
  publisher={Russian Academy of Sciences, Branch of Mathematical Sciences}
}

@article{caponnetto2007optimal,
  title={Optimal rates for the regularized least-squares algorithm},
  author={Caponnetto, Andrea and De Vito, Ernesto},
  journal={Foundations of Computational mathematics},
  volume={7},
  number={3},
  pages={331--368},
  year={2007},
  publisher={Springer}
}

@inproceedings{jackson2023data,
  title={Data-efficient model learning for control with {J}acobian-regularized dynamic-mode decomposition},
  author={Jackson, Brian Edward and Lee, Jeong Hun and Tracy, Kevin and Manchester, Zachary},
  booktitle={Conference on Robot Learning},
  pages={2273--2283},
  year={2023},
  organization={PMLR}
}

\appendix
\setcounter{section}{0}
\setcounter{equation}{0}
\setcounter{table}{0}
\setcounter{figure}{0}
\setcounter{theorem}{0}
\setcounter{remark}{0}
\renewcommand{\thesection}{S\arabic{section}}
\renewcommand{\thetheorem}{S\arabic{theorem}}
\renewcommand{\theremark}{S\arabic{remark}}
\renewcommand{\theequation}{S\arabic{equation}}
\renewcommand{\thetable}{S\arabic{table}}
\renewcommand{\thefigure}{S\arabic{figure}}
\renewcommand{\theassumption}{S\arabic{assumption}}
\renewcommand{\thedefinition}{S\arabic{definition}}

\newpage

\section*{Supplementary Material}

\noindent This supplementary material collects the proofs and the full experimental protocol for the main text. Sections~\ref{app:sens}--\ref{app:blocks} give the proofs, grouped by result; Sections~\ref{app:synthetic}--\ref{app:extended} give the benchmark definitions, metrics, protocols, and extended results. References of the form ``Proposition~1'' or ``Theorem~3'' point to the main text; objects introduced here carry the prefix~S.

\section{Notation and Standing Assumptions}
\label{app:notation}

We reuse the notation of the main paper. The observation is $y_t\in\R^{n_y}$, the control is $u_t\in\R^{n_u}$, and $y_{\ell,t}$ is the $\ell$-th component; $D$ is the per-variable lifted dimension, $d_z$ the latent dimension, $L$ the window length, and $y^{\text{ctx}}_t\coloneqq y_{t-L+1:t}$. The per-variable lift is $\phi^{\ell}(y_\ell)=\sqrt{2/D}\,[\cos(W_{\ell,k}y_\ell+b_{\ell,k})]_{k=1}^{D}$ with $W_{\ell,k}\sim\mathcal N(0,\sigma^{-2})$ and $b_{\ell,k}\sim\mathcal U(0,2\pi)$ frozen after initialization, and $g^{\ell}(y_\ell)_k\coloneqq-\sqrt{2/D}\,W_{\ell,k}\sin(W_{\ell,k}y_\ell+b_{\ell,k})$ collects the feature slopes. The lag-typed lift $\phi_{\mathrm{lag}}$ stacks one block per variable and lag together with a constant coordinate $\phi^{\varnothing}\equiv1$. The latent recursion is $z_t=E\phi_{\mathrm{lag}}(y^{\text{ctx}}_t)$, $z_{t+1}=\Aof{u_t}z_t$, $\hat y_{t+1}=Cz_{t+1}$, with $\Aof{u}=\Aaut+\sum_i u_i A_i$, and the horizon-$H$ readout is $M_t^{(H)}\coloneqq C\,\Aof{u_{t+H-1}}\cdots\Aof{u_t}\,E$, partitioned into per-variable, per-lag column-blocks $M^{(H)}_{t,j,(\ell,s)}\in\R^{1\times D}$ plus the constant column.

Throughout the statistical analysis, $\rho$ is the joint law of a training pair, $\rho_Y$ its input marginal, and $k_{\mathrm{add}}(y,y')=\sum_{\ell=1}^{n_y}k_\ell(y_\ell,y'_\ell)$ is the additive (first-order functional-ANOVA) Gaussian kernel that the singleton lift approximates, with each $k_\ell(a,b)=\exp(-(a-b)^2/2\sigma^2)$ a one-dimensional Gaussian kernel. For $L>1$ the default lag-typed lift approximates the kernel additive over the $Ln_y$ window coordinates, $k_{\mathrm{lag}}(x,x')=\sum_{\ell=1}^{n_y}\sum_{s=0}^{L-1}k_{\ell,s}(x_{\ell,s},x'_{\ell,s})$, where $x$ is the full context vector; we write $k_{\mathrm{add}}$ for either when the distinction is immaterial. We write $\Sigma$ for the integral operator of $k_{\mathrm{add}}$ on $L^2(\rho_Y)$, $\mathcal H\coloneqq\mathcal H(k_{\mathrm{add}})$ for its RKHS, $\mathcal N(\lambda)\coloneqq\operatorname{Tr}((\Sigma+\lambda I)^{-1}\Sigma)$ for the effective dimension, $\gamma\in[0,1]$ for the capacity exponent with $\mathcal N(\lambda)\le Q^2\lambda^{-\gamma}$, $r$ for the source exponent with $f_{\mathcal H}=\Sigma^r g$, and $\sigma_p^2\coloneqq\E_{\pi_{\mathrm{add}}}\norm{\omega}^2=\sigma^{-2}$ for the spectral second moment of the axis-supported spectral measure $\pi_{\mathrm{add}}=\tfrac1{n_y}\sum_\ell\pi_\ell$. The symbol $\partial_\ell$ denotes the lag-specific derivative $\partial/\partial y_{\ell,t-s}$ at a fixed lag $s$; the coherent steady-state sensitivity is the sum of the $L$ lag terms and inherits every rate up to the constant $L$.

\begin{assumption}[Standing conditions]
\label{ass:standing}
Training pairs are i.i.d.\ draws from $\rho$ (in the protocol, windows sampled from independent trajectories; within-trajectory dependence is handled by blocking at the cost of an effective sample size). Features and targets are uniformly bounded. When channel separation is required we assume the conditional excitation $\mu_u I\preceq\E[q(U)q(U)\T\mid Y]$ with $q(u)=(1,u\T)\T$ and $\mu_u>0$.
\end{assumption}

\begin{definition}[Coherent steady-state perturbation]
\label{def:coherent}
At a constant window $y_t=\cdots=y_{t-L+1}=y^\star$, the steady-state sensitivity of output $j$ to variable $\ell$ is $\frac{\partial}{\partial\epsilon}\hat y_{j,t+H}\bigl(y_{\ell,t-s}=y^\star_\ell+\epsilon,\ s=0,\ldots,L-1\bigr)\big|_{\epsilon=0}$, obtained by perturbing all $L$ lags of variable $\ell$ together.
\end{definition}

\section{Closed-Form Sensitivities: Proof of Proposition~1}
\label{app:sens}

\begin{proposition*}[Closed-form sensitivities; main text Proposition~1]
Fix the trained model. The state, direct-actuator, and mixed sensitivities admit the closed forms
\begin{align}
\Gamma_{t,s}^{(H)}[j,\ell]&=M_{t,j,(\ell,s)}^{(H)}\,g^{\ell}(y_{\ell,t-s}),
\label{eq:sup-gamma}\\
\Lambda_{t,s}^{(H)}[:,i]&=C\,\Aof{u_{t+H-1}}\cdots\Aof{u_{t+s+1}}\,A_i\,z_{t+s},
\label{eq:sup-lambda}\\
\Xi_{i,s}[j,\ell]&=\bigl(C_{j,:}\,A_i\,E_{:,(\ell,s)}\bigr)\,g^{\ell}(y_{\ell,t-s}),
\label{eq:sup-xi-lag}
\end{align}
with $E_{:,(\ell,s)}\in\R^{d_z\times D}$ the column-block of $E$ for variable $\ell$ at lag $s$. At a steady window $y_t=\cdots=y_{t-L+1}=y^\star$, coherent perturbation of all lags of variable $\ell$ sums the per-lag blocks, giving $\Gamma^{(H)}_{t,\mathrm{ss}}[j,\ell]=\bigl(\sum_{s}M^{(H)}_{t,j,(\ell,s)}\bigr)g^\ell(y^\star_\ell)$ and $\Xi_i[j,\ell]=\bigl(C_{j,:}A_i\sum_{s}E_{:,(\ell,s)}\bigr)g^\ell(y^\star_\ell)=\partial\Gamma^{(1)}_t[j,\ell]/\partial u_{i,t}$. The constant coordinate contributes nothing to any $\Gamma$.
\end{proposition*}

\begin{proof}
Composing the encoder, the $H$-fold latent rollout, and the decoder gives, for a fixed control sequence,
\[
\begin{aligned}
    \hat y_{t+H}&=C\,\Aof{u_{t+H-1}}\cdots\Aof{u_t}\,E\,\phi_{\mathrm{lag}}(y^{\text{ctx}}_t)
    \\&=M_t^{(H)}\,\phi_{\mathrm{lag}}(y^{\text{ctx}}_t),
\end{aligned}
\]
which is linear in the lift, and componentwise $\hat y_{j,t+H}=M^{(H)}_{t,j,\varnothing}+\sum_{\ell',s'}M^{(H)}_{t,j,(\ell',s')}\,\phi^{\ell'}(y_{\ell',t-s'})$.

\emph{State sensitivity.} The observation $y_{\ell,t-s}$ enters $\phi_{\mathrm{lag}}$ only through its own block $\phi^{\ell}(y_{\ell,t-s})$, whose $k$-th entry $\sqrt{2/D}\,\cos(W_{\ell,k}y_{\ell,t-s}+b_{\ell,k})$ has derivative $-\sqrt{2/D}\,W_{\ell,k}\sin(W_{\ell,k}y_{\ell,t-s}+b_{\ell,k})=g^\ell(y_{\ell,t-s})_k$. Differentiating the display leaves only the surviving $(\ell,s)$ block, so $\partial\hat y_{j,t+H}/\partial y_{\ell,t-s}=M^{(H)}_{t,j,(\ell,s)}\,g^\ell(y_{\ell,t-s})$, which is~\eqref{eq:sup-gamma}, with no recency weight because each lag owns an independent block. The coherent steady-state perturbation of Definition~\ref{def:coherent} adds $\epsilon$ to every lag of variable $\ell$ at once; by the chain rule, the total derivative sums the per-lag blocks. The constant column of $M_t^{(H)}$ multiplies $\phi^{\varnothing}\equiv1$, whose $y$-derivative is zero, so it drops.

\emph{Direct actuator sensitivity.} Write $z_{t+s}=\Aof{u_{t+s-1}}\cdots\Aof{u_t}\,z_t$. In the rollout $\hat y_{t+H}=C\,\Aof{u_{t+H-1}}\cdots\Aof{u_{t+s}}\cdots\Aof{u_t}\,z_t$ only the factor $\Aof{u_{t+s}}$ depends on $u_{i,t+s}$, and $\partial\Aof{u_{t+s}}/\partial u_{i,t+s}=A_i$ because $\Aof{u}=\Aaut+\sum_i u_i A_i$. Differentiating and collapsing the factors to the right of $A_i$ into $z_{t+s}$ gives~\eqref{eq:sup-lambda}, with the empty product at $s=H-1$ read as the identity.

\emph{Mixed sensitivity.} Take $H=1$, where $M_t^{(1)}=\beta(u_t)=C\Aof{u_t}E$ and $\Gamma^{(1)}_{t,s}[j,\ell]=\bigl(C_{j,:}\Aof{u_t}E_{:,(\ell,s)}\bigr)g^\ell(y_{\ell,t-s})$. Differentiating in $u_{i,t}$ and using $\partial\Aof{u_t}/\partial u_{i,t}=A_i$ gives $\partial\Gamma^{(1)}_{t,s}[j,\ell]/\partial u_{i,t}=\bigl(C_{j,:}A_i E_{:,(\ell,s)}\bigr)g^\ell(y_{\ell,t-s})$, which is~\eqref{eq:sup-xi-lag}; aggregating over the window at a steady point sums the lag blocks.
\end{proof}

\begin{remark}[Gauge invariance]
\label{rem:gauge}
For any invertible $T\in\R^{d_z\times d_z}$ the reparameterization $(E,A_i,C)\mapsto(TE,\,TA_iT^{-1},\,CT^{-1})$ leaves $\Aof{u}\mapsto T\Aof{u}T^{-1}$ and hence $\beta(u)=C\Aof{u}E\mapsto (CT^{-1})(T\Aof{u}T^{-1})(TE)=\beta(u)$. In $M_t^{(H)}=C\bigl[\prod_{s}\Aof{u_{t+s}}\bigr]E$ the interior factors $T^{-1}T$ telescope, so $M_t^{(H)}$ is unchanged; $z_{t+s}\mapsto Tz_{t+s}$ while the prefactor in~\eqref{eq:sup-lambda} acquires a trailing $T^{-1}$ that cancels it, so $\Lambda$ is unchanged; and $\Xi$ is a $u$-derivative of the invariant $\Gamma^{(1)}$. Since $g^\ell$ is a function of the fixed lift only, all three sensitivities depend on identifiable input--output products, not on the latent coordinates.
\end{remark}

\subsection{Mixed Sensitivity at Every Horizon}
\label{app:xi-horizon}

At horizon $H$, the actuator $u_i$ can act at any step $t+m$, $m\in\{0,\dots,H-1\}$, of the rollout, so the mixed sensitivity carries an actuation-time index $m$ absent at $H=1$. Fix a control sequence and a steady window $y^\star$, write $v_\ell\coloneqq\sum_{s=0}^{L-1}E_{:,(\ell,s)}\,g^\ell(y^\star_\ell)\in\R^{d_z}$ for the state-slope-contracted encoder block, and read empty operator products as the identity.

\begin{proposition}[Mixed sensitivity at horizon $H$]
\label{prop:xi-horizon}
For every output $j$, variable $\ell$, actuator $i$, horizon $H$, and offset $m\in\{0,\dots,H-1\}$,
\[
\begin{aligned}
    \Xi^{(H)}_{i,m}[j,\ell]
&=\frac{\partial\,\Gamma^{(H)}_t[j,\ell]}{\partial u_{i,t+m}}
= \\
&C_{j,:}\Bigl(\prod_{p=H-1}^{m+1}\Aof{u_{t+p}}\Bigr)A_i\Bigl(\prod_{p=m-1}^{0}\Aof{u_{t+p}}\Bigr)v_\ell,
\end{aligned}
\]
the products ordered left to right in decreasing $p$. If the control is held constant across the horizon, the total mixed sensitivity is $\sum_{m=0}^{H-1}\Xi^{(H)}_{i,m}[j,\ell]$. At $H=1$ this reduces to $\Xi_i[j,\ell]=C_{j,:}A_i v_\ell$ of Proposition~1.
\end{proposition}
\begin{proof}
The readout is $\hat y_{j,t+H}=M^{(H)}_{t,j,\varnothing}+\sum_{\ell',s'}M^{(H)}_{t,j,(\ell',s')}\phi^{\ell'}(y_{\ell',t-s'})$ with $M^{(H)}_{t,j,(\ell,s)}=C_{j,:}\prod_{p=H-1}^{0}\Aof{u_{t+p}}\,E_{:,(\ell,s)}$, so $\Gamma^{(H)}_{t,s}[j,\ell]=M^{(H)}_{t,j,(\ell,s)}g^\ell(y_{\ell,t-s})$; summing the $L$ lags at the steady window replaces $E_{:,(\ell,s)}g^\ell$ by $v_\ell$. Since $g^\ell$ is independent of $u$, differentiating $\Gamma^{(H)}_t[j,\ell]$ in $u_{i,t+m}$ acts only on $M^{(H)}$; in $\prod_p\Aof{u_{t+p}}$ only the factor $\Aof{u_{t+m}}$ depends on $u_{i,t+m}$, and $\partial\Aof{u_{t+m}}/\partial u_{i,t+m}=A_i$ because $\Aof{u}=\Aaut+\sum_i u_iA_i$. Replacing that factor by $A_i$ and contracting with $v_\ell$ gives the claim; at $H=1$, both products are empty.
\end{proof}

The readout needs no new machinery. Write $S_m\coloneqq C\,\Aof{u_{t+H-1}}\cdots\Aof{u_{t+m+1}}\in\R^{n_y\times d_z}$ for the suffix products, which are the operators $\Phi$ already cached for $\Lambda$ in Algorithm~\ref{alg:sens}, and $R_m\coloneqq\bigl(\prod_{p=m-1}^{0}\Aof{u_{t+p}}\bigr)V\in\R^{d_z\times n_y}$ with $V=[v_1,\dots,v_{n_y}]$ for the prefix products, formed in one forward pass at $O(Hn_yd_z^{2})$; then $\Xi^{(H)}_{i,m}=S_mA_iR_m$, assembled by Algorithm~\ref{alg:xi-horizon}. Materializing every slice costs $O(Hn_un_yd_z^{2})$ for the $Hn_u$ products $A_iR_m$ and a further $O(Hn_un_y^{2}d_z)$ for the contractions $S_m(A_iR_m)$, that is,
\[
O\bigl(Hn_un_yd_z(d_z+n_y)\bigr)
\]
in total, which reduces to the added cost $O(Hn_un_yd_z^{2})$ quoted in the main text whenever $n_y=O(d_z)$, as holds in every benchmark of Table~\ref{tab:bench_configs}. In the opposite regime $n_y\gg d_z$, the contraction term dominates, and the factored representation $(S_m,A_iR_m)$ is retained instead, any individual slice being multiplied out on demand at $O(n_y^{2}d_z)$. Independent of the arithmetic cost, writing all slices explicitly requires $\Theta(Hn_un_y^{2})$ storage, which is the binding constraint at large $n_y$ and the reason the factored form is the default. Gauge invariance is inherited from Remark~\ref{rem:gauge}, since $\Xi^{(H)}_{i,m}$ is a $u$-derivative of the invariant $\Gamma^{(H)}$.

\subsection{Closed-Form Readout Algorithm}
Algorithm~\ref{alg:sens} collects the three readouts into a single backward sweep over the horizon, reusing one suffix product of the operators for both $\Lambda$ and the horizon readout $M^{(H)}$. One sweep costs $O\bigl(H(n_u{+}n_y)d_z^{2}+n_un_yd_z(d_z{+}n_y)+Ln_yd_zD\bigr)$; computing $\Gamma^{(H)}[:,\ell]$ as $\Phi\sum_{s}E_{:,(\ell,s)}g^{\ell}$ avoids forming $M^{(H)}$ explicitly. Its mixed output is the one-step family $\{\Xi_i\}_{i=1}^{n_u}$ of Eq.~\eqref{eq:sup-xi-lag}, that is, the case $m=0$, $H=1$; the horizon-indexed family $\{\Xi^{(H)}_{i,m}\}$ of Proposition~\ref{prop:xi-horizon} is produced by Algorithm~\ref{alg:xi-horizon}, at the cost accounted in Section~\ref{app:xi-horizon}.

\begin{algorithm}[t]
\caption{Closed-form sensitivity readout $(\Gamma,\Lambda,\Xi)$ at a steady window}
\label{alg:sens}
\begin{algorithmic}[1]
\REQUIRE trained $E,\{A_i\}_{i=0}^{n_u},C$; frozen RFF parameters $\{W_\ell,b_\ell\}$; steady window $y^\star$; controls $u_t,\dots,u_{t+H-1}$; horizon $H$
\ENSURE state sensitivity $\Gamma^{(H)}\!\in\!\R^{n_y\times n_y}$; actuator sensitivities $\{\Lambda^{(H)}_s\!\in\!\R^{n_y\times n_u}\}_{s=0}^{H-1}$; mixed sensitivities $\{\Xi_i\!\in\!\R^{n_y\times n_y}\}_{i=1}^{n_u}$
\STATE define $A(\cdot)\colon u\mapsto A_0+\sum_{i}u_i A_i$ \COMMENT{operator as a function of $u$; realize $A(u_{t+s})$ per step}
\FORALL{variables $\ell$}
  \STATE $g^{\ell}_{k}\gets -\sqrt{2/D}\,W_{\ell,k}\sin(W_{\ell,k}y^\star_\ell+b_{\ell,k})$ \COMMENT{feature slopes; no backprop}
\ENDFOR
\STATE $z_t\gets E\,\phi_{\mathrm{lag}}(y^\star)$
\FOR{$s=0$ \textbf{to} $H-1$}
  \STATE $z_{t+s+1}\gets A(u_{t+s})\,z_{t+s}$ \COMMENT{latent rollout}
\ENDFOR
\STATE $\Phi\gets C$ \COMMENT{suffix operator $C\,A(u_{t+H-1})\cdots A(u_{t+s+1})$}
\FOR{$s=H-1$ \textbf{down to} $0$}
  \FOR{$i=1$ \textbf{to} $n_u$}
    \STATE $\Lambda^{(H)}_{s}[:,i]\gets \Phi\,A_i\,z_{t+s}$ \COMMENT{Eq.~\eqref{eq:sup-lambda}}
  \ENDFOR
  \STATE $\Phi\gets \Phi\,A(u_{t+s})$
\ENDFOR
\FORALL{variables $\ell$}
  \STATE $v_\ell\gets \sum_{s=0}^{L-1} E_{:,(\ell,s)}\,g^{\ell}$ \COMMENT{$v_\ell\in\R^{d_z}$}
  \STATE $\Gamma^{(H)}[:,\ell]\gets \Phi\,v_\ell$ \COMMENT{Eq.~\eqref{eq:sup-gamma}}
  \FOR{$i=1$ \textbf{to} $n_u$}
    \STATE $\Xi_i[:,\ell]\gets C\,A_i\,v_\ell$ \COMMENT{Eq.~\eqref{eq:sup-xi-lag}}
  \ENDFOR
\ENDFOR
\RETURN $\Gamma^{(H)},\ \{\Lambda^{(H)}_s\},\ \{\Xi_i\}$
\end{algorithmic}
\end{algorithm}

\begin{algorithm}[t]
\caption{Horizon-indexed mixed sensitivities $\{\Xi^{(H)}_{i,m}\}$}
\label{alg:xi-horizon}
\begin{algorithmic}[1]
\REQUIRE $V=[v_1,\dots,v_{n_y}]\in\R^{d_z\times n_y}$ from Algorithm~\ref{alg:sens}; operators $\Aof{u_t},\dots,\Aof{u_{t+H-1}}$; control generators $\{A_i\}_{i=1}^{n_u}$; decoder $C$
\ENSURE $\{\Xi^{(H)}_{i,m}\in\R^{n_y\times n_y}\}$ for $i\le n_u$, $0\le m\le H-1$
\STATE $R_0\gets V$ \COMMENT{prefix products, one forward pass}
\FOR{$m=0$ \textbf{to} $H-2$}
  \STATE $R_{m+1}\gets \Aof{u_{t+m}}\,R_m$
\ENDFOR
\STATE $\Phi\gets C$ \COMMENT{suffix products, one backward pass}
\FOR{$m=H-1$ \textbf{down to} $0$}
  \STATE $S_m\gets\Phi$
  \STATE $\Phi\gets\Phi\,\Aof{u_{t+m}}$
\ENDFOR
\FOR{$m=0$ \textbf{to} $H-1$}
  \FOR{$i=1$ \textbf{to} $n_u$}
    \STATE $T_{i,m}\gets A_i\,R_m$ \COMMENT{$O(n_yd_z^{2})$; the factored form stops here}
    \STATE $\Xi^{(H)}_{i,m}\gets S_m\,T_{i,m}$ \COMMENT{$O(n_y^{2}d_z)$; only for requested slices}
  \ENDFOR
\ENDFOR
\RETURN $\{\Xi^{(H)}_{i,m}\}$, factored as $(S_m,T_{i,m})$ or materialized
\end{algorithmic}
\end{algorithm}

\section{Finite-Data Prediction Bounds}
\label{app:pred}

\subsection{Additive Kernel and Effective Dimension}

Writing $\Sigma=\sum_\ell\Sigma_\ell$ with each $\Sigma_\ell\succeq0$ the integral operator of $k_\ell$, the effective dimension is subadditive,
\begin{equation}
\mathcal N(\lambda)=\operatorname{Tr}\!\bigl((\Sigma+\lambda I)^{-1}\Sigma\bigr)\le\sum_{\ell}\mathcal N_\ell(\lambda)\le n_y\max_\ell\mathcal N_\ell(\lambda),
\label{eq:effdim}
\end{equation}
because the map $t\mapsto t/(t+\lambda)$ is concave and the trace inequality of Rotfel'd type applies to a sum of positive operators, with no product-measure assumption on $\rho_Y$. Consequently, the capacity exponent $\gamma$ and the spectral moment $\sigma_p^2=\sigma^{-2}$ are the one-dimensional per-coordinate quantities, and the state dimension $n_y$ (or the window size $Ln_y$ for the lag-typed lift) enters every bound only as a multiplicative constant, never in a rate exponent. This is the mechanism by which the additive model avoids the curse of dimensionality \citep{stone1985additive,raskutti2012minimax}: the RKHS of $k_{\mathrm{add}}$ is the Hilbert sum of the per-coordinate spaces \citep{durrande2013anova}, so capacity is measured per coordinate. The sum is direct as a space of functions, since a function belonging to two per-coordinate spaces is constant, and the one-dimensional Gaussian RKHS contains no nonzero constant. Identifying the individual components in $L^2(\rho_Y)$, which is what the deletion scores of Section~\ref{app:deletion} require, is a separate matter and holds under the compatibility condition of Assumption~\ref{ass:deletion-compat}(a); inequality~\eqref{eq:effdim} itself requires neither, only positivity of the summands.

\begin{lemma}[Stratified block features preserve concentration]
\label{lem:strat}
Let $\{\psi_{\omega_{\ell,k}}\}_{\ell\le n_y,\,k\le D}$ be drawn independently with $\omega_{\ell,k}\sim\pi_\ell$, exactly $D$ per axis, where $\psi_\omega(y_\ell)=\sqrt2\cos(\omega y_\ell+b)$ acts on the single coordinate $y_\ell$ with $b\sim\mathcal U(0,2\pi)$. 
Let
\[
\widetilde k_D(y,y')\coloneqq\sum_{\ell=1}^{n_y}\frac1D\sum_{k=1}^{D}\psi_{\omega_{\ell,k}}(y_\ell)\,\psi_{\omega_{\ell,k}}(y'_\ell)
\]
be the empirical kernel that the concatenated block lift realizes, so that $\widetilde k_D(y,y')=\inner{\phi_{\mathrm{lag}}(y)}{\phi_{\mathrm{lag}}(y')}$ once the constant coordinate is removed. Then (i) $\E[\widetilde k_D(y,y')]=\sum_{\ell=1}^{n_y}k_\ell(y_\ell,y'_\ell)=k_{\mathrm{add}}(y,y')$ for every $y,y'$, so the lift is unbiased for the \emph{sum} kernel and the induced integral operator on $L^2(\rho_Y)$ has expectation exactly $\Sigma$, with no mixture factor $1/n_y$ and hence no rescaling of the effective regularization; (ii) every operator-concentration step of the random-feature ridge analysis remains valid; and (iii) for $L>1$, where the same feature draw is reused at every lag, unbiasedness persists exactly for $k_{\mathrm{lag}}$, while the concentration step holds in a grouped form, the $L$ lag coordinates of one draw being treated as a single bounded summand, at the cost of a factor $L$ in the per-block feature budget and in the constants.
\end{lemma}
\begin{proof}
(i) Fix $\ell$ and $k$ and average over the phase first: $2\cos(\omega a+b)\cos(\omega a'+b)=\cos(\omega(a-a'))+\cos(\omega(a+a')+2b)$, and the second term has zero mean under $b\sim\mathcal U(0,2\pi)$, so $\E_b[\psi_\omega(a)\psi_\omega(a')]=\cos(\omega(a-a'))$. Bochner's theorem for the one-dimensional Gaussian kernel with $\omega\sim\pi_\ell=\mathcal N(0,\sigma^{-2})$ then gives $\E_\omega[\cos(\omega(a-a'))]=\exp(-(a-a')^2/2\sigma^2)=k_\ell(a,a')$. Each inner average over $k$ is therefore unbiased for $k_\ell$, and the outer sum over the $n_y$ blocks is a sum, not an average, so it is unbiased for $k_{\mathrm{add}}=\sum_\ell k_\ell$ exactly. This is the normalization that the implemented concatenated lift uses; the uniformly normalized mixture kernel $\tfrac1{n_y}\sum_\ell k_\ell$ would correspond to a global prefactor $1/(n_yD)$ that the lift does not apply. (ii) The operator-Bernstein bound for the feature covariance and the vector-Bernstein bound for the empirical embedding require independent, uniformly bounded summands with the correct total mean, not identical distribution. Written in the sum normalization the summands are $\tfrac1D\psi_{\omega_{\ell,k}}\otimes\psi_{\omega_{\ell,k}}$, independent across the $n_yD$ pairs $(\ell,k)$ and bounded by $2/D$ in operator norm, with total expectation of norm at most $\sup_yk_{\mathrm{add}}(y,y)=n_y$; both bounds apply verbatim with these constants. Stratified sampling of exactly $D$ frequencies per axis removes the between-axis component of the variance, so it only reduces the variance proxy relative to i.i.d.\ multinomial sampling from $\pi_{\mathrm{add}}=\tfrac1{n_y}\sum_\ell\pi_\ell$; since all $\pi_\ell$ coincide here, the spectral moment $\sigma_p^2=\sigma^{-2}$ is the same under either convention.

(iii) For $L>1$ the implemented lag-typed lift evaluates the same draw $(\omega_{\ell,k},b_{\ell,k})$ at every lag, so the realized empirical kernel is
\[
\widetilde k_{D,\mathrm{lag}}(x,x')=\sum_{\ell=1}^{n_y}\frac1D\sum_{k=1}^{D}\sum_{s=0}^{L-1}\psi_{\omega_{\ell,k}}(x_{\ell,s})\,\psi_{\omega_{\ell,k}}(x'_{\ell,s}),
\]
and the $L$ lag terms sharing an index $(\ell,k)$ are not independent. Unbiasedness is unaffected, since expectation is linear and the phase-averaging step of (i) applies to each lag separately, giving $\E[\widetilde k_{D,\mathrm{lag}}(x,x')]=\sum_{\ell}\sum_{s}k_{\ell,s}(x_{\ell,s},x'_{\ell,s})=k_{\mathrm{lag}}(x,x')$. Concentration requires more care, because one draw generates a group of $L$ correlated lag features, so the scalar i.i.d.\ random-feature theorem does not apply term by term. We apply the same argument in a grouped form. Write $\psi^{(s)}_{\omega}(x)\coloneqq\psi_{\omega}(x_{\ell,s})$ for the feature evaluated on the lag-$s$ coordinate of variable $\ell$, viewed as a function of the full context, index the independent summands by the $n_yD$ pairs $(\ell,k)$, and set
\[
T_{\ell,k}\coloneqq\frac1D\sum_{s=0}^{L-1}(\Sigma+\lambda I)^{-1/2}\bigl(\psi^{(s)}_{\omega_{\ell,k}}\otimes\psi^{(s)}_{\omega_{\ell,k}}\bigr)(\Sigma+\lambda I)^{-1/2}.
\]
The event the random-feature ridge analysis needs is the regularized covariance event
\[
\Bigl\lVert\sum_{\ell,k}T_{\ell,k}-(\Sigma+\lambda I)^{-1}\Sigma\Bigr\rVert\le\tfrac12,
\]
not an unregularized operator-norm statement. Each $T_{\ell,k}$ is positive semidefinite, and since $|\psi_\omega|\le\sqrt2$ pointwise,
\[
\norm{T_{\ell,k}}\le\frac1D\sum_{s=0}^{L-1}\bigl\lVert(\Sigma+\lambda I)^{-1/2}\psi^{(s)}_{\omega_{\ell,k}}\bigr\rVert_{L^2}^{2}\le\frac{2L}{D\lambda},
\]
a factor $L$ above the $2/(D\lambda)$ of the singleton case, while the total mean $(\Sigma+\lambda I)^{-1}\Sigma$ has norm at most one. Matrix Bernstein applied to these $n_yD$ independent bounded groups gives the event at the stated probability once the per-block feature budget of Proposition~\ref{prop:pred} is inflated by the factor $L$, and the same grouping applies to the vector-Bernstein step for the empirical embedding. For fixed $L$, this changes constants and the feature budget only, so every rate exponent is unchanged, consistent with reading the effective-dimension decomposition~\eqref{eq:effdim} over the $Ln_y$ window coordinates. We therefore use the random-feature theorem through this grouped extension rather than by literal application of its scalar i.i.d.\ form.
\end{proof}

\subsection{Single-Step Prediction}

\begin{proposition}[Single-step prediction; adapted from \citealp{rudi2017generalization}]
\label{prop:pred}
Under Assumption~\ref{ass:standing}, with $\mathcal N(\lambda)\le Q^2\lambda^{-\gamma}$ for $\gamma\in[0,1]$ and $f_{\mathcal H}=\Sigma^r g$ for $r\in[\tfrac12,1]$, let $\mathcal R(f)=\int(f(y)-y^{+})^2\,d\rho$ with $y^{+}$ the one-step target, and let $f_{\mathcal H}\in\arg\min_{f\in\mathcal H}\mathcal R(f)$. With $\lambda_n=n^{-1/(2r+\gamma)}$ and a per-block feature budget $D_n\gtrsim n^{(1+\gamma(2r-1))/(2r+\gamma)}\log\tfrac n\delta$, the random-feature ridge estimator $\widehat f$ satisfies, with probability at least $1-\delta$,
\[
\mathcal R(\widehat f)-\mathcal R(f_{\mathcal H})\le c_1\log^2\!\tfrac{18}{\delta}\;n^{-\frac{2r}{2r+\gamma}}.
\]
The vector-valued state is handled per output coordinate, inflating the logarithmic factor by $\log n_y$.
\end{proposition}
\begin{proof}
By Lemma~\ref{lem:strat} the stratified block features have mean $\Sigma$ and satisfy the concentration inequalities used by \citet{rudi2017generalization}. Applying their Theorem~2, the uniform-sampling result, equivalently their Theorem~3 with compatibility exponent set to one, together with $\Sigma=\sum_\ell\Sigma_\ell$, the stated capacity and source conditions, the effective-dimension decomposition~\eqref{eq:effdim}, and a union bound over the $n_y$ output coordinates, gives the claim; the stated per-block budget $D_n$ is their uniform-sampling feature count, which reduces to the $\sqrt n\log n$ of their Theorem~1 at $r=\tfrac12$, $\gamma=1$.
\end{proof}

\begin{remark}[Misspecification and the source condition]
\label{rem:misspec}
When the regression function $m$ contains cross-variable interactions the total risk splits as $\mathcal R(\widehat f)-\mathcal R(m)=[\mathcal R(\widehat f)-\mathcal R(f_{\mathcal H})]+\mathcal A(\mathcal G)$, where the approximation gap $\mathcal A(\mathcal G)\ge0$ is a property of the block collection, decreases monotonically as $\mathcal G$ is enlarged (Section~\ref{app:blocks}). The source condition asks every component of $f_{\mathcal H}$ to be smooth relative to its one-dimensional Gaussian kernel; at the endpoint $r=\tfrac12$, $\gamma=1$, no assumption beyond $f_{\mathcal H}\in\mathcal H$ is imposed, and the statement reduces to the worst-case rate.
\end{remark}

\subsection{Multi-Step Prediction: The Companion Envelope}

\begin{proposition}[Conditional propagation of aligned latent-operator error]\label{prop:multistep}
Fix a common latent coordinate system in which the learned and reference operators are aligned. Write $\widehat A_h\coloneqq\widehat A(u_{t+h})$ and $A_h\coloneqq\Aof{u_{t+h}}$, let the reference latent trajectory be the encoded one, $z_h\coloneqq z^{\mathrm{enc}}_{t+h}=E\phi_{\mathrm{lag}}(y^{\mathrm{ctx}}_{t+h})$, let $\widehat z_{h+1}=\widehat A_h\widehat z_h$ be the learned rollout, and define the closure residual $r_h\coloneqq z_{h+1}-A_hz_h$. Suppose that along the realized controls, for $h=0,\dots,H-1$,
\[
\norm{\widehat A_h}\le\rho,\qquad\norm{A_h}\le\rho,\qquad\norm{\widehat A_h-A_h}\le\varepsilon_{\mathrm{op}},
\]
\[
\norm{z_h}\le B_z,\qquad\norm{r_h}\le\varepsilon_{\mathrm{proj}},\qquad\norm{\widehat z_0-z_0}\le\varepsilon_{\mathrm{init}},
\]
and set $S_H(\rho)\coloneqq\sum_{q=0}^{H-1}\rho^{q}$, equal to $(1-\rho^{H})/(1-\rho)$ for $\rho\neq1$ and to $H$ at $\rho=1$. If both systems decode with the same $C$ and the reference decodes exactly, $y_{t+H}=Cz_H$, then
\[
\norm{\widehat y_{t+H}-y_{t+H}}\le\norm C\Bigl[\rho^{H}\varepsilon_{\mathrm{init}}+S_H(\rho)\bigl(B_z\varepsilon_{\mathrm{op}}+\varepsilon_{\mathrm{proj}}\bigr)\Bigr].
\]
When $\varepsilon_{\mathrm{init}}=\varepsilon_{\mathrm{proj}}=0$, telescoping the operator product gives the sharper form
\[
\norm{\widehat y_{t+H}-y_{t+H}}\le\norm C\,H\rho^{H-1}B_z\,\varepsilon_{\mathrm{op}}.
\]
The two prefactors are the $H_\rho$ of the main text, $H_\rho=H\rho^{H-1}$ in the telescoped form and $H_\rho=S_H(\rho)$ in the injected-residual form, and they agree at $\rho=1$. Here $\varepsilon_{\mathrm{proj}}=\sup_t\lVert\Aof{u_t}z^{\mathrm{enc}}_t-z^{\mathrm{enc}}_{t+1}\rVert$ is the latent-closure floor, a property of the fixed population dictionary that does not shrink with $n$ (for the trained model, it can improve as the learned dictionary does). If the reference decodes only up to $\varepsilon_{\mathrm{dec}}\coloneqq\sup_t\lVert Cz^{\mathrm{enc}}_t-y_t\rVert$, that term is added to the right-hand side of both displays.
\end{proposition}
\begin{proof}
Let $e_h\coloneqq\widehat z_h-z_h$. Substituting the two recursions,
\[
e_{h+1}=\widehat A_h\widehat z_h-A_hz_h-r_h=\widehat A_he_h+(\widehat A_h-A_h)z_h-r_h,
\]
so $\norm{e_{h+1}}\le\rho\norm{e_h}+B_z\varepsilon_{\mathrm{op}}+\varepsilon_{\mathrm{proj}}$. Unrolling from $\norm{e_0}\le\varepsilon_{\mathrm{init}}$,
\[
\norm{e_H}\le\rho^{H}\varepsilon_{\mathrm{init}}+\Bigl(\sum_{q=0}^{H-1}\rho^{q}\Bigr)\bigl(B_z\varepsilon_{\mathrm{op}}+\varepsilon_{\mathrm{proj}}\bigr),
\]
and multiplying by $\norm C$ gives the first display. The norm of the latent state enters through $B_z$ because the operator error acts on a state, not on a unit vector. For the second display, set $\varepsilon_{\mathrm{init}}=\varepsilon_{\mathrm{proj}}=0$, so $e_H=(\widehat P_H-P_H)z_0$ with $\widehat P_H=\widehat A_{H-1}\cdots\widehat A_0$ and $P_H=A_{H-1}\cdots A_0$. The telescoping identity
\[
\widehat P_H-P_H=\sum_{h=0}^{H-1}\widehat A_{H-1}\cdots\widehat A_{h+1}\,(\widehat A_h-A_h)\,A_{h-1}\cdots A_0
\]
has $H$ terms, each of norm at most $\rho^{H-1}\varepsilon_{\mathrm{op}}$, so $\norm{\widehat P_H-P_H}\le H\rho^{H-1}\varepsilon_{\mathrm{op}}$ and $\norm{e_H}\le H\rho^{H-1}B_z\varepsilon_{\mathrm{op}}$.
\end{proof}

The hypothesis $\varepsilon_{\mathrm{op}}\le\varepsilon$ is a statement about the aligned latent operator, not about the input--output map. Because the latent coordinates are identified only up to an invertible gauge (Remark~\ref{rem:gauge}), and because Theorem~3 controls the regression map rather than $A(u)$, the bound above is deterministic and conditional. Transferring an output-level rate to $\varepsilon_{\mathrm{op}}$ requires, first, that the decoder not annihilate the operator error, and second, the design and norm-upgrade conditions below.

\begin{assumption}[Restricted latent observability]
\label{ass:observability}
Let $\mathcal Z$ be the reachable latent set and $\mathcal U$ the control box, and let
\[
\mathcal V_{\mathrm{err}}\coloneqq\operatorname{span}\bigl\{\bigl(\widehat A(u)-\Aof u\bigr)z:\ u\in\mathcal U,\ z\in\mathcal Z\bigr\}
\]
be the error subspace. There exists $c_C>0$ with $\norm{Cv}\ge c_C\norm v$ for every $v\in\mathcal V_{\mathrm{err}}$. Together with the nondegeneracy condition $\mu_zI\preceq\E[z_tz_t\T]$, this makes the decoded error a faithful proxy for the latent-operator error on every reachable error direction. Without the restriction, an operator error lying in the nullspace of $C$ is invisible after decoding, which is possible whenever $d_z>n_y$.
\end{assumption}

The next assumption states the remaining sufficient conditions under which the single-step statistical rate transfers to $\varepsilon_{\mathrm{op}}$.

\begin{assumption}[Transfer of the single-step rate to $\varepsilon_{\mathrm{op}}$]
\label{ass:transfer}
There is a latent gauge in which (T1) Assumption~\ref{ass:observability} holds and the encoder--decoder pair is bi-Lipschitz on the reachable set, i.e.\ there exist $0<c_-\le c_+$ with $c_-\norm{\Delta y}\le\norm{E\Delta\phi}\le c_+\norm{\Delta y}$ for perturbations along the reachable set, so latent-operator error and input--output regression error are comparable up to $c_\pm$, and moreover the reachable latent second moment is nondegenerate, $\mu_z I\preceq\E_\rho[z_t z_t\T]$ with $\mu_z>0$, so that an $L^2(\rho)$ output error controls the latent operator in every direction rather than only on average; and (T2) one of: (a) a uniform control transfer, under which the $L^2(\rho)$ single-step excess risk upgrades to a sup-norm bound on the reachable set at the same rate up to constants (this requires the estimator to be equi-Lipschitz on the reachable set or to lie in a fixed RKHS or Sobolev ball, since boundedness and a density bounded below alone do not upgrade an $L^2$ bound to sup norm); (b) a bounded density ratio between the training input law and the rolled-out state law at each step; or (c) a Lipschitz-in-state one-step map together with the design condition that the reachable set is covered by training windows.
\end{assumption}

The three alternatives in (T2) are not interchangeable. Conditions (T2a) and (T2c), together with quantitative coverage of the reachable set by training windows, deliver the uniform bound on $\varepsilon_{\mathrm{op}}$ that the deterministic envelope of Proposition~\ref{prop:multistep} requires. Condition (T2b) transports an $L^2(\rho)$ error under the training law to an $L^2$ error under the rollout law at each step, so on its own it yields an averaged analogue of Proposition~\ref{prop:multistep}, in which $\varepsilon_{\mathrm{op}}$ is replaced by a step-wise $L^2$ operator-error term and the conclusion holds in mean square rather than pointwise.

\begin{remark}[Consequence]
\label{rem:transfer}
Under Assumption~\ref{ass:transfer} with (T2a) or (T2c), the single-step excess risk $\mathcal R(\widehat f)-\mathcal R(f_{\mathcal H})=O(n^{-2r/(2r+\gamma)})$ of Proposition~\ref{prop:pred} transfers to a uniform aligned latent-operator error $\varepsilon_{\mathrm{op}}=O(n^{-r/(2r+\gamma)})$, the square root of the excess-risk rate, which is the value used in the multi-step statement; under (T2b) the same rate is obtained for the $L^2$ analogue only. For a fixed dictionary, the floor $\varepsilon_{\mathrm{proj}}$ is data-independent, so a multi-step error that fails to shrink with $n$ is consistent with a fixed-dictionary latent-closure floor rather than insufficient data.
\end{remark}

\begin{remark}[When the transfer fails]
Assumption~\ref{ass:transfer} is not automatic. When $d_z>n_y$, the decoder $C$ has a nontrivial nullspace, so a latent-operator error can be invisible after decoding, and an $L^2(\rho)$ output bound need not upgrade to a sup-norm operator bound; (T1)--(T2) are exactly the observability and design conditions that rule this out. We state them as hypotheses and do not verify them empirically, so the multi-step statistical transfer should be read as conditional.
\end{remark}

\section{Population Target under Dependence}
\label{app:leakage}

\subsection{The Leakage Identity}

Write $\E[m_j(Y)\mid Y_\ell=v]=\int m_j(v,y_{-\ell})\,p(y_{-\ell}\mid v)\,dy_{-\ell}$. Assume that, for $v$ in a neighbourhood $N$ of the evaluation point, the conditional laws of $Y_{-\ell}$ given $Y_\ell=v$ are dominated by a common $\sigma$-finite measure, their support does not vary with $v$ on $N$, and the densities $p(y_{-\ell}\mid v)$ are differentiable in $v$ with
\[
\begin{aligned}
    &\sup_{v\in N}\bigl|\partial_vp(y_{-\ell}\mid v)\bigr|\le G(y_{-\ell}), \\
    &\int G(y_{-\ell})\Bigl(1+\sup_{v\in N}\bigl|m_j(v,y_{-\ell})\bigr|\Bigr)dy_{-\ell}<\infty .
\end{aligned}
\]
The integrand to be differentiated is the product $m_j(v,y_{-\ell})\,p(y_{-\ell}\mid v)$, so the display above, which controls only the factor $m_j\,\partial_vp$, does not by itself license the interchange. We assume in addition that $m_j$ is differentiable in $v$ on $N$ and that the other factor is dominated,
\[
\begin{aligned}
    &\sup_{v\in N}\bigl|\partial_\ell m_j(v,y_{-\ell})\bigr|\,p(y_{-\ell}\mid v)\le H(y_{-\ell}), \\
    &\int H(y_{-\ell})\,dy_{-\ell}<\infty .
\end{aligned}
\]
The two envelopes together dominate $\sup_{v\in N}\bigl|\partial_v[m_jp]\bigr|$ by the integrable function $G\bigl(1+\sup_{v\in N}|m_j|\bigr)+H$, and each of the two resulting integrals is separately finite. The $v$-independent support removes a moving-boundary term, and the envelopes license dominated convergence. Under these conditions, differentiation passes under the integral,
\[
\begin{aligned}
\frac{d}{dv}\E[m_j\mid v]
&=\int\partial_\ell m_j\,p\,dy_{-\ell}+\int m_j\,p\,\partial_v\log p\,dy_{-\ell}\\
&=\E[\partial_\ell m_j\mid v]+\E[m_j\,\partial_v\log p\mid v],
\end{aligned}
\]
and since $\E[\partial_v\log p\mid v]=\partial_v\!\int p\,dy_{-\ell}=0$, the second term equals the conditional covariance $\Cov(m_j(Y),\partial_v\log p(Y_{-\ell}\mid Y_\ell{=}v)\mid Y_\ell{=}v)$, which is the leakage identity Eq.~(9) of the main paper. Under independent coordinates, the covariance vanishes, and the population sensitivity is the classical average-derivative quantity \citep{hardle1989investigating}.

\noindent A worked instance of the leakage identity, in which the term is
evaluated in closed form for the correlated pair of Benchmark~4, is given in
Section~\ref{app:bench4-stein}, after the generator that fixes its constants.

\subsection{The Joint Additive (Backfitting) Target}

The joint additive projection is a different object from the marginal one. Its components solve the backfitting equations, and differentiating $f^\star_\ell(v)=\E[m_j(Y)-\mu-\sum_{k\ne\ell}f^\star_k(Y_k)\mid Y_\ell{=}v]$ under the same envelope condition gives
\[
\begin{aligned}
&\frac{d}{dv}f^\star_\ell(v)=\E[\partial_\ell m_j(Y)\mid Y_\ell{=}v]\\
&\quad+\Cov\!\Bigl(m_j(Y)-\mu-\textstyle\sum_{k\ne\ell}f^\star_k(Y_k),\\
&\qquad\qquad\partial_v\log p(Y_{-\ell}\mid Y_\ell{=}v)\,\big|\,Y_\ell{=}v\Bigr),
\end{aligned}
\]
so the leakage of the joint target is driven by the backfitting residual, not by $m_j$ alone. The two identities distinguish the marginal conditional-mean slope from the derivative of the joint additive projection; we do not claim an ordering or a bracketing relation between them.

\subsection{Block Leakage and Promotion}

\begin{proposition}[Block leakage identity]
\label{prop:block-leakage}
Let $A\subseteq\{1,\dots,n_y\}$ and $\ell\in A$. Suppose the conditional laws of $Y_{A^c}$ given $Y_A=y_A$ share a common dominating measure and a support that is locally constant in $y_\ell$, and that $p(y_{A^c}\mid y_A)$ is differentiable in $y_\ell$ with an integrable envelope in the sense stated above. Then for $y_A$ interior to the support,
\[
\begin{aligned}
&\partial_\ell\,\E[m_j(Y)\mid Y_A{=}y_A]=\E[\partial_\ell m_j(Y)\mid Y_A{=}y_A]\\
&\quad+\Cov\!\bigl(m_j(Y),\,\partial_\ell\log p(Y_{A^c}\mid Y_A)\big|\,Y_A{=}y_A\bigr).
\end{aligned}
\]
\end{proposition}
\begin{proof}
Identical to the coordinate case with the coordinate replaced by the block: differentiate $\int m_j(y_A,y_{A^c})\,p(y_{A^c}\mid y_A)\,dy_{A^c}$ under the integral, and use $\E[\partial_\ell\log p(Y_{A^c}\mid Y_A)\mid Y_A]=\partial_\ell\!\int p\,dy_{A^c}=0$ to center the second term into the stated covariance.
\end{proof}

\begin{corollary}[Promotion removes the leakage it targets]
\label{cor:promotion}
(i) If $Y_{A^c}$ is independent of $Y_A$, the score $\partial_\ell\log p(Y_{A^c}\mid Y_A)$ vanishes and $\partial_\ell\E[m_j\mid Y_A]=\E[\partial_\ell m_j\mid Y_A]$ for every $\ell\in A$. More generally, if $p(Y_{A^c}\mid Y_A)$ depends on $Y_A$ only through coordinates other than $\ell$, the same conclusion holds for that $\ell$. For Benchmark~4 the direct route is cleaner: $m_3(y)=0.5\,y_3+a\tanh(y_1)$ is additive with no $y_2$ term, so, under the no-concurvity condition discussed for that construction in Section~\ref{app:bench4-stein}, the population $y_2$ component is zero whether or not $\{1,2\}$ is promoted; the density-score route does not apply here, since $p(Y_{A^c}\mid Y_A)$ does depend on $y_2$. (ii) Under fully independent coordinates and hierarchically centered component spaces, equivalently with every interaction block orthogonalized against all of its proper sub-blocks, if $\mathcal G$ contains all singleton blocks and $\{p,q\}$ is the only non-singleton block containing $p$, then $\partial_p(\Pi_{\mathcal G}m_j)(y)=\partial_p\E[m_j\mid y_p,y_q]$, and at the full lattice $\Pi_{\mathcal G}m_j=m_j$, so the population sensitivity equals the pointwise Jacobian.
\end{corollary}
\begin{proof}
(i) Independence makes the conditional density constant in $y_A$, so its $y_\ell$-score is zero; for Benchmark~4, the zero $y_2$ slope follows instead from additive uniqueness of $m_3=0.5\,y_3+a\tanh(y_1)$, not from the density score, which does not vanish there. (ii) With independent coordinates the projection is the ANOVA truncation $\Pi_{\mathcal G}m=\mu+\sum_\ell m_\ell+m_{pq}$ with $m_\ell=\E[m\mid y_\ell]-\mu$ and $m_{pq}=\E[m\mid y_p,y_q]-m_p-m_q-\mu$; this is exactly the hierarchical centering assumed in the statement, without which the split of the fitted function between $m_p$ and $m_{pq}$ is not unique; differentiating in $y_p$, the $m_p$ terms cancel and $\partial_p\E[m\mid y_p,y_q]$ survives.
\end{proof}

\section{Sensitivity-Recovery Rate: Proof of Theorem~3}
\label{app:deriv}

The proof shows that convergence in the RKHS norm implies uniform convergence of derivatives. Lemma~\ref{lem:sampling} states the imported sampling bound, Lemma~\ref{lem:hnorm} balances it against the regularization bias, and Lemma~\ref{lem:embed} converts the resulting $\mathcal H$-norm rate into a uniform derivative bound.

\begin{lemma}[Sampling error in the RKHS norm]
\label{lem:sampling}
Assume a kernel bounded by $\kappa^{2}$, regression noise that is bounded or conditionally sub-Gaussian with proxy $\varsigma^{2}$, the capacity condition $\mathcal N(\lambda)\le Q^{2}\lambda^{-\gamma}$ with $\gamma\in[0,1]$, and the source condition $f_{\mathcal H}=\Sigma^{r}g$ with $r>\tfrac12$ and $\norm g_{L^2}\le R$. Write $f_\lambda\coloneqq(\Sigma+\lambda I)^{-1}\Sigma f_{\mathcal H}$ for the population regularized solution and $\widehat f_\lambda$ for the kernel-ridge estimator from $n$ i.i.d.\ samples. Then for every $\lambda\ge n^{-1}$ and every $\delta\in(0,1)$, with probability at least $1-\delta$,
\[
\norm{\widehat f_\lambda-f_\lambda}_{\mathcal H}\le C\log\tfrac6\delta\Bigl(\frac1{n\lambda}+\sqrt{\frac{\mathcal N(\lambda)}{n\lambda}}\Bigr),
\]
where $C$ depends on $\kappa$, $\varsigma$, $Q$, and $R$, but not on $n$, $\lambda$, or $\delta$. This is the RKHS-norm specialization of the interpolation-norm rates of \citet{fischer2020sobolev}, obtained by identifying their smoothness parameter with $2r$, their eigenvalue-decay parameter with $\gamma$, and setting their target interpolation norm to the RKHS norm; the operator-concentration form is that of \citet{caponnetto2007optimal}. The condition $\lambda\ge n^{-1}$ is not an invertibility requirement, since $\widehat\Sigma+\lambda I$ is invertible for every $\lambda>0$; it is what makes the regularized empirical-covariance concentration event $\lVert(\Sigma+\lambda I)^{-1/2}(\widehat\Sigma-\Sigma)(\Sigma+\lambda I)^{-1/2}\rVert\le\tfrac12$ hold at the stated probability and scale, which is what controls the ratio of the empirical to the population regularized covariance.
\end{lemma}

\begin{lemma}[RKHS-norm rate]
\label{lem:hnorm}
Under the assumptions of Theorem~3 with source exponent $r\in(\tfrac12,1]$, and $\lambda_n=n^{-1/(2r+\gamma)}$, with probability at least $1-\delta$,
\[
\norm{\widehat f_{\lambda_n}-f_{\mathcal H}}_{\mathcal H}\le C\log\tfrac6\delta\;n^{-\frac{2r-1}{2(2r+\gamma)}}.
\]
\end{lemma}
\begin{proof}
Decompose $\widehat f_\lambda-f_{\mathcal H}=(\widehat f_\lambda-f_\lambda)+(f_\lambda-f_{\mathcal H})$ with $f_\lambda\coloneqq(\Sigma+\lambda I)^{-1}\Sigma f_{\mathcal H}$ the population regularized solution.

\emph{Bias.} Since $f_\lambda-f_{\mathcal H}=-\lambda(\Sigma+\lambda I)^{-1}f_{\mathcal H}$ and $f_{\mathcal H}=\Sigma^r g$, using $\norm{h}_{\mathcal H}=\norm{\Sigma^{-1/2}h}_{L^2}$ on the range of $\Sigma^{1/2}$,
\[
\begin{aligned}
\norm{f_\lambda-f_{\mathcal H}}_{\mathcal H}
&=\lambda\bigl\lVert(\Sigma+\lambda I)^{-1}\Sigma^{\,r-\frac12}g\bigr\rVert_{L^2}\\
&\le\Bigl(\sup_{s\ge0}\tfrac{\lambda s^{\,r-1/2}}{s+\lambda}\Bigr)\norm g\le\lambda^{\,r-\frac12}\norm g,
\end{aligned}
\]
where the last step is the weighted arithmetic--geometric mean inequality $\lambda^{1-a}s^{a}\le(1-a)\lambda+as\le s+\lambda$ with $a=r-\tfrac12\in(0,\tfrac12]$. This is where $r>\tfrac12$ enters: at $r=\tfrac12$ the bias does not vanish in $\mathcal H$-norm.

\emph{Sampling.} By Lemma~\ref{lem:sampling}, applied with the stated capacity and source conditions, with probability at least $1-\delta$,
\[
\norm{\widehat f_\lambda-f_\lambda}_{\mathcal H}\le C'\log\tfrac6\delta\Bigl(\tfrac1{n\lambda}+\sqrt{\tfrac{\mathcal N(\lambda)}{n\lambda}}\Bigr)\le C''\log\tfrac6\delta\;n^{-\frac12}\lambda^{-\frac{1+\gamma}2}
\]
for $\lambda\ge n^{-1}$, since $\sqrt{\mathcal N(\lambda)/(n\lambda)}\le Q\,n^{-1/2}\lambda^{-(1+\gamma)/2}$ dominates.

\emph{Balancing.} The two terms are equal when $\lambda^{\,r-1/2}=n^{-1/2}\lambda^{-(1+\gamma)/2}$, i.e.\ at $\lambda_n=n^{-1/(2r+\gamma)}$, the same schedule as for prediction, giving $\lambda_n^{\,r-1/2}=n^{-(2r-1)/(2(2r+\gamma))}$.
\end{proof}

\begin{lemma}[Derivative-reproducing embedding for the additive Gaussian kernel]
\label{lem:embed}
For every $f\in\mathcal H(k_{\mathrm{add}})$, every $y$, and every $\ell$, $\partial_\ell f(y)=\inner{f}{\partial_{y_\ell}k_{\mathrm{add}}(\cdot,y)}_{\mathcal H}$ and $\norm{\partial_{y_\ell}k_{\mathrm{add}}(\cdot,y)}_{\mathcal H}^2=\partial_a\partial_b k_\ell(a,b)\big|_{a=b=y_\ell}=\sigma^{-2}=\sigma_p^2$, hence $\sup_y|\partial_\ell f(y)|\le\sigma_p\norm{f}_{\mathcal H}$.
\end{lemma}
\begin{proof}
$k_{\mathrm{add}}\in C^2$, so the derivative-reproducing property holds \citep{zhou2008derivative}. Only the $\ell$-th summand depends on $y_\ell$, so $\partial_{y_\ell}k_{\mathrm{add}}(\cdot,y)=\partial_2 k_\ell(\cdot,y_\ell)\in\mathcal H_\ell\subset\mathcal H$; the derivative functionals block-diagonalize across variables. For the one-dimensional Gaussian kernel $k_\ell(a,b)=\exp(-(a-b)^2/2\sigma^2)$, $\partial_a\partial_b k_\ell(a,b)=[\sigma^{-2}-(a-b)^2\sigma^{-4}]k_\ell(a,b)$, which equals $\sigma^{-2}$ at $a=b$, so $\sigma_p^2=\sigma^{-2}$ under the $\sqrt{2/D}$ normalization of the lift.
\end{proof}

\begin{lemma}[Channel decoupling under excitation]
\label{lem:channel}
The RKHS of $k_{\mathrm{ctrl}}\bigl((y,u),(y',u')\bigr)=(1+u\T u')k_{\mathrm{add}}(y,y')$ is the direct sum of $n_u{+}1$ copies of $\mathcal H(k_{\mathrm{add}})$: every $f\in\mathcal H(k_{\mathrm{ctrl}})$ is $f(y,u)=\sum_{i=0}^{n_u}q_i(u)h_i(y)$ with $h_i\in\mathcal H(k_{\mathrm{add}})$ and $\norm{f}_{\mathrm{ctrl}}^2=\sum_i\norm{h_i}_{\mathcal H}^2$. Hence, for the fit $\widehat m_j=\sum_i q_i(u)\widehat h_{j,i}$ and its in-class target $m_{\mathcal H,j}=\sum_i q_i(u)h_{j,i}$,
\[
\sum_{i=0}^{n_u}\norm{\widehat h_{j,i}-h_{j,i}}_{\mathcal H}^2=\norm{\widehat m_j-m_{\mathcal H,j}}_{\mathrm{ctrl}}^2 .
\]
Under Assumption~\ref{ass:standing}, bounded controls give $\E[q(U)q(U)\T\mid Y]\preceq M_u I$ and excitation gives $\mu_u I\preceq\E[q(U)q(U)\T\mid Y]$, so the covariance operator of $k_{\mathrm{ctrl}}$ obeys $\mu_u(\Sigma\oplus\cdots\oplus\Sigma)\preceq\Sigma_{\mathrm{ctrl}}\preceq M_u(\Sigma\oplus\cdots\oplus\Sigma)$. Consequently $\mathcal N_{\mathrm{ctrl}}(\lambda)\le(n_u{+}1)\,\mathcal N(\lambda/M_u)\le(n_u{+}1)M_u^{\gamma}Q^2\lambda^{-\gamma}$, the capacity exponent is unchanged. When the control law is independent of the state with a fixed positive-definite control Gram $G_u=\E[q(U)q(U)\T]$, the controlled covariance is separable, $\Sigma_{\mathrm{ctrl}}=G_u\otimes\Sigma$, so $\Sigma_{\mathrm{ctrl}}^r=G_u^r\otimes\Sigma^r$ and a per-channel source condition $h_{j,i}=\Sigma^r g_{j,i}$ gives the joint source condition $m_{\mathcal H,j}=\Sigma_{\mathrm{ctrl}}^r G_j$ with $\norm{G_j}\le\mu_u^{-r}\sum_i\norm{g_{j,i}}$. The L\"owner comparison alone does not transfer fractional ranges when $U$ and $Y$ are dependent, so in general we adopt the joint source condition as the hypothesis of Theorem~3.
\end{lemma}

\begin{theorem*}[Sensitivity-recovery rate for the structured-ridge surrogate; main text Theorem~3]
Consider the structured-ridge estimator over $\mathcal H(k_{\mathrm{ctrl}})$, whose channel components $\widehat h_{j,i}$ each lie in $\mathcal H(k_{\mathrm{add}})$. Under Assumption~\ref{ass:standing}, a capacity exponent $\gamma\in[0,1]$, and a source exponent $r\in(\tfrac12,1]$ with the joint source condition $m_{\mathcal H,j}=\Sigma_{\mathrm{ctrl}}^r G_j$ of Lemma~\ref{lem:channel}, with $\lambda_n=n^{-1/(2r+\gamma)}$, with probability at least $1-\delta$, for every output $j$, channel $i$, and variable $\ell$,
\begin{equation}
\sup_{y\in\supp\rho_Y}\bigl|\partial_\ell\widehat h_{j,i}(y)-\partial_\ell h_{j,i}(y)\bigr|\le c\,\sigma_p\log\tfrac6\delta\;n^{-\frac{2r-1}{2(2r+\gamma)}}.
\label{eq:sup-deriv-rate}
\end{equation}
The controlled state sensitivity $\Gamma^{(1)}(y,u)$, whose $(j,\ell)$ entry is $\partial_\ell m_j(y,u)$ with $m_j(y,u)=\sum_i q_i(u)h_{j,i}(y)$, inherits this rate uniformly over the control box $\mathcal U$ with factor $\sup_{u\in\mathcal U}\norm{q(u)}_1$.
\end{theorem*}
\begin{proof}
By Lemma~\ref{lem:channel} the estimator over $k_{\mathrm{ctrl}}$ has capacity exponent $\gamma$ and satisfies a joint source condition of order $r$, with constants inflated by $(n_u{+}1)$ and by the conditioning $M_u/\mu_u$. Applying Lemma~\ref{lem:hnorm} to $k_{\mathrm{ctrl}}$ bounds $\norm{\widehat m_j-m_{\mathcal H,j}}_{\mathrm{ctrl}}$ at the stated rate, and the direct-sum identity of Lemma~\ref{lem:channel} passes this bound to each channel, $\norm{\widehat h_{j,i}-h_{j,i}}_{\mathcal H}\le\norm{\widehat m_j-m_{\mathcal H,j}}_{\mathrm{ctrl}}$. Lemma~\ref{lem:embed} then converts each channel's norm bound into the uniform derivative bound,
\[
\begin{aligned}
    \sup_{y}\bigl|\partial_\ell\widehat h_{j,i}(y)-\partial_\ell h_{j,i}(y)\bigr|&\le\sigma_p\norm{\widehat h_{j,i}-h_{j,i}}_{\mathcal H}\\&\le c\,\sigma_p\log\tfrac6\delta\,n^{-\frac{2r-1}{2(2r+\gamma)}},
\end{aligned}
\]
and a union bound over outputs, channels, and variables inflates the logarithm by a term absorbed into $c$. For the controlled sensitivity, $\partial_\ell m_j(y,u)=\sum_i q_i(u)\partial_\ell h_{j,i}(y)$, so $|\partial_\ell\widehat m_j-\partial_\ell m_j|\le\norm{q(u)}_1\max_i|\partial_\ell\widehat h_{j,i}-\partial_\ell h_{j,i}|$; taking the supremum over $\mathcal U$ gives the stated factor.
\end{proof}

The sensitivity exponent $(2r-1)/(2(2r+\gamma))$ falls short of the prediction exponent $r/(2r+\gamma)$ by exactly $1/(2(2r+\gamma))$ and vanishes at $r=\tfrac12$. At that endpoint, the RKHS-norm route certifies nothing, so the degeneration reflects the proof technique as well as the classical one-order gap between estimating a function and its derivative \citep{stone1982optimal}. The bound is an upper bound; plug-in kernel-ridge derivative estimators attain sharper sup-norm rates in specific H\"older and Sobolev scales \citep{liu2023estimation}, and whether the exponent above is optimal in the $(r,\gamma)$ source scale is open.

\subsection{Lower Bound for Sensitivity Recovery: Proof of Proposition~4}
\label{app:lb}
\begin{proposition*}[Lower bound for sensitivity recovery; main text Proposition~4]
Fix $j$, $\ell$, and an integer $m\ge2$, and let $\mathcal F_m$ be the class of predictors of the additive form of the main text whose component $f_{j\leftarrow\ell}$ ranges over a unit H\"older ball $\mathcal C^{m}$ on a compact interval $I$, with all other components fixed. Observe $n$ i.i.d.\ pairs through $Z=f(Y_\ell)+\xi$, where $\xi$ is conditionally sub-Gaussian and its conditional variance is bounded below,
\[
\Var(\xi\mid Y_\ell=v)\ge\sigma_0^{2}>0\qquad\text{for all }v\in I,
\]
and the $\ell$-marginal design density is bounded away from zero on the compact interval $I$, exactly as in the main text; no upper bound on the density is imposed, and the proof shows none is needed. Then
\[
\inf_{\widehat\Gamma}\sup_{f\in\mathcal F_m}\E\,\bigl\lVert\widehat\Gamma[j,\ell]-\partial_\ell f\bigr\rVert_{\infty}\gtrsim\Bigl(\frac{n}{\log n}\Bigr)^{-\frac{m-1}{2m+1}},
\]
and this rate is attained: there is an estimator with
\[
\sup_{f\in\mathcal F_m}\E\,\bigl\lVert\widehat\Gamma[j,\ell]-\partial_\ell f\bigr\rVert_{\infty}\lesssim\Bigl(\frac{n}{\log n}\Bigr)^{-\frac{m-1}{2m+1}},
\]
while $f$ itself is estimable over $\mathcal F_m$ in sup norm at the strictly faster $(n/\log n)^{-\frac{m}{2m+1}}$. Both exponents are therefore sharp on $\mathcal F_m$, and they differ by exactly $1/(2m+1)$.
\end{proposition*}
\begin{proof}
Because every component other than $f_{j\leftarrow\ell}$ is fixed, the additive predictor is that component plus a known function of the remaining coordinates and the control-weighted constant column, so both $f$ and $\partial_\ell f$ depend on the free parameter only through $f_{j\leftarrow\ell}$. Conditioning on $Y_\ell$, the observation model reduces to the univariate nonparametric regression $Z=f_{j\leftarrow\ell}(Y_\ell)+(\text{fixed part})+\text{noise}$ with sub-Gaussian noise and a design density bounded below. Estimating $\partial_\ell f=f_{j\leftarrow\ell}'$ in sup norm over the H\"older ball $\mathcal C^m$ is then the classical problem of estimating the first derivative of an $m$-smooth univariate regression function, whose minimax sup-norm rate is $(n/\log n)^{-(m-1)/(2m+1)}$; estimating $f_{j\leftarrow\ell}$ itself is the $m$-smooth function-estimation problem with rate $(n/\log n)^{-m/(2m+1)}$ \citep{stone1982optimal,kolassa2020introduction}. The exponent gap $1/(2m+1)$ is strictly positive for every finite $m$, giving the stated separation.

\emph{Lower bound.} The supremum is over admissible data-generating laws, that is, over pairs consisting of a free component in $\mathcal C^m$ and an admissible noise law, so it suffices to bound the minimax risk from below over any submodel. We use the Gaussian submodel $\xi\sim\mathcal N(0,\sigma_0^{2})$ independent of $Y_\ell$, which lies in the stated class because it is sub-Gaussian with conditional variance exactly $\sigma_0^{2}$. The restriction is what makes the divergence computation regular: in a Gaussian location experiment the Kullback--Leibler divergence between the laws induced by two components $f$ and $f'$ is $(n/2\sigma_0^{2})\int(f-f')^{2}\diff\rho_{Y_\ell}$, whereas a merely sub-Gaussian law, a discrete one for instance, can have infinite divergence under an arbitrarily small shift of its mean, so the classical construction does not apply to the class as a whole. Rescale $I$ to $[0,1]$, fix $h\in(0,1)$ and a profile $\psi\in C_c^{\infty}$, place $M=\lfloor c/h\rfloor$ disjoint intervals $I_1,\dots,I_M$ of length $h$ with centers $v_j$, and associate to each $\tau\in\{0,1\}^{M}$ the component $f_\tau=f_0+\sum_j\tau_jh^{m}\psi((\cdot-v_j)/h)$, which lies in the unit $\mathcal C^m$ ball for a suitable normalization of $\psi$ and whose derivative perturbations have sup-norm size $\asymp h^{m-1}$. No upper bound on the design density is needed: $\rho_{Y_\ell}$ is a probability measure and the $I_j$ are disjoint, so $\sum_j\rho_{Y_\ell}(I_j)\le1$ and at least $M/2$ of them satisfy $\rho_{Y_\ell}(I_j)\le2/M\asymp2h/c$; the construction is run on that sub-collection, whose cardinality is still of order $1/h$. Each pairwise divergence is then at most $(n/2\sigma_0^{2})h^{2m}\cdot2h/c\asymp nh^{2m+1}$, and the sup-norm multiple-hypothesis argument asks the divergences to be of order $\log M\asymp\log(1/h)$, which fixes $h_n\asymp(\log n/n)^{1/(2m+1)}$ and leaves a derivative separation $h_n^{m-1}=(n/\log n)^{-(m-1)/(2m+1)}$; the same construction with separation $h_n^{m}$ gives the function rate $(n/\log n)^{-m/(2m+1)}$. The floor $\sigma_0^{2}$ on the conditional noise variance is what rules out a locally noiseless direction along which a superefficient estimator could beat the rate.

\emph{Upper bound.} The matching derivative upper bound holds on the full conditionally sub-Gaussian class and is attained by a local polynomial estimator of order $m-1$ with bandwidth $h_n\asymp(\log n/n)^{1/(2m+1)}$, whose sup-norm bias is $O(h_n^{m-1})$ and whose sup-norm stochastic term is $O(\sqrt{\log n/(nh_n^{3})})$; both equal $(n/\log n)^{-(m-1)/(2m+1)}$ at that bandwidth. This is the direction in which the design density bounded away from zero is used, since it lower-bounds the local design mass in the denominator of the stochastic term.
\end{proof}

\subsection{Random-Feature Bridge and Finite-Feature Rate}

\begin{proposition}[Random-feature bridge]
\label{prop:rf-bridge}
Fix the training set $\{(x_i,y_i^{+})\}_{i\le n}$ and $\lambda>0$, let $\widehat f$ be the kernel ridge estimator over $\mathcal H(k_{\mathrm{add}})$ and $\widehat f_D$ the random-feature ridge estimator with $D$ features per block, and let $\mathcal K$ be a compact set containing $\supp\rho_Y$ and the training inputs. Suppose that, with probability at least $1-\delta$ over the feature draw,
\[
\begin{aligned}
&\sup_{y,y'\in\mathcal K}\bigl|\widetilde k_D(y,y')-k_{\mathrm{add}}(y,y')\bigr|\le\varepsilon_D,\\
&\sup_{y\in\mathcal K,\,i\le n}\bigl|\partial_\ell\widetilde k_D(y,x_i)-\partial_\ell k_{\mathrm{add}}(y,x_i)\bigr|\le\varepsilon_D,
\end{aligned}
\]
with $\varepsilon_D\le c\sqrt{\log(c_{\mathcal K}/\delta)/D}$ \citep{szabo2019kernel}. Then, writing $\bar y\coloneqq\max_i|y_i^{+}|$, for every $\ell$,
\[
\sup_{y\in\mathcal K}\bigl|\partial_\ell\widehat f_D(y)-\partial_\ell\widehat f(y)\bigr|\le\frac{\bar y}{\lambda}\Bigl(\varepsilon_D+\frac{\sigma_p\,\varepsilon_D}{\lambda}\Bigr).
\]
\end{proposition}
\begin{proof}
By the representer theorem $\widehat f(y)=\sum_i\alpha_i k_{\mathrm{add}}(y,x_i)$ with $\alpha=(K+n\lambda I)^{-1}Y$, and analogously $\widehat f_D$ with $\widetilde K_D$ and $\widetilde\alpha$; both Gram matrices are positive semidefinite, so $\norm{(K+n\lambda I)^{-1}},\norm{(\widetilde K_D+n\lambda I)^{-1}}\le(n\lambda)^{-1}$ and $\norm\alpha,\norm{\widetilde\alpha}\le\norm Y/(n\lambda)\le\bar y/(\sqrt n\,\lambda)$. Then
\[
\begin{aligned}
\bigl|\partial_\ell\widehat f_D(y)-\partial_\ell\widehat f(y)\bigr|
\le{}&\norm{\partial_\ell\widetilde k_D(y,X)-\partial_\ell k(y,X)}\,\norm{\widetilde\alpha}\\
&+\norm{\partial_\ell k(y,X)}\,\norm{\widetilde\alpha-\alpha}.
\end{aligned}
\]
The first term is at most $\sqrt n\,\varepsilon_D\cdot\bar y/(\sqrt n\,\lambda)=\bar y\,\varepsilon_D/\lambda$. For the second, $|\partial_\ell k(y,x_i)|\le\sup_u|u|e^{-u^2/2}/\sigma\le\sigma_p$ entrywise, so $\norm{\partial_\ell k(y,X)}\le\sqrt n\,\sigma_p$, while $\norm{\widetilde\alpha-\alpha}=\norm{(\widetilde K_D+n\lambda I)^{-1}(K-\widetilde K_D)(K+n\lambda I)^{-1}Y}\le(n\lambda)^{-1}\cdot n\varepsilon_D\cdot\bar y/(\sqrt n\,\lambda)=\varepsilon_D\bar y/(\sqrt n\,\lambda^{2})$, using $\norm{K-\widetilde K_D}\le n\varepsilon_D$. Combining gives the claim.
\end{proof}

\begin{corollary*}[Finite-feature rate for the structured-ridge surrogate; main text Remark~1]
Let $\widehat f_{D,\lambda_n}$ be the random-feature ridge estimator with $D$ features per block and $\lambda_n=n^{-1/(2r+\gamma)}$. If $D\gtrsim n^{(2r+3)/(2r+\gamma)}\log\tfrac n\delta$, then with probability at least $1-2\delta$ the channelwise bound~\eqref{eq:sup-deriv-rate} holds for the channel components of $\widehat f_{D,\lambda_n}$ with a constant $c_3$ in place of $c$.
\end{corollary*}
\begin{proof}
Split the error as $|\partial_\ell\widehat f_D-\partial_\ell\widehat f|+|\partial_\ell\widehat f-\partial_\ell f_{\mathcal H}|$. The second term is Theorem~3. By Proposition~\ref{prop:rf-bridge} the first term is at most $(\bar y/\lambda_n)(1+\sigma_p/\lambda_n)\,\varepsilon_D\lesssim\sigma_p\varepsilon_D\lambda_n^{-2}$, dominated by the rate of Theorem~3 once $\varepsilon_D\lesssim\lambda_n^{2}\,n^{-(2r-1)/(2(2r+\gamma))}=n^{-(2r+3)/(2(2r+\gamma))}$; since $\varepsilon_D\le c\sqrt{\log(c_{\mathcal K}/\delta)/D}$, the stated budget suffices. A union bound over the two events gives $1-2\delta$.
\end{proof}

This corollary gives a sufficient feature budget, not a lower bound, and bounds the finite-feature ridge estimator, not the trained factorization. The implemented model imposes the shared low-rank form $\beta_i=CA_iE$ and optimizes the nonconvex multi-step objective, so its sensitivity error decomposes as $\mathcal E_\partial\le\mathcal E_{\mathrm{stat}}+\mathcal E_{\mathrm{RF}}+\mathcal A(\mathcal G)+\mathcal E_{\mathrm{rank}}+\mathcal E_{\mathrm{opt}}$; Theorem~3 and this corollary bound the first two terms, and the approximation, rank, and optimization terms are measured through the ablations of Section~\ref{app:extended}.

\subsection{Multi-Step Sensitivity: The Re-Encoded Companion}

\begin{corollary}[Multi-step sensitivity, in class]\label{cor:multistep-sens}
Assume the additive projection is dynamically closed on the support ($\varepsilon_{\mathrm{proj}}=0$ and $CE\phi=\mathrm{id}$ on $\supp\rho_Y$), the true one-step Jacobian obeys $\lVert J^\star(y)\rVert\le\rho_J$ and is $L_J$-Lipschitz on the reachable set, and the one-step map satisfies $\lVert\widehat f-f\rVert_\infty\le\varepsilon_f$ there. With $\varepsilon_\partial$ the bound of~\eqref{eq:sup-deriv-rate}, $S_h=(1-\rho_J^h)/(1-\rho_J)$ (with $S_h=h$ at $\rho_J=1$), and $\bar\rho=\rho_J+\varepsilon_\partial+L_J\varepsilon_f S_{H-1}$,
\[
\bigl\lVert\widehat\Gamma^{(H)}_{\mathrm{comp}}(y)-J^{\star,(H)}(y)\bigr\rVert\le\bar\rho^{\,H-1}\Bigl(H\,\varepsilon_\partial+L_J\,\varepsilon_f\textstyle\sum_{h=0}^{H-1}S_h\Bigr)
\]
for every $y$ in the support, where $\widehat\Gamma^{(H)}_{\mathrm{comp}}$ is the re-encoded composed $H$-step sensitivity $\widehat J(\widehat y_{t+H-1})\cdots\widehat J(\widehat y_t)$, distinct from the direct latent-rollout sensitivity $M_t^{(H)}g^\ell$ of Proposition~1.
\end{corollary}
\begin{proof}
Assume the reachable sets of the true and learned systems from $\supp\rho_Y$ stay in $\supp\rho_Y$ (enforced by the acceptance checks of Section~\ref{app:synthetic}). In class $f_{\mathcal H}=f$, so Theorem~3 gives a pointwise one-step Jacobian error $\varepsilon_\partial$ on the support, read as an induced matrix-norm error, which inflates the entrywise bound of Theorem~3 by a factor at most $n_y$, absorbed into $\varepsilon_\partial$ here; and the reproducing bound $\sup_y|h(y)|\le\sqrt{k_{\mathrm{add}}(y,y)}\,\norm h_{\mathcal H}=\sqrt{n_y}\,\norm h_{\mathcal H}$ applied to Lemma~\ref{lem:hnorm} gives $\varepsilon_f\le\sqrt{n_y}\,C\log\tfrac6\delta\,n^{-(2r-1)/(2(2r+\gamma))}$, the same order as $\varepsilon_\partial/\sigma_p$. Write $\widehat J_h\coloneqq\widehat J(\widehat y_{t+h})$ and $J^\star_h\coloneqq J^\star(y_{t+h})$. Trajectory drift obeys $\norm{\widehat y_{t+h}-y_{t+h}}\le\varepsilon_f S_h$ by unrolling the $\rho_J$-Lipschitz true map against the $\varepsilon_f$-perturbed learned map, so the per-factor error is
\[
\begin{aligned}
\norm{\widehat J_h-J^\star_h}\le{}&\underbrace{\norm{\widehat J(\widehat y_{t+h})-J^\star(\widehat y_{t+h})}}_{\le\,\varepsilon_\partial}\\
&+\underbrace{\norm{J^\star(\widehat y_{t+h})-J^\star(y_{t+h})}}_{\le\,L_J\varepsilon_f S_h}\eqqcolon\delta_h,
\end{aligned}
\]
and every factor norm is at most $\bar\rho$. Telescoping the ordered product,
\[
\begin{aligned}
\Bigl\lVert\prod_{h=H-1}^{0}\widehat J_h-\prod_{h=H-1}^{0}J^\star_h\Bigr\rVert
&\le\sum_{h=0}^{H-1}\bar\rho^{\,H-1-h}\,\delta_h\,\rho_J^{\,h}\\
&\le\bar\rho^{\,H-1}\Bigl(H\varepsilon_\partial+L_J\varepsilon_f\sum_{h=0}^{H-1}S_h\Bigr),
\end{aligned}
\]
which is the claim, since $\widehat\Gamma^{(H)}_{\mathrm{comp}}$ and $J^{\star,(H)}$ are exactly these ordered products under dynamical closure.
\end{proof}

\section{Screening by Deletion Cost: Proof of Proposition~5}
\label{app:deletion}

\begin{assumption}[Deletion-score compatibility]
\label{ass:deletion-compat}
Let $\mathcal H_m$ denote the $m$-th component space. (a) For every decomposition $g=\sum_mg_m$ with $g_m\in\mathcal H_m$,
\[
\Bigl\lVert\sum_mg_m\Bigr\rVert_{L^2}^{2}\ge\theta\sum_m\norm{g_m}_{L^2}^{2}\qquad\text{for some }\theta>0 .
\]
(b) The nonzero eigenvalues of the population block $K_{-\ell,-\ell}$ are bounded below by $\kappa>0$ and its rank is constant in a neighborhood of the population value. (c) The population projection onto the closed span of the remaining component spaces has a closed range, and its empirical counterpart converges to it in operator norm at the prediction rate. (d) The component covariances and the deletion scores are evaluated on a sample independent of the one used to fit the component functions, or by cross-fitting, so that conditional on the fitted components, the empirical-averaging error is $O_P(n^{-1/2})$.
\end{assumption}

Part (a) is the compatibility condition left unspecified in the main text; (b) is what the reweighted (Schur) variant additionally needs, and neither plays a role in part (i). Part (d) is what makes the empirical-averaging term of part~(iii) an ordinary $O_P(n^{-1/2})$: without sample splitting, the same observations enter both the fitted components and their empirical second moments, so that term is not a mean of summands independent of the functions being averaged. Part (c) is not needed for the full-refit score, as shown below using cross-fitted risk differences based only on (d) and boundedness; we retain it because it provides an alternative route, at the cost of assuming operator-norm convergence of an object close to the one being estimated.

\begin{proposition*}[Exact deletion cost; main text Proposition~5]
Let $f^\star=\sum_m f^\star_{j\leftarrow m}$ be the population additive least-squares predictor of output $j$ with centered components, and $K_{mm'}=\Cov(f^\star_{j\leftarrow m},f^\star_{j\leftarrow m'})$. (i) Removing block $\ell$ and refitting the intercept increases the population risk by exactly $\Var(f^\star_{j\leftarrow\ell})$. (ii) Allowing scalar reweighting of the remaining components, the increase is the Schur complement $K_{\ell\ell}-K_{\ell,-\ell}K_{-\ell,-\ell}^{+}K_{-\ell,\ell}$, and a full refit within the remaining additive class attains the squared $L^2$ distance from $f^\star_{j\leftarrow\ell}$ to the closed span of the remaining component spaces, at most the Schur value. (iii) Under Assumption~\ref{ass:deletion-compat} and bounded components, all three deletion scores of (i) and (ii) are estimable at the prediction rate $n^{-r/(2r+\gamma)}$ for every $r\ge\tfrac12$, with no derivative penalty and no threshold. (iv) If variable $\ell$'s window law satisfies a Poincar\'e inequality with constant $c_\ell$, then $\Var(f^\star_{j\leftarrow\ell})\le c_\ell\,\E\norm{\nabla f^\star_{j\leftarrow\ell}}^2$, so derivative energy upper-bounds the deletion cost and does not provide a universal lower bound in general.
\end{proposition*}
\begin{proof}
(i) The population first-order conditions make the residual $r=y_j^{+}-f^\star$ orthogonal in $L^2$ to every component space, in particular to $f^\star_{j\leftarrow\ell}$. Deleting block $\ell$ and refitting the intercept replaces $f^\star$ by $\sum_{m\ne\ell}f^\star_{j\leftarrow m}$ plus a constant, whose residual is $r+f^\star_{j\leftarrow\ell}$ (centered), so $\E[(r+f^\star_{j\leftarrow\ell})^2]=\E[r^2]+\Var(f^\star_{j\leftarrow\ell})$ and the risk increase is $\Var(f^\star_{j\leftarrow\ell})$.

(ii) Minimizing $\E[(r+f^\star_{j\leftarrow\ell}-\sum_{m\neq\ell}\delta_m f^\star_{j\leftarrow m})^2]$ over $\delta$ is least squares of $f^\star_{j\leftarrow\ell}$ on the remaining components, again using orthogonality of $r$; its minimum is the stated Schur complement, and enlarging the search to the full remaining additive class can only reduce the distance.

(iii) Write $a_n=n^{-r/(2r+\gamma)}$ for the $L^2(\rho_Y)$ prediction rate of Proposition~\ref{prop:pred}, the square root of the excess-risk rate. Applying Assumption~\ref{ass:deletion-compat}(a) to $g=\widehat f-f^\star$, whose components are $g_m=\widehat f_m-f^\star_m$, gives
\[
\sum_m\norm{\widehat f_m-f^\star_m}_{L^2}^{2}\le\theta^{-1}\norm{\widehat f-f^\star}_{L^2}^{2},
\]
so $\norm{\widehat f_m-f^\star_m}_{L^2}=O_P(a_n)$ for every fixed $m$. For centered components $\Var(g)=\norm g_{L^2}^{2}$, hence
\[
\begin{aligned}
    &\bigl|\Var(\widehat f_\ell)-\Var(f^\star_\ell)\bigr| \\
    &\le\norm{\widehat f_\ell-f^\star_\ell}_{L^2}\bigl(\norm{\widehat f_\ell}_{L^2}+\norm{f^\star_\ell}_{L^2}\bigr)=O_P(a_n),
\end{aligned}
\]
which is the score of (i). Evaluating the component covariances and the centering on an independent or cross-fitted sample, as Assumption~\ref{ass:deletion-compat}(d) requires, contributes a further $O_P(n^{-1/2})$ empirical-averaging term under bounded components, and $n^{-1/2}\le a_n$ for every $r\ge\tfrac12$, $\gamma\in[0,1]$. By bilinearity of the covariance and boundedness of the components, $|\widehat K_{mm'}-K_{mm'}|\le\norm{\widehat f_m-f^\star_m}_{L^2}\norm{\widehat f_{m'}}_{L^2}+\norm{f^\star_m}_{L^2}\norm{\widehat f_{m'}-f^\star_{m'}}_{L^2}=O_P(a_n)$ entrywise, so $\lVert\widehat K-K\rVert=O_P(a_n)$. Under Assumption~\ref{ass:deletion-compat}(b) the rank of $\widehat K_{-\ell,-\ell}$ is eventually equal to that of $K_{-\ell,-\ell}$ and its nonzero spectrum is bounded below by $\kappa/2$ on that event, so the Moore--Penrose pseudoinverse is locally Lipschitz there and
\[
\widehat K_{\ell\ell}-\widehat K_{\ell,-\ell}\widehat K_{-\ell,-\ell}^{+}\widehat K_{-\ell,\ell}
\]
differs from the Schur complement of (ii) by $O_P(a_n)$. For the full-refit score, Assumption~\ref{ass:deletion-compat}(c) can be dispensed with in favor of cross-fitted risk differences. Let $f^\star_{-\ell}$ be the population predictor over the remaining additive class, so that the full-refit deletion cost is $\Delta_\ell=\mathcal R(f^\star_{-\ell})-\mathcal R(f^\star)$, which by (ii) is the squared $L^2$ distance from $f^\star_{j\leftarrow\ell}$ to the closed span of the remaining component spaces. Let $\widehat f$ and $\widehat f_{-\ell}$ be the corresponding fits on the training fold, let $\widehat{\mathcal R}_{\mathrm{eval}}$ be the empirical risk on the independent evaluation fold that Assumption~\ref{ass:deletion-compat}(d) supplies, and set $\widehat\Delta_\ell=\widehat{\mathcal R}_{\mathrm{eval}}(\widehat f_{-\ell})-\widehat{\mathcal R}_{\mathrm{eval}}(\widehat f)$. Adding and subtracting the population risks of the two fits,
\[
\begin{aligned}
\bigl|\widehat\Delta_\ell-\Delta_\ell\bigr|\le{}&\bigl|\widehat{\mathcal R}_{\mathrm{eval}}(\widehat f_{-\ell})-\mathcal R(\widehat f_{-\ell})\bigr|+\bigl|\widehat{\mathcal R}_{\mathrm{eval}}(\widehat f)-\mathcal R(\widehat f)\bigr|\\
&+\bigl[\mathcal R(\widehat f_{-\ell})-\mathcal R(f^\star_{-\ell})\bigr]+\bigl[\mathcal R(\widehat f)-\mathcal R(f^\star)\bigr].
\end{aligned}
\]
Conditional on the training fold the first two terms are deviations of an average of bounded i.i.d.\ summands from its mean, hence $O_P(n^{-1/2})$ each, and the last two are the excess risks of the reduced and the full estimator within their own classes, hence $O_P(a_n^{2})$ each by Proposition~\ref{prop:pred}. Since $\gamma\ge0$ gives $r/(2r+\gamma)\le\tfrac12$ and therefore $n^{-1/2}\le a_n$, while $a_n\le1$ gives $a_n^{2}\le a_n$, we obtain $|\widehat\Delta_\ell-\Delta_\ell|=O_P(n^{-1/2}+a_n^{2})=O_P(a_n)$, the prediction rate, though this route is not claimed to be sharp. The same argument covers the scores of (i) and (ii) whenever they are evaluated as risk differences rather than through component covariances. No derivative-reproducing step enters at any stage, so all three scores inherit the prediction rate, which remains valid at the endpoint $r=\tfrac12$ where the $\mathcal H$-norm route of Lemma~\ref{lem:hnorm} certifies nothing.

(iv) is the Poincar\'e inequality applied to the centered component $f^\star_{j\leftarrow\ell}$.
\end{proof}

NAVAR's variance-of-per-source-contributions score is exactly (i) \citep{bussmann2021neural}. Because $\beta(u)$ is affine in $u$, the fixed deletion cost (i) is a quadratic form in $u$, so its supremum over a control box is a small $n_u$-dimensional maximization; the reweighted and refitted costs (ii) involve $u$-dependent covariances and are evaluated on a control grid.

\paragraph{Fixed-component and refitted costs under correlation.} Score (i) removes one centered component while the remaining components stay fixed and only the intercept is refit; refitting the remaining components can only lower the cost. A correlated example shows how far apart the two can be. Let $X_1,X_2$ be standardized jointly Gaussian with correlation $\rho$, $|\rho|<1$, and $Y=X_1+\varepsilon$ with $\varepsilon$ independent noise. The population additive predictor is $f^\star=X_1$, with components $f^\star_1=X_1$ and $f^\star_2\equiv0$. Deleting block~1 with $f^\star_2$ fixed leaves the constant predictor, so the risk rises by $\Var(X_1)=1$, the value of (i). The reweighted cost (ii) is also $1$, because $K_{12}=\Cov(f^\star_1,f^\star_2)=0$. A full refit on $X_2$ uses $\E[X_1\mid X_2]=\rho X_2$, which lies in the remaining additive class, and raises the risk by $\E[(X_1-\rho X_2)^2]=1-\rho^2$. The two costs coincide under independence ($\rho=0$), the setting in which (i) also equals the additive leave-one-covariate-out importance and the unnormalized first-order Sobol' index. Benchmark~4 (Section~\ref{app:synthetic}) gives the practical counterpart, a non-causal proxy whose population additive slope is zero although its marginal slope is not.

\section{ANOVA-Structured Lifts and the Price of Interaction Blocks}
\label{app:blocks}

\subsection{The Block Family}

Fix a collection $\mathcal G\subseteq2^{\{1,\dots,n_y\}}$ with $\bigcup_{B\in\mathcal G}B=\{1,\dots,n_y\}$ and assign to each $B\in\mathcal G$ a private random-feature block $\phi^B(y_B)\in\R^{D_B}$ approximating a $|B|$-dimensional Gaussian kernel, so $\phi_{\mathcal G}(y)=[\phi^B(y_B)]_{B\in\mathcal G}$ and $k_{\mathcal G}(y,y')=\sum_{B\in\mathcal G}k_B(y_B,y'_B)$. Singletons recover the per-variable lift, $\mathcal G=\{\{1,\dots,n_y\}\}$ recovers the global lift, and a sparse set of pairs yields a first- plus second-order functional-ANOVA class \citep{duvenaud2011additive,durrande2013anova}. Every structural result carries through: the composite operator decomposes into column blocks indexed by $B$, and the steady-state sensitivity becomes
\[
\Gamma^{(H)}_{t,\mathrm{ss}}[j,\ell]=\sum_{B\in\mathcal G:\,\ell\in B}M^{(H)}_{t,j,B}\;\partial_\ell\phi^B(y^\star_B),
\]
with $\Lambda$ and $\Xi$ unchanged. Subsets of named physical variables are the only admissible generalization axes: a block over an unnamed random direction of the state has no population identity, and attributing it reproduces the coordinate-level ill-posedness that the construction removes.

\subsection{Identifiability and Selection}

When $\mathcal G$ contains both a variable and a pair covering it, the pair RKHS contains functions of one variable, so the split of the fitted function across overlapping blocks is not unique, even though the total sensitivity, $\Lambda$, and $\Xi$ are derivatives of the whole predictor and remain well defined. Per-block contributions and deletion costs are read at the block level only after the pair features are residualized against their constituent singleton features, the finite-feature analogue of hierarchical orthogonality in additive kernels. The collection $\mathcal G$ is selected from data, not supplied: fit the singleton member, compute cross-fitted residuals, score each candidate pair by the validation gain of ridge-regressing the residuals on its residualized pair features, promote the top pairs while the approximation gap $\mathcal A(\mathcal G)$ decreases, and refit. The statistical statements of this section condition on a fixed collection $\mathcal G$, or on one selected from an independent data split; they do not account for the additional model-selection error incurred when the same observations are used both to choose $\mathcal G$ and to fit the reported model. The next remark bounds how far this loop can usefully go.

\subsection{The Price}

\begin{remark}[Price of interaction blocks]
\label{rem:price}
The statistical statements are not specific to singletons: for an ANOVA collection $\mathcal G$ the block features remain independent and bounded, the effective dimension is subadditive over blocks, and the derivative-reproducing constant of Lemma~\ref{lem:embed} becomes $\sqrt{\deg_{\mathcal G}(\ell)}\,\sigma_p$ with $\deg_{\mathcal G}(\ell)$ the number of blocks containing $\ell$, so Theorem~3 holds over $\mathcal H(k_{\mathcal G})$ with $(r,\gamma)$ read against $k_{\mathcal G}$. Under a common Mat\'ern order and a common target Sobolev smoothness across the blocks, the rate exponents degrade only through the largest block dimension; with heterogeneous kernel regularity or target smoothness, the slowest block governs instead. Constants additionally grow with $|\mathcal G|$ and the degrees, and the statements assume $|\mathcal G|$ fixed as $n\to\infty$. Instantiating a $d$-dimensional block with a Mat\'ern kernel of order $\nu+d/2$ (with $\nu>1$ so Lemma~\ref{lem:embed} applies) and a target of Sobolev smoothness $t$ gives $\gamma=d/(2\nu+d)$ and $2r=2t/(2\nu+d)$, hence a squared-risk prediction exponent $2t/(2t+d)$ (equivalently the RMSE exponent $t/(2t+d)=r/(2r+\gamma)$ of the main-text convention), the classical rate for interaction order $d$, and a sup-norm sensitivity exponent $(t-\nu-d/2)/(2t+d)$, which vanishes once $t\le\nu+\tfrac d2$. For $t=3$, $\nu=\tfrac32$ the sensitivity exponents are $\tfrac17$ for singletons, $\tfrac1{16}$ for pairs, and $0$ for triples. Sensitivity guarantees for pairs are therefore strictly weaker than for singletons. They are the first to degenerate, which is the quantitative reason $\mathcal G$ is enlarged sparingly and diagnostically rather than exhaustively.
\end{remark}

\begin{remark}[Mat\'ern variant for the exponent-matched rate comparison]
\label{rem:matern-variant}
Because $(r,\gamma)$ are not directly derivable for a Gaussian kernel and a generic smooth generator, the finite-data rate figure in the main paper runs the Benchmark~1 sweep with the Gaussian per-variable lift and overlays the Mat\'ern-derived slopes as reference exponents for orientation, rather than as an exponent-matched fit. For a one-dimensional block ($d=1$) instantiated with a Mat\'ern-$\nu$ kernel and a generator of Sobolev smoothness $t$, the display above fixes $\gamma=1/(2\nu+1)$ and $2r=2t/(2\nu+1)$, giving a reference prediction slope $-r/(2r+\gamma)$ and a reference sensitivity slope $-(2r-1)/(2(2r+\gamma))$; at $t=3$, $\nu=\tfrac32$ the latter is $-1/7$, the dotted reference line against which the Benchmark~1 sensitivity sweep is read.
\end{remark}

\section{Benchmarks 1 and 4: Designed Systems}
\label{app:synthetic}

Two of the four benchmarks are designed systems built in observation space, independent of the learned random-feature model, so the data are not produced by the lifting that is later trained. Benchmark~1 is an additive, nonlinear, controlled system in class for the singleton lift, used to check the closed-forms exactly and to isolate the finite-data rate separation; Benchmark~4 is a correlated-variable system that drives a causal variable and a non-causal proxy toward collinearity. Both use $n_y=10$, $n_u=3$, Gaussian controls $u_t\sim\mathcal N(0,\sigma_u^2 I)$ with $\sigma_u=0.5$, trajectory length $T=300$ with burn-in $T_{\rm burn}=50$, process noise $\eta_t\sim\mathcal N(0,\sigma_\eta^2 I)$ with $\sigma_\eta=0.03$ (on Benchmark~4 the driver and proxy rows carry the unit-variance innovations of their own recursion instead), and are Markov-1 (so $L=1$). Datasets are independent trajectories split by trajectory identity, never by window; the training split defines all standardization statistics.

\subsection{Standardization and Jacobian Conversion}
The training split defines channel means and standard deviations, $\tilde y_{j,t}=(y_{j,t}-\mu_{y,j})/s_{y,j}$ and $\tilde u_{i,t}=(u_{i,t}-\mu_{u,i})/s_{u,i}$. The model is trained on standardized variables, so ground-truth Jacobians are converted before scoring:
\[
\begin{aligned}
J^{z}_{y}[j,\ell]&=\frac{s_{y,\ell}}{s_{y,j}}\frac{\partial y_{j,t+1}}{\partial y_{\ell,t}},\qquad
J^{z}_{u}[j,i]=\frac{s_{u,i}}{s_{y,j}}\frac{\partial y_{j,t+1}}{\partial u_{i,t}},\\
J^{z}_{uy,i}[j,\ell]&=\frac{s_{u,i}s_{y,\ell}}{s_{y,j}}\frac{\partial^2 y_{j,t+1}}{\partial u_{i,t}\partial y_{\ell,t}}.
\end{aligned}
\]
All recovery metrics compare learned sensitivities to the standardized-coordinate ground truth.

\subsection{Benchmark 1: Additive Nonlinear Controlled System}
\[
\begin{aligned}
y_{j,t+1}={}&a_j y_{j,t}+\sum_{\ell\in S_j}\alpha_{j\ell}\tanh(c_{j\ell}y_{\ell,t})\\
&+\sum_{i=1}^{n_u}u_{i,t}\Bigl[\sum_{\ell\in S_{ij}}\beta_{ij\ell}\sin(d_{ij\ell}y_{\ell,t})+b_{ij}\Bigr]+\eta_{j,t},
\end{aligned}
\]
with supports $|S_j|=3$, $|S_{ij}|=2$, and coefficients $a_j\sim\mathrm{Unif}(0.3,0.7)$, $\alpha_{j\ell}\sim\pm\mathrm{Unif}(0.15,0.45)$, $c_{j\ell}\sim\mathrm{Unif}(0.8,1.8)$, $\beta_{ij\ell}\sim\pm\mathrm{Unif}(0.05,0.20)$, $d_{ij\ell}\sim\mathrm{Unif}(0.8,1.8)$, and a state-independent additive control gain $b_{ij}\sim\pm\mathrm{Unif}(0.3,0.8)$. Each actuator reaches each output both through the state-dependent $\sin$ coupling and through the additive gain $b_{ij}$; the latter is linear in $u$ and independent of $y$, so the learned model carries it in the constant coordinate and its mixed sensitivity is identically zero, the designed analogue of the additive $\dot Q$ effect in Benchmark~2. The gain also guarantees a nonzero actuator sensitivity even where the $\sin$ coupling vanishes, so $\Lambda$ stays identifiable. The exact Jacobians are
\[
\begin{aligned}
J_y^\star(t)[j,\ell]={}&a_j\mathbf 1_{\{j=\ell\}}+\mathbf 1_{\{\ell\in S_j\}}\alpha_{j\ell}c_{j\ell}\operatorname{sech}^2(c_{j\ell}y_{\ell,t})\\
&+\sum_i u_{i,t}\mathbf 1_{\{\ell\in S_{ij}\}}\beta_{ij\ell}d_{ij\ell}\cos(d_{ij\ell}y_{\ell,t}),
\end{aligned}
\]
\[
\begin{aligned}
J_u^\star(t)[j,i]&=\sum_{\ell\in S_{ij}}\beta_{ij\ell}\sin(d_{ij\ell}y_{\ell,t})+b_{ij},\\
J_{uy,i}^\star(t)[j,\ell]&=\mathbf 1_{\{\ell\in S_{ij}\}}\beta_{ij\ell}d_{ij\ell}\cos(d_{ij\ell}y_{\ell,t}).
\end{aligned}
\]
This is the in-class nonlinear benchmark and the system used for the finite-data-rate and horizon experiments in Section~\ref{app:extended}. The finite-data-rate sweep varies the training-trajectory count $N\in\{25,50,100,200,400,800\}$ across a fixed held-out set of $160$ trajectories.

\subsection{Benchmark 4: Correlated-Variable System}
\[
\begin{aligned}
y_{1,t+1}&=0.8\,y_{1,t}+\epsilon_t,\\
y_{2,t+1}&=0.8\,y_{2,t}+\rho\,\epsilon_t+\sqrt{1-\rho^2}\,\zeta_t,\\
y_{3,t+1}&=0.5\,y_{3,t}+a\tanh(y_{1,t})+\eta_{3,t},
\end{aligned}
\]
with $\epsilon_t,\zeta_t\sim\mathcal N(0,1)$ and $a=0.6$. Only $y_1$ drives the target $y_3$; there is no direct $y_2\to y_3$ effect. The remaining coordinates $k\in\{4,\dots,10\}$ form a disjoint, stable, control-driven nonlinear background block,
\[
y_{k,t+1}=c_k y_{k,t}+\!\!\sum_{\ell\in S_k}\!\!C_{k\ell}\tanh(D_{k\ell}y_{\ell,t})+\sum_{i=1}^{n_u}G_{ik}u_{i,t}+\eta_{k,t},
\]
with $|S_k|=2$ and $S_k\subset\{4,\dots,10\}$, $c_k\sim\mathrm{Unif}(0.3,0.6)$, $C_{k\ell}\sim\pm\mathrm{Unif}(0.10,0.30)$, $D_{k\ell}\sim\mathrm{Unif}(0.8,1.5)$, and each actuator reaching two background coordinates with $G_{ik}\sim\pm\mathrm{Unif}(0.2,0.5)$. The full $n_y{=}10$ task is therefore non-degenerate while the target row stays exactly $\{y_3\!\leftarrow\!y_1,\,y_3\!\leftarrow\!y_3\}$. The controls drive only this block, so the correlated triple $(y_1,y_2,y_3)$ has no direct actuator effect; and because the control gain $G$ is state-independent, the mixed sensitivity is identically zero on this benchmark, which is why only $\Gamma$ is scored here. The relevant ground-truth entries are
\[
\frac{\partial y_{3,t+1}}{\partial y_{1,t}}=a\operatorname{sech}^2(y_{1,t}),\qquad\frac{\partial y_{3,t+1}}{\partial y_{2,t}}=0,
\]
so the proxy slope is zero for every $|\rho|<1$, and we sweep $\rho\in\{0,0.3,0.6,0.9,0.98\}$ with a $200/50$ trajectory split.

\subsubsection{Marginal Scale of the Proxy: the Stein Computation}
\label{app:bench4-stein}

The target row has regression function $m_3(y)=0.5\,y_3+a\tanh(y_1)$, so its marginal slope in $y_2$ has two terms,
\[
\begin{aligned}
    &\frac{d}{dv}\E[m_3\mid Y_2{=}v]
    \\&=a\,\frac{d}{dv}\E[\tanh Y_1\mid Y_2{=}v]+\tfrac12\,\frac{d}{dv}\E[Y_3\mid Y_2{=}v],
\end{aligned}
\]
and the second is not zero in general, because $Y_3$ is driven by the history of $Y_1$, which is correlated with $Y_2$. We compute and tabulate only the first term and call it the nonlinear-component marginal scale rather than the marginal slope $m_3$.

The stationary pair $(Y_1,Y_2)$ is jointly Gaussian with correlation exactly $\rho$: both coordinates are AR(1) with the same coefficient $0.8$ and innovations of correlation $\rho$, so $\Var(Y_1)=\Var(Y_2)=s^{2}\coloneqq(1-0.8^{2})^{-1}$ and $\Cov(Y_1,Y_2)=\rho s^{2}$. Equal variances make the regression coefficient exactly $\rho$, so $Y_1\mid Y_2{=}v\sim\mathcal N(\rho v,(1-\rho^{2})s^{2})$ and $\partial_v\log p(y_1\mid v)=\rho(y_1-\rho v)/((1-\rho^{2})s^{2})$. Stein's identity $\Cov(g(Y_1),Y_1\mid v)=(1-\rho^{2})s^{2}\,\E[g'(Y_1)\mid v]$ then gives
\begin{equation}
\begin{aligned}
\frac{d}{dv}\E[a\tanh Y_1\mid Y_2{=}v]
&=\frac{\rho\,a}{(1-\rho^{2})s^{2}}\Cov(\tanh Y_1,Y_1\mid v)\\
&=\rho\,a\,\E[\operatorname{sech}^2 Y_1\mid v],
\end{aligned}
\label{eq:sup-stein}
\end{equation}
a slope whose prefactor is linear in $\rho$ but which is bounded by $a$ for every $\rho$, since $0<\operatorname{sech}^2\le1$ and $|\rho|\le1$. As $\rho\to1$ the conditional law contracts to a point mass at $v$ and the slope converges to $a\operatorname{sech}^2(v)$ rather than diverging; the apparent blow-up of the intermediate factor $\rho/((1-\rho^{2})s^{2})$ is exactly cancelled by $\Cov(\tanh Y_1,Y_1\mid v)\to0$. The ``nonlin.\ scale'' column of Table~\ref{tab:s5_correlation} reports~\eqref{eq:sup-stein} averaged over the held-out evaluation points and converted to the standardized coordinates in which every sensitivity in this paper is scored, that is, multiplied by $s_{y,2}/s_{y,3}$ exactly as in the Jacobian conversion above; the averaged $\operatorname{sech}^2$ factor does not depend on $\rho$, since the marginal law of $Y_1$ is $\mathcal N(0,s^{2})$ for every $\rho$, which is why the tabulated column is proportional to $\rho$. The omitted autoregressive term carries the same sign as~\eqref{eq:sup-stein} for $\rho>0$, since $Y_3$ increases with the history of $Y_1$ and $Y_1$ is positively correlated with $Y_2$, so the tabulated column is a conservative, that is, smaller, reference, and the comparison drawn from it in Section~\ref{app:extended} is, if anything understated.

The joint additive population target assigns $Y_2$ no slope for every $|\rho|<1$. The predictor reads the full window $(y_1,\dots,y_{10})$, so this is a statement about the additive representation on that whole vector, not only on the Gaussian pair, and two steps reduce it. First, the background block $(y_4,\dots,y_{10})$ is independent of $(y_1,y_2,y_3)$ by construction, so its components are $L^2$-orthogonal to the rest and cannot absorb any part of the target row. Second, $m_3$ is itself additive, with components $0.5\,y_3$, $a\tanh(y_1)$, and zero on $y_2$, so that decomposition attains the projection; it is the unique such decomposition precisely under the no-concurvity condition of Assumption~\ref{ass:deletion-compat}(a) applied to the triple $(y_1,y_2,y_3)$, under which the backfitting solution is $f^\star_1=a\tanh$, $f^\star_2\equiv0$, $f^\star_3=0.5\,y_3$. On the Gaussian pair alone the condition is explicit, with constant $\theta=1-|\rho|>0$, because the maximal correlation of a jointly Gaussian pair equals $|\rho|$, equivalently because the composed conditional-expectation operator has norm $\rho^{2}<1$ on centered $L^2$; for the triple, which is not jointly Gaussian since $Y_3$ enters through $\tanh$, we assume it rather than verify it. A nonzero estimated slope on $Y_2$ therefore measures finite-sample, regularization, and finite-feature leakage, read against the bounded scale~\eqref{eq:sup-stein}; the growth of the estimated slope as $\rho\to1$ (Table~\ref{tab:s5_correlation}) is a finite-sample effect under near-collinearity, not a property of the population target. This is a claim about the Benchmark~4 structure, not about arbitrary dependent covariates.

\subsubsection{Promotion of the Correlated Pair}

By Corollary~\ref{cor:promotion}(i) and the uniqueness argument just given, promoting $\{y_1,y_2\}$ into $\mathcal G$ cannot change the population target; what it changes is the finite-sample behavior of the estimated slope under near-collinearity. The general statement of the main text, that promotion removes the population leakage term, applies here with a leakage term that is already zero, and its independence proviso is in any case not met, since $\{y_1,y_2\}$ is not independent of $y_3$. We report this promoted variant alongside the singleton across the $\rho$ sweep and read the estimated slope against the marginal scale of~\eqref{eq:sup-stein}.

\subsection{Multi-Horizon Ground Truth}
For one-step systems $y_{t+1}=f(y_t,u_t)$, define $F_t=\partial f/\partial y_t$ and $G_t=\partial f/\partial u_t$. The $H$-step state Jacobian under a fixed future control sequence is $J_y^{\star,(H)}(t)=F_{t+H-1}\cdots F_t$, and the $H$-step control sensitivity to $u_{t+s}$ is $J_{u,s}^{\star,(H)}(t)=F_{t+H-1}\cdots F_{t+s+1}G_{t+s}$, with the empty product read as the identity. These are the targets for the learned $\Gamma_t^{(H)}$ and $\Lambda_{t,s}^{(H)}$.

\subsection{Window Construction and Acceptance}
For each trajectory, training examples use input window $y_t^{\rm ctx}=y_{t-L+1:t}$, control sequence $u_{t:t+H_{\rm train}-1}$, and target $y_{t+1:t+H_{\rm train}}$, and no window from a validation or test trajectory is used during training. Each generated dataset is checked before training and rejected and resampled if its sensitivities vanish or explode or the controls carry insufficient variation; these checks enforce the reachable-set condition used in the proof of Corollary~\ref{cor:multistep-sens}.

\section{Benchmark 2: CSTR Reactor Details}\label{app:cstr}

\begin{table*}[t]
\centering
\caption{CSTR ablations (reference seed), scored on the same held-out operating points as Table~\ref{tab:cstr_flagship}. Removing the selected pairs recovers the singleton; removing the per-variable lift is the global RFF; freezing the bilinear control zeros $\Lambda$ and $\Xi$; dropping the constant coordinate forces $\dot Q$'s additive effect into state features, raising the $\Xi$ ratio. Contractivity is the fraction of held-out operating points at which the companion form of the one-step observation Jacobian has a spectral radius below one.}
\label{tab:cstr_ablations}
\small
\begin{tabular}{lccccccc}
\toprule
Variant & nRMSE $\downarrow$ & RelFrobDev$_\Gamma$ $\downarrow$ & PearsonDev$_\Gamma$ $\uparrow$ & RelFrob$_\Lambda$ $\downarrow$ & S-F1$_\Lambda$ $\uparrow$ & $\Xi$ ratio & Contr. $\uparrow$ \\
\midrule
Proposed (singleton + selected pairs) & 0.009 & 1.354 & 0.558 & 0.054 & 0.887 & 0.200 & 1.000 \\
$-$ selected pairs (singleton) & 0.061 & 2.616 & 0.267 & 0.274 & 0.778 & 0.622 & 0.945 \\
$-$ per-variable lift (global RFF) & 0.098 & 4.929 & 0.098 & 0.336 & 0.839 & 0.692 & 0.734 \\
$-$ bilinear control & 0.109 & 3.421 & 0.127 & 1.000 & 0.000 & 0.000 & 1.000 \\
$-$ constant coordinate & 0.039 & 2.571 & 0.258 & 0.149 & 0.889 & 0.566 & 1.000 \\
\bottomrule
\end{tabular}
\end{table*}

\subsection{Dynamics and Parameters}

We use the CSTR benchmark from the \texttt{do-mpc} example gallery \citep{fiedler2023mpc}, a nonlinear reactor in which reactant $A$ converts through $A\to B\to C$, $2A\to D$. The state is $x=(C_A,C_B,T_R,T_K)\T$ (concentrations of $A,B$ in mol/l; reactor and jacket temperatures in $^\circ$C) and the control is $u=(F,\dot Q)\T$ (normalized feed flow, jacket heat removal). We use full-state measurement, so $y=x$ with $n_y=4$, $n_u=2$. With $\vartheta\equiv T_R+273.15$ the dynamics are
\begin{align}
\dot C_A&=F(C_{A,0}-C_A)-k_1 C_A-k_3 C_A^2,\\
\dot C_B&=-F C_B+k_1 C_A-k_2 C_B,\\
\dot T_R&=\frac{k_1 C_A\Delta H_{R,ab}+k_2 C_B\Delta H_{R,bc}+k_3 C_A^2\Delta H_{R,ad}}{-\rho c_p}\notag\\
&\quad+F(T_{\mathrm{in}}-T_R)+\frac{K_w A_R(T_K-T_R)}{\rho c_p V_R},\\
\dot T_K&=\frac{\dot Q+K_w A_R(T_R-T_K)}{m_k c_{p,k}},
\end{align}
\[
\begin{aligned}
k_1&=\beta k_{0,ab}e^{-E_{A,ab}/\vartheta},\\
k_2&=k_{0,bc}e^{-E_{A,bc}/\vartheta},\\
k_3&=k_{0,ad}e^{-\alpha E_{A,ad}/\vartheta}.
\end{aligned}
\]
We fix the uncertain parameters at nominal $\alpha=\beta=1$; the rest are in Table~\ref{tab:cstr_params}.

\begin{table*}[t]
\centering
\caption{CSTR parameters (nominal).}
\label{tab:cstr_params}
\begin{tabular}{llllll}
\toprule
Symbol & Value & Symbol & Value & Symbol & Value \\
\midrule
$k_{0,ab}$ & $1.287\times10^{12}\ \mathrm{h}^{-1}$ & $k_{0,bc}$ & $1.287\times10^{12}\ \mathrm{h}^{-1}$ & $k_{0,ad}$ & $9.043\times10^{9}\ \mathrm{l/(mol\,h)}$ \\
$E_{A,ab}$ & $9758.3\ \mathrm{K}$ & $E_{A,bc}$ & $9758.3\ \mathrm{K}$ & $E_{A,ad}$ & $8560.0\ \mathrm{K}$ \\
$\Delta H_{R,ab}$ & $4.2\ \mathrm{kJ/mol}$ & $\Delta H_{R,bc}$ & $-11.0\ \mathrm{kJ/mol}$ & $\Delta H_{R,ad}$ & $-41.85\ \mathrm{kJ/mol}$ \\
$\rho$ & $0.9342\ \mathrm{kg/l}$ & $c_p$ & $3.01\ \mathrm{kJ/(kg\,K)}$ & $c_{p,k}$ & $2.0\ \mathrm{kJ/(kg\,K)}$ \\
$A_R$ & $0.215\ \mathrm{m^2}$ & $V_R$ & $10.01\ \mathrm{l}$ & $m_k$ & $5.0\ \mathrm{kg}$ \\
$T_{\mathrm{in}}$ & $130.0\ ^\circ\mathrm{C}$ & $K_w$ & $4032.0\ \mathrm{kJ/(h\,m^2\,K)}$ & $C_{A,0}$ & $5.1\ \mathrm{mol/l}$ \\
\bottomrule
\end{tabular}
\end{table*}

\subsection{Ground-Truth Jacobians}

We train on the discrete one-step map $x_{t+1}=F_{\Delta t}(x_t,u_t)$ from integrating the ODE over $\Delta t=0.005\ \mathrm h$ with zero-order hold on $u_t$. The three objects are $\Gamma_t=\partial x_{t+1}/\partial x_t$, $\Lambda_t=\partial x_{t+1}/\partial u_t$, and, per control $i$, $\Xi_t^{(i)}=\partial^2 x_{t+1}/(\partial u_{t,i}\,\partial x_t)$. To leading order $\Gamma_t\approx I+\Delta t\,J^x$, $\Lambda_t\approx\Delta t\,J^u$, and $\Xi_t^{(i)}\approx\Delta t\,\partial J^u_{:,i}/\partial x$, with continuous-time Jacobians below; the exact discrete tensors used in evaluation come from automatic differentiation of $F_{\Delta t}$, whose only off-structure leakage is $O(\Delta t^2)$.

\smallskip
\noindent\textbf{State sensitivity (non-additive).} With $c_1=E_{A,ab}$, $c_2=E_{A,bc}$, $c_3=\alpha E_{A,ad}$ and $k_i'=k_i c_i/\vartheta^2>0$, the continuous-time state Jacobian $J^x$ of the CSTR and its temperature diagonal entry are given in Figure~\ref{fig:cstr-jacobian}.

\begin{figure*}[t]
\centering
\begin{equation*}
J^x=\begin{bmatrix}
-F-k_1-2k_3 C_A & 0 & -(k_1' C_A+k_3' C_A^2) & 0\\[2pt]
k_1 & -F-k_2 & k_1' C_A-k_2' C_B & 0\\[2pt]
\dfrac{-(k_1\Delta H_{R,ab}+2k_3 C_A\Delta H_{R,ad})}{\rho c_p} & \dfrac{-k_2\Delta H_{R,bc}}{\rho c_p} & \dfrac{\partial\dot T_R}{\partial T_R} & \dfrac{K_w A_R}{\rho c_p V_R}\\[8pt]
0 & 0 & \dfrac{K_w A_R}{m_k c_{p,k}} & \dfrac{-K_w A_R}{m_k c_{p,k}}
\end{bmatrix},
\end{equation*}
\begin{equation*}
\frac{\partial\dot T_R}{\partial T_R}=\frac{-(k_1' C_A\Delta H_{R,ab}+k_2' C_B\Delta H_{R,bc}+k_3' C_A^2\Delta H_{R,ad})}{\rho c_p}-F-\frac{K_w A_R}{\rho c_p V_R}.
\end{equation*}
\caption{Continuous-time state Jacobian $J^x$ of the CSTR and its temperature diagonal entry.}
\label{fig:cstr-jacobian}
\end{figure*}
The $(1,3),(2,3),(3,1),(3,2),(3,3)$ entries are products of a concentration with a rate coefficient $k_i(T_R)$, i.e.\ genuine $T_R\leftrightarrow C_A$ and $T_R\leftrightarrow C_B$ interactions, so $\Gamma$ is not additively separable and a singleton per-variable lift incurs a residual on the $T_R$ block.

\smallskip
\noindent\textbf{Control sensitivity (sparse signed support).}
\begin{equation}
J^u=\begin{bmatrix}C_{A,0}-C_A & 0\\ -C_B & 0\\ T_{\mathrm{in}}-T_R & 0\\ 0 & 1/(m_k c_{p,k})\end{bmatrix}.
\end{equation}
The support is $F\to\{C_A,C_B,T_R\}$, $\dot Q\to\{T_K\}$, the signed-support recovery target. All signs are fixed except $F\to T_R$, whose entry $T_{\mathrm{in}}-T_R$ changes sign across the operating range and vanishes near $T_R=130\,^\circ$C; that edge is weak and sign-ambiguous by construction, a physical feature rather than a recovery failure.

\smallskip
\noindent\textbf{Mixed derivative (state-dependence of control).} Since $J^u$ is state-independent in column two and affine in column one,
\begin{equation}
\Xi^{(F)}=\operatorname{diag}(-1,-1,-1,0),\qquad\Xi^{(\dot Q)}=\mathbf 0_{4\times4}.
\end{equation}
The feed acts state-dependently on $C_A,C_B,T_R$, whereas $\dot Q$ enters $T_K$ additively as $\dot Q/(m_k c_{p,k})$ and has an identically zero mixed derivative. With the constant coordinate carrying the additive $\dot Q$ effect, the informative check is whether the recovered $\norm{\Xi^{(\dot Q)}}$ is small relative to $\norm{\Xi^{(F)}}$.

\smallskip
\noindent\textbf{Standardized coordinates.} Training standardizes each variable, $\tilde y=D_y^{-1}(y-\mu_y)$, $\tilde u=D_u^{-1}(u-\mu_u)$ with $D_y=\operatorname{diag}(\sigma_y)$, $D_u=\operatorname{diag}(\sigma_u)$ from the training set, so learned sensitivities are compared against $\tilde\Gamma=D_y^{-1}\Gamma D_y$, $\tilde\Lambda=D_y^{-1}\Lambda D_u$, and $\tilde\Xi^{(i)}=\sigma_{u,i}D_y^{-1}\Xi^{(i)}D_y$.

\subsection{Data and Excitation Protocol}

We integrate the plant with CVODES at $\Delta t=0.005\ \mathrm h$ under open-loop, zero-order-hold excitation, rather than closed-loop regulation, to keep the control sensitivity identifiable. Controls are piecewise constant with a $10$-step dwell: $F$ around $18$ with amplitude $\pm8$ clipped to $[5,100]$, and $\dot Q$ around $-4500$ with amplitude $\pm2500$ clipped to $[-8500,0]$; initial states are randomized about $(0.8,0.5,134.14,130.0)$. We generate $64$ training and $16$ validation runs of $200$ steps each, split by run, and standardize using training statistics. Ground-truth $\Gamma,\Lambda,\Xi$ come from exact automatic differentiation of the same discrete map that generated the data.

\subsection{Full Recovery Table}
Table~\ref{tab:cstr_flagship} gives the complete baseline comparison summarized in main-text Table~2.

\begin{table*}[t]
\centering
\caption{Ground-truth sensitivity recovery on the CSTR (reference seed; $\Gamma$ at held-out operating points). The $\Gamma$ columns score only the state-varying part of the Jacobian; constant-Jacobian methods score $1.0$/$0.0$ there by construction. S-F1 is the signed support of the actuator sensitivity $\Lambda$; the $\Xi$ ratio $\lVert\tilde\Xi^{(\dot Q)}\rVert/\lVert\tilde\Xi^{(F)}\rVert$ has ground truth near zero. Contractivity is the fraction of held-out operating points at which the companion form of the one-step observation Jacobian has a spectral radius below one. Rows marked $+$ag have no closed-form sensitivity and must differentiate the trained predictor; for the proposed model the two coincide by construction, since the promoted-pair predictor is linear in the lift and the block readout of Section~\ref{app:blocks} is exactly its derivative.}
\label{tab:cstr_flagship}
\small
\setlength{\tabcolsep}{5pt}
\begin{tabular}{@{}lc cc cc cc@{}}
\toprule
 & & \multicolumn{2}{c}{$\Gamma$ (state-varying)} & \multicolumn{2}{c}{$\Lambda$} & & \\
\cmidrule(lr){3-4}\cmidrule(lr){5-6}
Method & nRMSE $\downarrow$ & RelFrob $\downarrow$ & Pearson $\uparrow$ & RelFrob $\downarrow$ & S-F1 $\uparrow$ & $\Xi$ ratio & Contractivity $\uparrow$ \\
\midrule
VAR/ARX                & 0.025 & 1.000 & 0.000 & 0.097 & 0.871 & n/a   & 1.000 \\
Sparse VAR (Granger)   & 0.025 & 1.000 & 0.000 & 0.097 & 0.871 & n/a   & 1.000 \\
DMDc                   & 0.025 & 1.000 & 0.000 & 0.097 & 0.871 & n/a   & 1.000 \\
EDMDc (nonlin.\ dict.) & 0.010 & 0.806 & 0.805 & 0.095 & 0.871 & n/a   & 1.000 \\
Global RFF Koopman$+$ag & 0.098 & 4.929 & 0.098 & 0.336 & 0.839 & 0.692 & 0.734 \\
Koopman AE$+$ag        & 0.038 & 2.352 & 0.372 & 0.086 & 0.877 & 0.258 & 0.961 \\
MLP/TCN $+$ IG         & 0.019 & 0.885 & 0.641 & 0.091 & 0.860 & n/a   & 1.000 \\
GVAR                   & 0.033 & 3.226 & 0.321 & 0.132 & 0.841 & n/a   & 0.973 \\
NAVAR                  & 0.035 & 2.552 & 0.121 & 0.184 & 0.788 & n/a   & 0.977 \\
JRNGC                  & 0.027 & 1.679 & 0.467 & 0.143 & 0.837 & n/a   & 1.000 \\
Proposed               & 0.009 & 1.354 & 0.558 & 0.054 & 0.887 & 0.200 & 1.000 \\
\bottomrule
\end{tabular}
\end{table*}

\subsection{Ten Paired Runs Against EDMDc}
\label{app:cstr-seeds}
Main-text Section~5.2 summarizes ten paired repetitions of the proposed model and EDMDc, run with the code and settings of the reference run (Table~\ref{tab:bench_configs}, with the two promoted pair blocks). Each repetition regenerates the $64$ training and $16$ validation runs from seed-specific streams under the excitation protocol above, draws its own $256$ held-out operating points, and redraws the random features, the initialization, and the minibatch order of both training stages of the proposed model (singleton, then promoted pairs). EDMDc is deterministic given the data and is refit on each repetition's data, so the two methods in a pair share data and evaluation points. Table~\ref{tab:cstr_seeds} lists the per-pair metrics; paired differences are proposed minus EDMDc, with 95\% percentile-bootstrap intervals over the ten pairs ($10^4$ resamples).

The actuator error is lower for the proposed model in all ten pairs, ${\rm RelFrob}_\Lambda$ $0.051\pm0.007$ against $0.092\pm0.004$ (difference $-0.041\pm0.006$, 95\% CI $[-0.044,-0.037]$), and the signed-support F1 is higher in all ten pairs, $0.882\pm0.003$ against $0.869\pm0.008$ (gain $0.013\pm0.009$, 95\% CI $[0.0081,0.0183]$). EDMDc has the higher state correlation, ${\rm PearsonDev}_\Gamma$ $0.836\pm0.008$ against $0.625\pm0.058$, with ${\rm RelFrobDev}_\Gamma$ $0.749\pm0.028$ against $1.213\pm0.137$. One-step nRMSE is $0.0120\pm0.0030$ for the proposed model and $0.0108\pm0.0007$ for EDMDc (difference 95\% CI $[-0.0003,0.0031]$; lower for the proposed model in three pairs). One pair, repetition~5, lies outside the $\tau=1.5$ band (proposed nRMSE $0.0176$, $1.77$ times EDMDc's $0.0099$); it is retained in every ten-run summary, and its actuator comparison also favors the proposed model ($0.046$ against $0.092$). The proposed model's mixed-sensitivity ratio is $0.161\pm0.025$, against a ground truth between $0.011$ and $0.012$ across repetitions, and its one-step Jacobian is contractive at $99.96\%$ of held-out points.

\begin{table*}[t]
\centering
\caption{Ten paired CSTR repetitions, proposed model (P) against EDMDc (E). Each repetition regenerates the data and evaluation points and redraws the proposed model's features, initialization, and minibatch order; EDMDc is refit on the same data. Repetition~5 lies outside the $\tau=1.5$ prediction band and is retained. Mean $\pm$ sample SD over the ten repetitions.}
\label{tab:cstr_seeds}
\small
\setlength{\tabcolsep}{5pt}
\begin{tabular}{@{}lcccccccc@{}}
\toprule
 & \multicolumn{2}{c}{nRMSE $\downarrow$} & \multicolumn{2}{c}{PearsonDev$_\Gamma$ $\uparrow$} & \multicolumn{2}{c}{RelFrob$_\Lambda$ $\downarrow$} & \multicolumn{2}{c}{S-F1$_\Lambda$ $\uparrow$} \\
\cmidrule(lr){2-3}\cmidrule(lr){4-5}\cmidrule(lr){6-7}\cmidrule(lr){8-9}
Repetition & P & E & P & E & P & E & P & E \\
\midrule
0 & 0.0121 & 0.0112 & 0.571 & 0.837 & 0.053 & 0.094 & 0.882 & 0.861 \\
1 & 0.0080 & 0.0099 & 0.642 & 0.837 & 0.042 & 0.088 & 0.882 & 0.868 \\
2 & 0.0094 & 0.0101 & 0.708 & 0.842 & 0.049 & 0.087 & 0.883 & 0.865 \\
3 & 0.0127 & 0.0113 & 0.677 & 0.848 & 0.061 & 0.091 & 0.880 & 0.867 \\
4 & 0.0123 & 0.0116 & 0.619 & 0.828 & 0.049 & 0.085 & 0.879 & 0.878 \\
5 & 0.0176 & 0.0099 & 0.597 & 0.831 & 0.046 & 0.092 & 0.878 & 0.873 \\
6 & 0.0087 & 0.0102 & 0.701 & 0.827 & 0.042 & 0.092 & 0.885 & 0.877 \\
7 & 0.0162 & 0.0119 & 0.529 & 0.828 & 0.061 & 0.095 & 0.878 & 0.857 \\
8 & 0.0123 & 0.0110 & 0.620 & 0.851 & 0.055 & 0.097 & 0.887 & 0.860 \\
9 & 0.0112 & 0.0112 & 0.586 & 0.834 & 0.049 & 0.093 & 0.884 & 0.881 \\
\midrule
Mean & 0.0120 & 0.0108 & 0.625 & 0.836 & 0.051 & 0.092 & 0.882 & 0.869 \\
SD & 0.0030 & 0.0007 & 0.058 & 0.008 & 0.007 & 0.004 & 0.003 & 0.008 \\
\bottomrule
\end{tabular}
\end{table*}

\section{Benchmark 3: Tennessee Eastman Details}
\label{app:tep}

\subsection{Process and Data}
The Tennessee Eastman Process is a high-fidelity industrial-plant simulation \citep{downs1993plant,rieth2017issues} comprising a reactor, a condenser, a vapor-liquid separator, a recycle compressor, and a product stripper, coupled through material and energy recycle. There are $n_y=41$ measured variables (22 continuous process measurements and 19 sampled composition measurements) and $n_u=11$ manipulated variables. The screening run uses the fault-free (normal-operation) record of \citet{rieth2017issues}, $500$ runs split by trajectory identity, of which $400$ are used for training and $50$ for validation. The closed-form-recovery run instead uses a dithered record generated from the simulator under superimposed manual and PRBS excitation ($400$ training and $40$ validation runs), which is what makes the actuator channel identifiable: the mean absolute control-state correlation falls from $0.091$ on the closed-loop record to $0.019$ under dither. Both are standardized with training statistics. A piping and instrumentation diagram fixes which streams and units are connected, providing a structural reference. Two configurations of the proposed model are reported: a closed-form-recovery run ($D=300$, $d_z=128$, $L=6$, $\sigma=3.0$) that admits an open-loop simulator probe for $\Lambda$, and a lag-typed screening run ($D=300$, $d_z=128$, $L=3$, $\sigma=2.0$) on the closed-loop record.

\subsection{Closed-Form Verification at Scale}
The closed forms are exact on the $41$-dimensional model. Against model finite differences the recovered state sensitivity matches at relative Frobenius error $2.28\times10^{-4}$ and the mixed sensitivity $\Xi^{(\mathrm{xmv}_{10})}$ at $4.70\times10^{-4}$, and the horizon-$H$ state readout matches at relative Frobenius error $8.8\times10^{-10}$, $2.6\times10^{-9}$, $2.9\times10^{-9}$, and $3.2\times10^{-9}$ for $H=1,2,3,4$. $\Lambda$ is validated against an open-loop simulator probe rather than the model: each manipulated variable is perturbed open loop over a short window so the regulatory layer does not absorb the perturbation, and the recovered $\Lambda$ matches the simulator finite-difference response at relative Frobenius error $0.42$ over the full matrix and $0.29$ on the fast-loop channels, with $0.88$ sign agreement on those channels.

\subsection{Recovery Comparison}
Table~\ref{tab:tep_recovery} reports the recovery comparison on the closed-form-recovery run. The state-varying deviation scores are near zero for every method because the reference Jacobian itself barely varies across the held-out operating points (entrywise standard deviation $0.137$ across $\mathcal S$), so there is little state-dependent structure for any method to recover; this is a property of the plant record, not of the excitation, which on this run is well conditioned (residual-control covariance minimum eigenvalue $0.883$, condition number $1.2$; Section~\ref{app:tep-exc}). The identity between the closed-form $\Gamma$ and the finite differences of the trained predictor is verified to numerical precision, establishing the correctness of the readout for the fitted model, and $\Lambda$ is scored against the open-loop simulator probe. Separating state from control contributions relies on this excitation for $\Gamma$ as well as for $\Lambda$ and $\Xi$, since all three are read at fixed controls from one fitted decomposition. The deletion-cost screening below is evaluated by direct sensor removal.

\begin{table*}[t]
\centering
\caption{Recovery on TEP (reference seed). The $\Gamma$ columns score only the state-varying part of the Jacobian. S-F1 is the signed support of the actuator sensitivity $\Lambda$ against the open-loop simulator probe; the $\Xi$ ratio has ground truth near zero. Stability is the fraction of held-out operating points at which the companion form of the one-step observation Jacobian has a spectral radius below one. Autograd-based sensitivities are marked $+$ag.}
\label{tab:tep_recovery}
\small
\setlength{\tabcolsep}{5pt}
\begin{tabular}{@{}lc cc cc cc@{}}
\toprule
 & & \multicolumn{2}{c}{$\Gamma$ (state-varying)} & \multicolumn{2}{c}{$\Lambda$} & & \\
\cmidrule(lr){3-4}\cmidrule(lr){5-6}
Method & nRMSE $\downarrow$ & RelFrob $\downarrow$ & Pearson $\uparrow$ & RelFrob $\downarrow$ & S-F1 $\uparrow$ & $\Xi$ ratio & Stability $\uparrow$ \\
\midrule
VAR/ARX                 & 0.396 & 1.000 & \phantom{-}0.000 & 0.885 & 0.171 & n/a   & 1.000 \\
Sparse VAR (Granger)    & 0.274 & 1.000 & \phantom{-}0.000 & 0.855 & 0.154 & n/a   & 1.000 \\
DMDc                    & 0.256 & 1.000 & \phantom{-}0.000 & 0.901 & 0.169 & n/a   & 1.000 \\
EDMDc (nonlin.\ dict.)  & 0.314 & 1.350 & \phantom{-}0.120 & 0.861 & 0.167 & n/a   & 1.000 \\
Global RFF Koopman$+$ag & 0.845 & 1.211 & -0.013           & 0.596 & 0.135 & 0.935 & 1.000 \\
Koopman AE$+$ag         & 0.367 & 1.017 & -0.001           & 0.496 & 0.165 & 0.894 & 1.000 \\
MLP/TCN $+$ IG          & 0.281 & 1.002 & \phantom{-}0.019 & 0.843 & 0.149 & n/a   & 0.268 \\
GVAR                    & 0.506 & 1.254 & \phantom{-}0.010 & 0.348 & 0.165 & n/a   & 1.000 \\
NAVAR                   & 0.353 & 1.055 & -0.003           & 0.883 & 0.104 & n/a   & 0.927 \\
JRNGC                   & 0.291 & 1.006 & \phantom{-}0.004 & 0.802 & 0.136 & n/a   & 1.000 \\
Proposed                & 0.303 & 1.015 & \phantom{-}0.022 & 0.418 & 0.161 & 1.065 & 1.000 \\
\bottomrule
\end{tabular}
\end{table*}

\subsection{Ten Training Seeds on the Fixed Recovery Dataset}
\label{app:tep-seeds}
Main-text Section~5.3 reports ten training seeds of the proposed model on the fixed recovery dataset of Table~\ref{tab:tep_recovery} ($400$ training and $40$ validation runs, $L=6$), compared with the EDMDc fit, which has no training randomness and is fitted once. Each seed changes the random-feature draw, the initialization, and the minibatch order (seeds $0$--$9$, $10000$--$10009$, and $20000$--$20009$); the data, the $128$ held-out evaluation points, the $920$ validation pairs, and the simulator probe are shared by every run. The probe is a central finite difference of the simulator in each of the $11$ manipulated variables at the nominal operating point of an $8$-hour nominal run, with step $5\%$ of the nominal value (floor $10^{-3}$), applied open loop over one $60$\,s record interval after $4$ warm-up steps; its signed support has $254$ nonzero entries. The seed study standardizes the same data with float64 statistics, which differ from the float32 statistics of the reference run by at most $2.1\times10^{-5}$ relative in the output scales.

Table~\ref{tab:tep_seeds} lists the per-seed metrics. The actuator error is $0.404\pm0.007$ (range $0.392$--$0.414$) against $0.861$ for EDMDc, lower in all ten runs (paired difference $-0.457\pm0.007$, 95\% bootstrap CI $[-0.461,-0.453]$). One-step nRMSE is $0.3028\pm0.0008$ against $0.3142$, also lower in all ten runs. The signed-support F1 is $0.168\pm0.004$ against $0.167$ (difference 95\% CI $[-0.0015,0.0035]$, higher in six runs). The closed-form state and mixed readouts match model finite differences in every seed, at relative Frobenius errors $(2.25\pm0.07)\times10^{-4}$ and $(4.83\pm0.16)\times10^{-4}$. Retraining the reference run under its original protocol reproduces all $42$ of its saved quantities at printed precision, including ${\rm RelFrob}_\Lambda=0.418$.

\begin{table}[t]
\centering
\caption{Ten training seeds of the proposed model on the fixed TEP recovery dataset, against the deterministic EDMDc fit. RelFrob$_\Lambda$ and S-F1$_\Lambda$ are scored against the open-loop simulator probe; the last two columns are the closed-form $\Gamma$ and $\Xi^{(\mathrm{xmv}_{10})}$ against model finite differences, in units of $10^{-4}$. Mean $\pm$ sample SD.}
\label{tab:tep_seeds}
\small
\setlength{\tabcolsep}{3pt}
\begin{tabular}{@{}lccccc@{}}
\toprule
Seed & nRMSE & RelFrob$_\Lambda$ & S-F1$_\Lambda$ & $\Gamma$ FD & $\Xi$ FD \\
\midrule
0 & 0.3043 & 0.414 & 0.164 & 2.36 & 4.76 \\
1 & 0.3039 & 0.395 & 0.165 & 2.28 & 4.71 \\
2 & 0.3021 & 0.400 & 0.169 & 2.34 & 4.97 \\
3 & 0.3020 & 0.392 & 0.163 & 2.24 & 5.06 \\
4 & 0.3028 & 0.403 & 0.175 & 2.28 & 4.96 \\
5 & 0.3033 & 0.413 & 0.167 & 2.23 & 4.53 \\
6 & 0.3027 & 0.404 & 0.163 & 2.16 & 4.83 \\
7 & 0.3027 & 0.409 & 0.168 & 2.21 & 4.77 \\
8 & 0.3019 & 0.408 & 0.174 & 2.21 & 4.76 \\
9 & 0.3024 & 0.400 & 0.169 & 2.18 & 4.93 \\
\midrule
Mean & 0.3028 & 0.404 & 0.168 & 2.25 & 4.83 \\
SD & 0.0008 & 0.007 & 0.004 & 0.07 & 0.16 \\
EDMDc & 0.3142 & 0.861 & 0.167 & n/a & n/a \\
\bottomrule
\end{tabular}
\end{table}

\subsection{Deletion-Cost Screening}
In the closed-loop screening run, the exact deletion cost $V_{\rm model}$ from Proposition~5 is computed from the trained weights and empirical component covariances (total risk mass $20.0$). The highest-cost sensors are physically interpretable: the top ranks are reactor and purge compositions, stripper pressure, compressor power, and separator temperature.

Because the score is closed-form, it can be checked against the ablation it is meant to predict. For each sensor $\ell$, we hold the trained model fixed, replace $y_\ell$ by its window mean at every lag, and record the increase in held-out one-step nRMSE over the no-removal baseline of $0.596$; this frozen-predictor mean substitution is the screening ablation that the closed-form score is meant to anticipate, while Proposition~5(i) itself keeps the remaining components fixed and refits only the intercept. Table~\ref{tab:tep_deletion_oracle} scores $V_{\rm model}$ against that reference across all $41$ sensors, alongside permutation importance, sampled Shapley values over sensor coalitions (60 permutations, same mean-substitution deletion operator), and a random ordering. The closed form recovers nine of the reference top ten at rank correlation $0.889$, ahead of the Shapley values on both metrics. Permutation importance has the highest rank correlation, which is what one should expect: it re-measures held-out error under the same deletion operator as the reference and differs from it only in replacing the sensor by a permutation rather than by its mean, so it is close to a restatement of the reference rather than an independent estimate of it. The separation that matters here is cost. One pass over the evaluation set returns all $41$ values of $V_{\rm model}$ from the trained weights, whereas the reference and permutation importance each need $41$ re-evaluations of the model and the sampled Shapley values about $2.5\times10^{3}$.

\begin{table}[t]
\centering
\caption{Agreement of deletion scores with the mean-substitution ablation on TEP, over all $41$ sensors. Spearman is the rank correlation with the measured increase in held-out one-step nRMSE; P@10 is the fraction of the reference top ten recovered; a random ordering has expected P@10 equal to $10/41\approx0.24$. Only $V_{\rm model}$ is read in closed form from the trained weights; the other three re-evaluate the model.}
\label{tab:tep_deletion_oracle}
\begin{tabular}{@{}lcc@{}}
\toprule
Deletion score & Spearman $\rho$ $\uparrow$ & P@10 $\uparrow$ \\
\midrule
$V_{\rm model}$ (exact, ours) & 0.889 & 0.900 \\
Permutation importance        & 0.983 & 0.900 \\
Shapley values (sampled)      & 0.847 & 0.800 \\
Random ordering               & $-0.044$ & 0.200 \\
\bottomrule
\end{tabular}
\end{table}

Thresholded removal applies the same operation to groups (main-text Figure~4): with the trained predictor frozen, every sensor whose deletion cost lies below the threshold is replaced by its evaluation-set mean at every lag, with thresholds at the $0$, $20$, $40$, $60$, and $80\%$ quantiles of the score. One-step prediction degrades only once high-cost sensors are cut (Table~\ref{tab:tep_deletion}).

\begin{table}[t]
\centering
\caption{Thresholded sensor removal on TEP. With the trained predictor frozen, all sensors with deletion costs below the threshold are replaced by their means at every lag; nRMSE is the one-step held-out error, and $\Delta$ is its increase over the no-removal baseline.}
\label{tab:tep_deletion}
\begin{tabular}{@{}cccc@{}}
\toprule
Threshold & Removed & nRMSE & $\Delta$ \\
\midrule
0.021 & 0  & 0.596 & +0.000 \\
0.095 & 8  & 0.598 & +0.002 \\
0.333 & 16 & 0.658 & +0.062 \\
0.461 & 25 & 0.732 & +0.136 \\
0.750 & 32 & 0.840 & +0.244 \\
\bottomrule
\end{tabular}
\end{table}

\subsection{Conditional Control-Excitation Diagnostic}
\label{app:tep-exc}
The channel decomposition requires that the controls keep variation given the state, the condition $\mu_uI\preceq\E[q(U)q(U)\T\mid Y]$ of Assumption~\ref{ass:standing}. As an empirical proxy, we regress the standardized controls $u_t$ on the current standardized state $y_t$ and an intercept over all training windows (ridge $10^{-6}$), form the residualized controls, and report the minimum eigenvalue and condition number of their covariance. On the recovery record these are $0.883$ and $1.2$: every unit-norm combination of the standardized controls keeps a residual variance of at least $0.883$ after its linear dependence on the state is removed. A minimum eigenvalue near zero, as on a closed-loop record where feedback ties the controls to the state, flags a regime in which the channel decomposition is ill-posed; this concerns $\Gamma$ as well as $\Lambda$ and $\Xi$, because all three are read at fixed controls from the same fitted decomposition.

\section{Evaluation Metrics}
\label{app:metrics}

Prediction at horizon $H$ on Benchmarks~2 and~3 is the channel-averaged normalized RMSE,
\[
{\rm nRMSE}(H)=\frac1{n_y}\sum_{j=1}^{n_y}\frac{\sqrt{\tfrac1{T}\sum_{t}(\hat y_{j,t+H}-y_{j,t+H})^2}}{\operatorname{std}(y_j)},
\]
the average of per-channel ratios rather than the aggregate ratio, so that a single high-variance channel cannot dominate. On Benchmarks~1 and~4, every channel is already standardized to unit training variance, and we report the z-scored RMSE $\sqrt{\tfrac1{Tn_y}\sum_{t,j}(\hat y_{j,t+H}-y_{j,t+H})^2}$.
State sensitivity recovery is the relative Frobenius error together with entrywise Pearson and Spearman correlations of $\hat\Gamma_t^{(H)}$ against $J_y^{\star,(H)}(t)$. Both relative Frobenius errors are aggregated over the held-out operating points $\mathcal S$ before the ratio is formed, rather than averaged pointwise:
\[
{\rm RelFrob}_\Gamma=\frac{\sqrt{\sum_{t\in\mathcal S}\norm{\hat\Gamma_t^{(H)}-J_y^{\star,(H)}(t)}_F^{2}}}{\sqrt{\sum_{t\in\mathcal S}\norm{J_y^{\star,(H)}(t)}_F^{2}}+\epsilon},
\]
\[
{\rm RelFrob}_\Lambda=\frac{\sqrt{\sum_{t\in\mathcal S}\norm{\hat\Lambda_{t,s}^{(H)}-J_{u,s}^{\star,(H)}(t)}_F^{2}}}{\sqrt{\sum_{t\in\mathcal S}\norm{J_{u,s}^{\star,(H)}(t)}_F^{2}}+\epsilon},
\]
with the actuation index $s$ held fixed in the second display, and the entrywise correlations computed on the entries pooled over $\mathcal S$.

The deviation metrics isolate the state-varying part that constant-Jacobian predictors cannot represent. Let $\bar{\hat\Gamma}=\tfrac1{|\mathcal S|}\sum_{t\in\mathcal S}\hat\Gamma_t^{(H)}$ be the mean learned Jacobian over the held-out validation states $\mathcal S$, and $\bar J$ the mean of the truth; the centered tensors are $\Delta\hat\Gamma_t=\hat\Gamma_t^{(H)}-\bar{\hat\Gamma}$ and $\Delta J_t=J^{\star,(H)}(t)-\bar J$. Then
\[
\begin{aligned}
{\rm RelFrobDev}&=\frac{\sqrt{\sum_{t}\norm{\Delta\hat\Gamma_t-\Delta J_t}_F^2}}{\sqrt{\sum_{t}\norm{\Delta J_t}_F^2}+\epsilon},\\[6pt]
{\rm PearsonDev}&=\operatorname{corr}\!\bigl(\operatorname{vec}(\Delta\hat\Gamma),\operatorname{vec}(\Delta J)\bigr).
\end{aligned}
\]
A predictor with a state-independent Jacobian has $\Delta\hat\Gamma_t\equiv0$, so it scores ${\rm RelFrobDev}=1$ and ${\rm PearsonDev}=0$ by construction; these two columns therefore measure exactly what raw ${\rm RelFrob}$ hides. The main text abbreviates ${\rm PearsonDev}$ as ${\rm PDev}_\Gamma$; the two names denote the same quantity.

For support recovery, both the truth and the score are first averaged over the held-out operating points, $\bar J_y^\star=\tfrac1{|\mathcal S|}\sum_{t\in\mathcal S}J_y^{\star}(t)$ and $\bar\Gamma=\tfrac1{|\mathcal S|}\sum_{t\in\mathcal S}\hat\Gamma_t$, so that support is one statement about the system rather than one per operating point. On Benchmarks~1, 2, and 4, the generator has exact structural zeros, so the true support is the set of structurally nonzero entries and no threshold is required; that is, $\kappa=0$. We then define $S^\star_{\kappa}=\{(j,\ell):|\bar J_y^\star[j,\ell]|>\kappa\}$ and use $|\bar\Gamma[j,\ell]|$ as a continuous edge score, reporting AUROC, AUPRC, precision@$k$, recall@$k$, and F1; no threshold is applied to the score itself.

The signed support of the actuator sensitivity is scored on $\Lambda$, and a relative threshold does enter, on the estimator side, at every benchmark. For each output row $j$, the predicted support is
\[
\widehat S_j=\bigl\{i:\ |\widehat\Lambda[j,i]|\ \ge\ \tau_\kappa\max_{i'}|\widehat\Lambda[j,i']|\bigr\},\qquad \tau_\kappa=0.15,
\]
a per-row rule, so the score is invariant to the overall scale of $\Lambda$ and to the units of each output. On Benchmarks~1, 2, and~4, the reference support is the structural support of $J_u^\star$ and needs no threshold. On Benchmark~3, the reference is the open-loop simulator probe, whose support is obtained by the same row-relative rule at the same $\tau_\kappa$. On Benchmark~2, the reported ${\rm S\text{-}F1}_\Lambda$ is the per-operating-point score averaged over $\mathcal S$, which penalizes a state-independent $\Lambda$ for missing the sign flip of $F\to T_R$; on Benchmark~3, $\Lambda$ is scored at the single equilibrium at which the probe is run. Sign accuracy on the true support is ${\rm SignAcc}=\tfrac1{|S^\star_{\kappa}|}\sum_{(j,\ell)\in S^\star_{\kappa}}\mathbf 1\{\sign(\bar\Gamma[j,\ell])=\sign(\bar J_y^\star[j,\ell])\}$, and signed-F1 treats positive and negative edges as separate classes, so a correct magnitude with the wrong sign is penalized.

On Benchmark~4, the control gain is state-independent, so $\Lambda$ carries no structure to score, and the signed-F1 columns of Table~\ref{tab:s5_correlation} are scored on $\Gamma$ by a top-$k$ rule that needs no threshold on the estimator. Write $\bar J=\tfrac1{|\mathcal S|}\sum_t J_y^\star(t)$, $\bar G=\tfrac1{|\mathcal S|}\sum_t|\hat\Gamma_t|$ entrywise, and $\bar\varsigma=\sign\bigl(\tfrac1{|\mathcal S|}\sum_t\hat\Gamma_t\bigr)$. With $S^\star_\kappa$ the structural support of $\bar J$, $k=|S^\star_\kappa|$, and $\widehat S$ the $k$ largest entries of $\bar G$,
\[
{\rm S\text{-}F1}_\Gamma=\tfrac1k\bigl|\{(j,\ell)\in\widehat S\cap S^\star_\kappa:\ \bar\varsigma[j,\ell]=\sign(\bar J[j,\ell])\}\bigr|.
\]
Because $|\widehat S|=|S^\star_\kappa|$, precision, recall, and F1 coincide, which is why the global lift sits near the chance level of $0.5$.

For reparameterization stability, train $K$ models with independent random-feature draws and report the mean pairwise correlation and top-$k$ edge Jaccard,
\[
\begin{aligned}
{\rm Stability}_\Gamma&=\frac{2}{K(K-1)}\sum_{a<b}\operatorname{corr}\!\bigl(\operatorname{vec}(\Gamma^{(a)}),\operatorname{vec}(\Gamma^{(b)})\bigr),\\[4pt]
{\rm TopKJaccard}&=\frac{2}{K(K-1)}\sum_{a<b}\frac{|E_k^{(a)}\cap E_k^{(b)}|}{|E_k^{(a)}\cup E_k^{(b)}|},
\end{aligned}
\]
where $E_k^{(a)}$ is the set of top-$k$ edges under $|\Gamma^{(a)}|$.

\section{Extended Results and Ablations}
\label{app:extended}

\subsection{Closed-Form Sensitivity Verification}
The closed forms match automatic differentiation and finite differences of the trained model at numerical precision, so downstream recovery reflects the learned model rather than an implementation artifact. On Benchmark~1 the closed-form $\Gamma$, $\Lambda$, and $\Xi$ match finite differences of the trained model at $\ell_\infty$ errors $1.45\times10^{-9}$, $1.11\times10^{-9}$, and $9.07\times10^{-8}$ (relative errors $8.7\times10^{-10}$, $3.9\times10^{-10}$, $4.5\times10^{-7}$), and the analytic generator Jacobians match a simulator finite difference at $\ell_\infty$ errors $2.5\times10^{-10}$ ($J_y$), $3.1\times10^{-10}$ ($J_u$), and $2.2\times10^{-8}$ ($J_{uy}$). On Benchmark~3 the closed-form $\Gamma$ and $\Xi$ match model finite differences at relative Frobenius errors $2.28\times10^{-4}$ and $4.70\times10^{-4}$.

\subsection{Single-Step Recovery and Stability on Benchmark 1}
Because the population regression function belongs to the singleton block-additive structural class, this benchmark incurs no interaction-block approximation error, isolating finite-feature, finite-rank estimation and optimization error. We do not claim that its Gaussian-kernel source and capacity exponents equal the reference values $(r,\gamma)=(\tfrac34,\tfrac14)$ used in the rate overlay of Remark~\ref{rem:matern-variant}. At one step, the trained model recovers the signed state sensitivity at entrywise Pearson $0.969$ (relative Frobenius $0.250$), the actuator sensitivity at Pearson $0.998$ (relative Frobenius $0.098$), the mixed sensitivity at Pearson $0.851$, signed support at AUPRC $1.000$ with sign accuracy $1.000$, and the deletion cost at Pearson $0.993$ (relative Frobenius $0.151$). Across four independent random-feature draws, the block $\widehat\Gamma$ has a mean pairwise correlation of $0.996$, against $0.069$ for the coordinate-level feature-energy score, the reparameterization-stability separation of Remark~\ref{rem:gauge}. Over ten repetitions at the same budget, which redraw the training trajectories, random features, window subsampling, initialization, and minibatch order with the generator and evaluation set fixed, the Pearson correlations are $0.968\pm0.001$ for $\Gamma$, $0.998\pm0.000$ for $\Lambda$, and $0.854\pm0.004$ for $\Xi$ (relative Frobenius errors $0.256\pm0.004$, $0.100\pm0.017$, and $0.531\pm0.007$), with prediction nRMSE $0.115\pm0.015$ and deletion-cost relative Frobenius error $0.176\pm0.007$.

\subsection{Horizon Propagation on Benchmark 1}
Table~\ref{tab:horizon} tests the multi-step envelope of Proposition~\ref{prop:multistep}. The realized rollout stays well inside the geometric envelope at every horizon because it grows far more slowly than the worst-case spectral bound ($\max_t\lVert A(u_t)\rVert_2=2.03$). A latent-closure floor $\varepsilon_{\rm proj}\approx0.189$ persists and does not shrink with $n$: at $H=4$ the direct and re-encoded $\Gamma^{(H)}$ disagree at relative Frobenius $0.350$ (direct recovery $0.480$, composed $0.371$), so a multi-step error that fails to shrink is consistent with a fixed-dictionary latent-closure floor rather than insufficient data.

\begin{table}[t]
\centering
\caption{Horizon propagation on Benchmark~1. Multi-step prediction error (z-scored norm) against its geometric envelope, and the multi-step prediction nRMSE.}
\label{tab:horizon}
\begin{tabular}{@{}cccc@{}}
\toprule
$H$ & error & envelope & nRMSE \\
\midrule
1 & 0.327 & 0.327 & 0.109 \\
2 & 0.510 & 0.991 & 0.169 \\
3 & 0.603 & 2.338 & 0.201 \\
4 & 0.661 & 5.069 & 0.220 \\
\bottomrule
\end{tabular}
\end{table}

\subsection{Finite-Data Rate Separation on Benchmark 1}
Table~\ref{tab:rates} reports the reference run of the convex structured-ridge sweep behind main-text Figure~1. Prediction nRMSE approaches the analytic one-step noise floor $0.048$ (fitted slope $-0.083$), which limits what can be inferred from its slope, while the signed state-sensitivity error decays at fitted slope $-0.29$ and the deletion-cost error at the faster $-0.331$, so the deletion error, already the smaller of the two at $N=25$, separates further from the sensitivity error as $N$ grows. The illustrative derivative reference slope is $-1/7$ (Theorem~3 at $r=\tfrac34$, $\gamma=\tfrac14$).

\begin{table}[t]
\centering
\caption{Finite-data sweep on Benchmark~1 (convex structured-ridge surrogate, reference run). Prediction nRMSE, signed state-sensitivity error, and deletion-cost error versus training-trajectory count $N$.}
\label{tab:rates}
\begin{tabular}{@{}cccc@{}}
\toprule
$N$ & prediction & sensitivity & deletion \\
\midrule
25  & 0.067 & 0.217 & 0.211 \\
50  & 0.061 & 0.182 & 0.177 \\
100 & 0.057 & 0.150 & 0.142 \\
200 & 0.054 & 0.122 & 0.111 \\
400 & 0.052 & 0.099 & 0.088 \\
800 & 0.050 & 0.080 & 0.068 \\
\bottomrule
\end{tabular}
\end{table}

\paragraph{Ten repeated runs.} The sweep was repeated ten times with the generator coefficients and the evaluation set held fixed. Each repetition draws its own pool of $800$ training trajectories and its own random features from separate seed streams (base seed $20261027$). At every $N\in\{25,50,100,200,400,800\}$, the structured-ridge estimator with the reference settings ($r=\tfrac34$, $\gamma=\tfrac14$, $\lambda_0=0.3$) is fit on the first $N$ trajectories of that pool, so the training sets are nested prefixes, and every fit uses the fixed standardization of the reference training run. The separate window-subsampling seed applies only to the low-rank training runs summarized above. Each slope is the least-squares fit of log error on $\log N$ over the full grid. The paired slope difference $\Delta=s_{\rm sens}-s_{\rm del}$ is computed within each repetition, and its 95\% interval is a percentile bootstrap over whole repetitions ($10^4$ resamples, seed $12345$); the paired $t$-interval is $[0.024,0.033]$. Table~\ref{tab:b1_seed_slopes} gives the per-repetition slopes and Table~\ref{tab:b1_seed_errors} the error curves. $\Delta$ is positive in all ten repetitions, $0.029\pm0.006$ with 95\% bootstrap CI $[0.025,0.033]$, so the deletion-cost error decays faster than the sensitivity error in every run over the tested sample sizes, and the gap between the two error curves widens with $N$. Prediction nRMSE has slope $-0.079\pm0.005$ and approaches the noise floor in every run.

\begin{table*}[t]
\centering
\caption{Benchmark~1 structured-ridge log-log slopes over $N\in[25,800]$ in ten repetitions (fixed generator, evaluation set, and reference-training standardization; each repetition redraws its $800$-trajectory pool and random features, and the fits use nested prefixes of that pool). $\Delta=s_{\rm sens}-s_{\rm del}$. The bootstrap resamples whole repetitions. The last row is the reference run of Table~\ref{tab:rates} and main-text Figure~1.}
\label{tab:b1_seed_slopes}
\small
\setlength{\tabcolsep}{3pt}
\begin{tabular}{@{}lcccc@{}}
\toprule
Repetition & Prediction & Sensitivity & Deletion & $\Delta$ \\
\midrule
0 & $-0.072$ & $-0.281$ & $-0.303$ & $+0.021$ \\
1 & $-0.078$ & $-0.291$ & $-0.326$ & $+0.035$ \\
2 & $-0.078$ & $-0.286$ & $-0.314$ & $+0.028$ \\
3 & $-0.078$ & $-0.278$ & $-0.318$ & $+0.040$ \\
4 & $-0.085$ & $-0.290$ & $-0.313$ & $+0.023$ \\
5 & $-0.077$ & $-0.280$ & $-0.316$ & $+0.035$ \\
6 & $-0.085$ & $-0.285$ & $-0.310$ & $+0.025$ \\
7 & $-0.076$ & $-0.297$ & $-0.319$ & $+0.022$ \\
8 & $-0.085$ & $-0.301$ & $-0.332$ & $+0.031$ \\
9 & $-0.075$ & $-0.292$ & $-0.318$ & $+0.026$ \\
\midrule
Mean $\pm$ SD & $-0.079\pm0.005$ & $-0.288\pm0.007$ & $-0.317\pm0.008$ & $+0.029\pm0.006$ \\
95\% bootstrap CI & $[-0.082,-0.076]$ & $[-0.293,-0.284]$ & $[-0.322,-0.312]$ & $[+0.025,+0.033]$ \\
Reference run & $-0.083$ & $-0.290$ & $-0.331$ & $+0.041$ \\
\bottomrule
\end{tabular}
\end{table*}

\begin{table}[t]
\centering
\caption{Benchmark~1 structured-ridge error curves over the training-trajectory count $N$: prediction nRMSE, signed state-sensitivity error, and deletion-cost error (relative Frobenius), mean $\pm$ sample SD over the ten repetitions of Table~\ref{tab:b1_seed_slopes}.}
\label{tab:b1_seed_errors}
\small
\begin{tabular}{@{}cccc@{}}
\toprule
$N$ & Prediction & Sensitivity & Deletion \\
\midrule
25 & $0.067\pm0.001$ & $0.227\pm0.006$ & $0.227\pm0.009$ \\
50 & $0.061\pm0.001$ & $0.191\pm0.005$ & $0.187\pm0.008$ \\
100 & $0.057\pm0.001$ & $0.158\pm0.005$ & $0.153\pm0.008$ \\
200 & $0.054\pm0.001$ & $0.129\pm0.004$ & $0.122\pm0.006$ \\
400 & $0.052\pm0.000$ & $0.104\pm0.003$ & $0.096\pm0.005$ \\
800 & $0.051\pm0.000$ & $0.084\pm0.003$ & $0.076\pm0.004$ \\
\bottomrule
\end{tabular}
\end{table}

\subsection{Over-Specified Lag on Benchmark 1}
\label{app:lag}
Benchmark~1 is Markov-1, so a window $L=2$ contains one unnecessary lag whose true sensitivity is zero. We fit the trained model with $L=1$ and $L=2$ in ten paired repetitions. Within a repetition both fits share the training trajectories, the $24{,}000$ training windows, the initialization seed, the minibatch order, and the budget ($800$ Adam steps, batch $1{,}280$, learning rate $3\times10^{-3}$); the generator and the $1{,}200$ evaluation frames are fixed across repetitions. The lift has width $P=641$ at $L=1$ and $P=1{,}281$ at $L=2$, that is, $n_yD=640$ features per lag plus the constant coordinate; in this experiment the lag-1 block uses its own random-feature draw. Sensitivities are $\widehat\Gamma_k=\partial\hat y_{t+1}/\partial y_{t-k}$ at fixed $u_t$ in standardized units, scored against $\Gamma_0^\star=J_y^\star$ (RMS $\norm{J_y^\star}_F=2.190$) and $\Gamma_1^\star=0$, and the closed-form readouts match model finite differences at $\ell_\infty$ error below $10^{-9}$ for both windows.

Table~\ref{tab:b1_lag} gives the lag profile and the paired differences. With $L=2$ the true lag remains dominant: the current-lag sensitivity correlates with $J_y^\star$ at $0.9401\pm0.0045$ (against $0.9669\pm0.0013$ at $L=1$), and its RMS magnitude is $1.664\pm0.037$ against $0.381\pm0.033$ on the unnecessary lag, a ratio of $0.230\pm0.024$. Residual attribution to the unnecessary lag persists in every repetition, and one-step nRMSE rises from $0.112\pm0.008$ to $0.133\pm0.015$, higher in all ten pairs.

\begin{table*}[t]
\centering
\caption{Over-specified lag on Benchmark~1, ten paired repetitions (mean $\pm$ sample SD). Magnitudes are RMS over evaluation frames of per-frame Frobenius norms, with lag blocks kept separate. The last column is the paired difference $L{=}2$ minus $L{=}1$, with the number of repetitions in which the quantity increased.}
\label{tab:b1_lag}
\small
\begin{tabular}{@{}lccc@{}}
\toprule
Quantity & $L=1$ & $L=2$ & Paired difference \\
\midrule
Lift width $P$ & 641 & 1281 & \\
nRMSE & $0.1120\pm0.0077$ & $0.1334\pm0.0152$ & $+0.0214\pm0.0138$ (10/10) \\
$\widehat\Gamma_0$ relFrob & $0.2574\pm0.0055$ & $0.3805\pm0.0165$ & $+0.1231\pm0.0173$ (10/10) \\
$\widehat\Gamma_0$ Pearson & $0.9669\pm0.0013$ & $0.9401\pm0.0045$ & $-0.0268\pm0.0048$ (0/10) \\
$\widehat\Gamma_0$ Spearman & $0.8516\pm0.0029$ & $0.8163\pm0.0053$ & $-0.0352\pm0.0065$ (0/10) \\
RMS $\norm{\widehat\Gamma_0}_F$ & $1.9613\pm0.0086$ & $1.6637\pm0.0368$ & $-0.2976\pm0.0356$ (0/10) \\
RMS $\norm{\widehat\Gamma_1}_F$ & n/a & $0.3813\pm0.0332$ & \\
$\norm{\widehat\Gamma_1}_F/\norm{\widehat\Gamma_0}_F$ & n/a & $0.2296\pm0.0237$ & \\
$\norm{\widehat\Gamma_1}_F/\norm{J_y^\star}_F$ & n/a & $0.1741\pm0.0151$ & \\
\bottomrule
\end{tabular}
\end{table*}

\subsection{Correlated-Input Stress Test on Benchmark 4}
Table~\ref{tab:s5_correlation} is the sharpest separation of prediction from attribution. As the correlation $\rho$ between the causal driver $y_1$ and the non-causal proxy $y_2$ grows, the prediction error stays flat, while the estimated proxy sensitivity $|\hat\Gamma_{3,2}|$ rises about fourfold, from $0.012$ to $0.048$, against a population target that is exactly zero for every $|\rho|<1$. For every $\rho>0$, the estimate stays below about a tenth of the bounded nonlinear-component marginal scale of~\eqref{eq:sup-stein}, a conservative reference since the omitted autoregressive term shares its sign; at $\rho=0$ that scale is itself zero, so the residual $0.012$ there measures the estimator's leakage floor under independence rather than a fraction of a nonzero reference. The rise is a finite-sample effect under near-collinearity, not a divergence of the population target. The singleton lift keeps the spurious edge far below the global lift at every $\rho$. Promotion of $\{y_1,y_2\}$ dampens the $\rho$-dependence, a $1.9$-fold rise across the sweep against $3.8$-fold for the singleton, but sits at a higher absolute floor, since the two-dimensional block adds capacity and with it finite-sample leakage; the two are comparable only at $\rho=0.98$. Promotion is therefore not evidence that a population effect was removed, since by Corollary~\ref{cor:promotion}(i) there is none to remove.

\begin{table*}[t]
\centering
\caption{Benchmark~4 correlated-variable stress test (mean over 10 seeds). Prediction error stays flat while the proxy sensitivity $|\hat\Gamma_{3,2}|$ grows with $\rho$, staying below about a tenth of the bounded nonlinear-component marginal scale of~\eqref{eq:sup-stein} for every $\rho>0$; the population target is zero throughout, and that scale is itself zero at $\rho=0$. The scale column contains only the tanh-component slope, converted to standardized coordinates, and omits an autoregressive term of the same sign, so it is a conservative reference. Promotion dampens the $\rho$ profile but sits at a higher absolute floor. Signed-F1 of the recovered support is high for the per-variable lift and near chance for the global lift.}
\label{tab:s5_correlation}
\begin{tabular}{@{}ccccccc@{}}
\toprule
$\rho$ & nRMSE & $|\hat\Gamma_{3,2}|$ sing. & $|\hat\Gamma_{3,2}|$ pair & nonlin.\ scale & S-F1 (ours) & S-F1 (global) \\
\midrule
0.00 & 0.351 & 0.0124 & 0.0266 & 0.0000 & 0.968 & 0.512 \\
0.30 & 0.351 & 0.0109 & 0.0261 & 0.1609 & 0.964 & 0.524 \\
0.60 & 0.351 & 0.0115 & 0.0265 & 0.3221 & 0.964 & 0.528 \\
0.90 & 0.351 & 0.0163 & 0.0413 & 0.4839 & 0.960 & 0.512 \\
0.98 & 0.351 & 0.0476 & 0.0500 & 0.5272 & 0.916 & 0.496 \\
\bottomrule
\end{tabular}
\end{table*}

Table~\ref{tab:s5_baselines} adds the differentiable baselines dropped from the main paper: the block lift assigns the least proxy weight at every $\rho$, while the matched MLPs assign two to four times more already at $\rho{=}0$, and the global lift most.  

\paragraph{Estimation variability and correlation-driven leakage.} 
Trajectory resampling and feature redraws help assess estimation variability, while residual-control excitation diagnostics (Section~\ref{app:tep-exc}) and comparisons between singleton and grouped fits help probe correlation-driven leakage. Stability across refits alone cannot rule out systematic leakage. On a single closed-loop record, these diagnostics cannot fully separate the two effects.

\begin{table}[t]
\centering
\caption{Benchmark~4 baseline comparison (mean over 10 seeds); the differentiable baselines lie within the matched band ($\tau{=}1.5$) except global RFF, shown for reference. One-step nRMSE is flat in $\rho$ while the proxy sensitivity $|\hat\Gamma_{\text{proxy}}|$ grows; ground truth is zero for every $|\rho|<1$. Global RFF is attributed using autograd, and the MLPs are attributed using gradients and integrated gradients (IG).}
\label{tab:s5_baselines}
\setlength{\tabcolsep}{5pt}
\begin{tabular}{@{}lcccc@{}}
\toprule
 & nRMSE & \multicolumn{3}{c}{$|\hat\Gamma_{\text{proxy}}|$ at $\rho$} \\
\cmidrule(l){3-5}
Method & (flat) & 0 & 0.6 & 0.98 \\
\midrule
Global RFF   & 0.669 & 0.237 & 0.263 & 0.392 \\
MLP (grad.)  & 0.370 & 0.050 & 0.063 & 0.132 \\
MLP (IG)     & 0.370 & 0.028 & 0.034 & 0.088 \\
Proposed     & 0.351 & 0.012 & 0.011 & 0.048 \\
\bottomrule
\end{tabular}
\end{table}

\subsection{Per-Benchmark Configuration}
Table~\ref{tab:bench_configs} lists the architecture configuration per benchmark, and Tables~\ref{tab:protocol} and~\ref{tab:baselines} list all remaining hyperparameters for every model reported in this paper; the methods do not share a single setting. Benchmarks~2 and~3 are trained in PyTorch on a single NVIDIA A100 80GB PCIe GPU; Benchmarks~1 and~4 are pure NumPy on CPU; the linear and dictionary baselines are closed-form CPU solves. Scripts that regenerate every table and figure from these settings accompany the code release.

Three configuration details are not visible in Table~\ref{tab:bench_configs}. First, the reported proposed model on Benchmark~2 is the promoted-pair variant: two product blocks over $(T_R,C_A)$ and $(T_R,C_B)$, each of width $d_{\rm pair}=128$, with features $\cos(\omega\T y_B+b)/\sqrt{d_{\rm pair}}$, $\omega\sim\mathcal N(0,\sigma^{-2}I_2)$ at the same $\sigma=3.0$ and $b\sim\mathcal U(0,2\pi)$, appended to the singleton lift; the encoder columns for the new blocks are initialized $\mathcal N(0,10^{-6})$ and the remaining columns are copied from the stage-1 singleton model. Second, the reported proposed model on Benchmark~3 is the singleton lag-typed model with no promoted pairs, in both the recovery and the screening run. Third, on Benchmark~4 the singleton and promoted-pair rows use block collections $\{\{k\}\}_{k=1}^{10}$ and $\{\{1,2\}\}\cup\{\{k\}\}_{k=3}^{10}$ respectively, and the global-lift row uses the single block $\{1,\dots,10\}$, with $D=300$ in all three cases so the three lifts differ only in block structure.

\paragraph{Training objective.} On Benchmarks~2 and~3 the objective is
$\mathcal L=\alpha\mathcal L_{\rm pred}+\beta\mathcal L_{\rm lin}+\gamma\mathcal L_{\rm rec}$
with $\mathcal L_{\rm pred}=\tfrac1H\sum_{h=1}^{H}\E\norm{Cz_{t+h}-y_{t+h}}^2$,
$\mathcal L_{\rm lin}=\tfrac1H\sum_{h=1}^{H}\E\norm{z_{t+h}-E\phi_{\rm lag}(y^{\rm ctx}_{t+h})}^2$, and
$\mathcal L_{\rm rec}=\E\norm{Cz_t-y_t}^2$ evaluated only when $\gamma>0$.
On Benchmarks~1 and~4, the same three terms are combined as
$\mathcal L=\mathcal L_{\rm pred}+w_{\rm lin}\mathcal L_{\rm lin}+w_{\rm rec}\mathcal L_{\rm rec}$, with $\mathcal L_{\rm lin}$ summed rather than averaged over the $H$ rollout steps. The stage-2 promoted-pair fit on Benchmark~2 uses the single-step objective $\E\norm{Cz_{t+1}-y_{t+1}}^2+0.05\,\E\norm{Cz_t-y_t}^2$, with no latent-linearity term.

\paragraph{Selection.} Only two hyperparameters were tuned. The Benchmark~2 bandwidth was swept over $\sigma\in\{2,3,4,6\}$ and selected at the knee of the normalized sum ${\rm RelFrob}_\Gamma/\max+{\rm RelFrob}_\Lambda/\max$, which returns $\sigma=3.0$; selecting on either object alone would pick an endpoint. The control-operator cap was swept over $\{0.30,0.20,0.15,0.10\}$ with $\Aaut$ fixed at $0.99$, and the final runs use $1.0$ after the diagnostic showed $0.30$ binding at the learned solution. Every other value in Tables~\ref{tab:bench_configs}--\ref{tab:baselines} was fixed a priori and not tuned against any reported metric.

\begin{table}[t]
\centering
\caption{Architecture configuration per benchmark: feature count $D$ per block, latent rank $d_z$, bandwidth $\sigma$, window $L$, and training horizon $H_{\rm tr}$. B3-R and B3-S are the TEP closed-form recovery and lag-typed screening runs.}
\label{tab:bench_configs}
\small
\setlength{\tabcolsep}{4pt}
\begin{tabular}{@{}lccccccc@{}}
\toprule
Benchmark & $n_y$ & $n_u$ & $D$ & $d_z$ & $\sigma$ & $L$ & $H_{\rm tr}$ \\
\midrule
B1 (additive)   & 10 & 3  & 64  & 40  & 1.0 & 1 & 4 \\
B2 (CSTR)       & 4  & 2  & 128 & 64  & 3.0 & 1 & 1 \\
B3-R (TEP)      & 41 & 11 & 300 & 128 & 3.0 & 6 & 1 \\
B3-S (TEP)      & 41 & 11 & 300 & 128 & 2.0 & 3 & 1 \\
B4 (correlated) & 10 & 3  & 300 & 40  & 1.0 & 1 & 1 \\
\bottomrule
\end{tabular}
\end{table}

\begin{table*}[t]
\centering
\caption{Per-benchmark training and evaluation protocol. Optimizer is Adam, $(\beta_1,\beta_2,\epsilon)=(0.9,0.999,10^{-8})$, with weight decay $10^{-5}$ on B2 and B3 and none on B1 and B4; ``c'' marks cosine annealing to $10^{-5}$ over the budget; ``it'' is optimizer iterations and ``ep'' epochs. Loss weights are (prediction, latent-linearity, reconstruction). Caps are the spectral projections $(\norm{\Aaut}_2,\norm{A_i}_2)$, applied at the cadence given in the Stability Projection subsection. B2 and B3 additionally use gradient clipping at $1.0$ and bfloat16 autocast, and select the best-validation checkpoint; B1 and B4 use the last iterate. ``windows'' is the number of training frames optimized over, after uniform subsampling where stated; $|\mathcal S|$ is the shared held-out set on which every sensitivity, support, and stability metric is computed.}
\label{tab:protocol}
\small
\setlength{\tabcolsep}{4pt}
\begin{tabular}{@{}lccccccccc@{}}
\toprule
& \multicolumn{5}{c}{optimization} & \multicolumn{4}{c}{data} \\
\cmidrule(lr){2-6}\cmidrule(lr){7-10}
Benchmark & lr & budget & batch & $(\alpha,\beta,\gamma)$ & caps & traj. & windows & $|\mathcal S|$ & seeds \\
\midrule
B1 (additive)          & $3{\times}10^{-3}$  & 800 it & 1280 & $1,0.30,0.10$ & $0.99/0.30$ & 800/160 & 24k of 239k & 1200 & 1 \\
B2-a (CSTR, singleton) & $5{\times}10^{-4}$c & 200 ep & 1024 & $1,0.02,0$    & $0.99/1.00$ & 64/16   & 12{,}800    & 256  & 1 \\
B2-b (CSTR, pairs)     & $5{\times}10^{-4}$  & 250 ep & 4096 & $1,0,0.05$    & $0.99/1.00$ & 64/16   & 12{,}800    & 256  & 1 \\
B3-R (TEP, recovery)   & $5{\times}10^{-4}$c & 150 ep & 1024 & $1,0.30,0.10$ & $0.99/1.00$ & 400/40  & 9{,}200     & 128  & 1 \\
B3-S (TEP, screening)  & $5{\times}10^{-4}$c & 100 ep & 1024 & $1,0.02,0.05$ & $0.99/1.00$ & 400/50  & 198{,}800   & 128  & 1 \\
B4 (correlated)        & $3{\times}10^{-3}$  & 250 it & 1280 & $1,0.05,0.10$ & $0.99/0.30$ & 200/50  & 20k of 60k  & 1500 & 10 \\
\bottomrule
\end{tabular}
\end{table*}

\noindent On B1 and B4, the random streams are separated by role. The generator coefficients are drawn once (seed $7$) and held fixed across every $\rho$ and every seed, so the ten B4 seeds vary the data draw ($100{+}s$ train, $900{+}s$ test), the feature draw ($500{+}s$), and the initialization ($11{+}s$), but not the system itself; the minibatch stream, window subsample, and evaluation subsample are common across seeds. On B2 and B3, a single global seed initializes PyTorch and NumPy, which is why those tables are labeled ``reference seed''.

\begin{table*}[t]
\centering
\caption{Final baseline and comparator settings, shared by Benchmarks~2 and~3 with $L$ and $n_y$ from Table~\ref{tab:bench_configs}. Every differentiable baseline uses one trainer: Adam, weight decay $10^{-5}$, batch $4096$, gradient clipping at $1.0$, and the best-validation checkpoint on one-step MSE, so each baseline is scored at its own best epoch rather than at a fixed cutoff. Schur stabilization rescales the operator by $0.98$ until its companion spectral radius falls below one, at most 80 times.}
\label{tab:baselines}
\small
\setlength{\tabcolsep}{4pt}
\begin{tabular}{@{}ll@{}}
\toprule
Baseline & configuration \\
\midrule
VAR/ARX            & ridge on $[\operatorname{vec}(y^{\rm ctx}),u_t]$, $\lambda{=}10^{-2}$; Schur stabilized \\
Sparse VAR         & multi-output ISTA, $\ell_1{=}5{\times}10^{-2}$ on the state-lag block only, 500 iterations \\
DMDc               & ridge on $[y_t,u_t]$, $\lambda{=}10^{-6}$; Schur stabilized \\
EDMDc              & $\{1\}\cup\{y_i\}\cup\{y_iy_j\}_{i\le j}$, $d_{\rm dict}{=}15$ / $903$; ridge $\lambda{=}10^{-4}$ \\
Global RFF Koopman & $D_g{=}128$ global features, $d_z{=}32$, bandwidth $\sigma$, caps $0.99/0.30$, lr $10^{-3}$ \\
Koopman AE         & one width-64 tanh layer each side, $d_z{=}32$, caps $0.99/0.30$, lr $10^{-3}$ \\
MLP/TCN $+$ IG     & two width-128 tanh layers; IG, 32 midpoint steps from zero; lr $2{\times}10^{-3}$ \\
GVAR               & per-lag coefficient net, one width-64 tanh layer, $\ell_1{=}10^{-3}$, lr $10^{-3}$ \\
NAVAR              & one width-48 tanh MLP per (variable, lag) and per actuator, lr $10^{-3}$ \\
JRNGC              & two width-128 tanh layers on $[\operatorname{vec}(y^{\rm ctx}),u]$, $\ell_1{=}10^{-4}$ on layer 1, lr $10^{-3}$ \\
\midrule
Global RFF (B4)    & single block $\{1,\dots,10\}$, $D{=}300$; otherwise the B4 row of Table~\ref{tab:protocol} \\
MLP (grad., IG)    & one width-64 tanh layer on $[\tilde y,\tilde u]$, lr $3{\times}10^{-3}$, batch 1280 \\
Perm.\ importance  & sensor permuted across the evaluation batch at every lag \\
Sampled Shapley    & mean-substitution coalitions, $v(S){=}{-}{\rm nRMSE}$; 60 permutations, $2520$ evaluations \\
\bottomrule
\end{tabular}
\end{table*}

\noindent The accuracy-matched band used to admit a baseline into the Benchmark~4 comparison is $\tau=1.5$ applied to the $\rho$-averaged one-step nRMSE relative to the best method. The convex structured-ridge surrogate behind Table~\ref{tab:rates} regresses the one-step target on $F(y,u)=[\phi(y),u_1\phi(y),\dots,u_{n_u}\phi(y)]$ over the frozen B1 lift, with $\lambda_n=0.3\,n^{-1/(2r+\gamma)}$ at $r=\tfrac34$, $\gamma=\tfrac14$ and $n$ the number of one-step windows available at that $N$. Its finite-data slopes are ordinary least squares of $\log(\text{error})$ on $\log N$ over $N\in\{25,50,100,200,400,800\}$.

\paragraph{Software and hardware.} Benchmarks~2 and~3 run on one NVIDIA A100 80GB PCIe GPU under PyTorch 2.2.0+cu121 (CUDA 12.1) with TF32 matmul and bfloat16 autocast enabled; Benchmarks~1 and~4 run in NumPy 1.26.4 on CPU. Each is a single SLURM job allocated $16$ CPU cores and $16$\,GB RAM on a two-socket Intel Xeon Gold 5418Y node under Rocky Linux 9.3 (kernel 5.14.0). Python is 3.11.9. The Benchmark~2 plant and its ground-truth Jacobians come from CasADi 3.7.2, integrating the ODE with CVODES at ${\rm abstol}={\rm reltol}=10^{-10}$ over $\Delta t=0.005$\,h with zero-order hold. The Benchmark~3 dithered record is generated with the Python Tennessee Eastman simulator, with 400 training and 40 validation runs in parallel via joblib 1.4.2, 30 recorded samples per run at a $60$\,s interval after a 4-step nominal warm-up, base seed $1000$, and run $r$ using seed $1000+r$.

\subsection{Stability Projection}
The autonomous operator is projected onto the spectral-norm ball $\norm{\Aaut}_2\le0.99$ by rescaling whenever its spectral norm exceeds the bound: after every optimizer step on Benchmarks~2 and~3, and every fifth step on Benchmarks~1 and~4. Since the spectral radius is dominated by the spectral norm, $\rho(\Aaut)\le\norm{\Aaut}_2\le0.99$, so the $u{=}0$ latent dynamics are contractive with margin $0.01$; the Contractivity column of Tables~\ref{tab:cstr_flagship} and~\ref{tab:cstr_ablations} reports the fraction of held-out operating points at which the companion form of the one-step observation Jacobian has spectral radius below one. The control operators $A_i$ carry a loose clip $\norm{A_i}_2\le1.0$ on Benchmarks~2 and~3, which does not bind at the learned solution on Benchmark~2 ($\norm{A_1}_2=0.85$, $\norm{A_2}_2=0.89$); on Benchmarks~1 and~4 they are clipped at $\norm{A_i}_2\le0.30$. All caps are listed in Table~\ref{tab:protocol}. None of these forces $\Aof{u}$ to be contractive; under bounded controls the realized $\max_t\norm{\Aof{u_t}}_2$ can exceed one (here $2.03$ on Benchmark~1, Section~\ref{app:extended}).

\end{document}